\documentclass[10pt,twocolumn,letterpaper]{article}

\usepackage{cvpr}              %

\definecolor{cvprblue}{rgb}{0.21,0.49,0.74}
\usepackage[pagebackref,breaklinks,colorlinks,allcolors=cvprb
lue]{hyperref}

 \usepackage{booktabs,graphicx,amssymb}
\usepackage{arydshln} %
\usepackage{etoc} %
\usepackage{xcolor}
\usepackage{tikz}
\usepackage{pifont}
\newcommand{\cmark}{\textcolor{ForestGreen}{$\checkmark$}}
\newcommand{\xmark}{\textcolor{BrickRed}{$\times$}}
\def\confName{CVPR}
\def\confYear{2027}
\def\abstract{%
   \iftoggle{cvprpagenumbers}{}{\thispagestyle{empty}}%
   \centerline{\large\bf Abstract}%
   \vspace*{8pt}\noindent%
   \it\ignorespaces%
}

\title{Journey Dataset: Connecting Scenes and Motion Along a 400km Walk\vspace{-12pt}}%

\author{
Nedko Savov$^{1,\dagger}$ \qquad
Sombit Dey$^{1}$ \qquad
Lorenzo Venturoli$^{1}$\\[-2pt]
Danda Pani Paudel$^{1}$ \qquad
Xi Wang$^{2,3,4}$ \qquad
Luc Van Gool$^{1}$\\[-1pt]
{\small $^{1}$INSAIT, Sofia University ``St.~Kliment Ohridski'' \qquad
$^{2}$Ulm University}\\[-1pt]
{\small $^{3}$Technical University of Munich \qquad
$^{4}$Munich Center for Machine Learning}
}

\begin{document}
\etocdepthtag.toc{mainpaper} %
\twocolumn[{%
\renewcommand\twocolumn[1][]{#1}%
\maketitle
\vspace{-29pt}%
\begin{center}
\includegraphics[width=\textwidth]{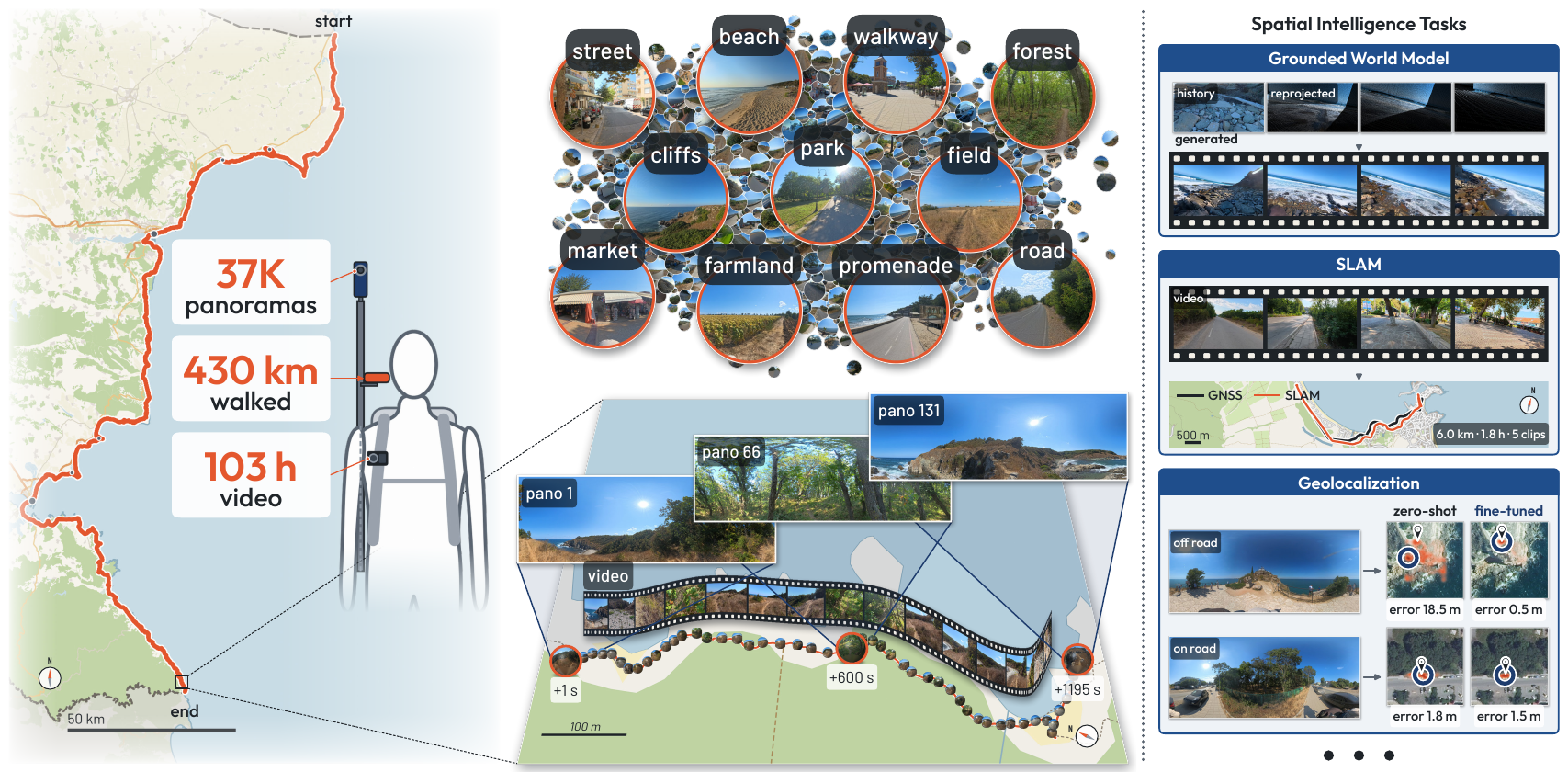}
\setlength{\abovecaptionskip}{5pt}%
\captionof{figure}{\textbf{The Journey dataset.} Journey captures a continuous walking route over 15 days (left). A backpack-mounted rig records 360$^{\circ}$ panoramas, egocentric video, accurate GPS positions, and inertial measurements. 
All sensor streams are synchronized, with panoramas and video registered to the GPS trajectory (bottom middle). 
The dataset span diverse urban and natural scenes (top middle) and also provides camera poses, depth, GPS uncertainty, and labels describing capture quality and terrain. The data supports use in spatial intelligence tasks, and we demonstrate three of them (right) including grounded world models, SLAM, and geolocalization.}
\label{fig:teaser}
\end{center}%
}]
{\renewcommand{\thefootnote}{\fnsymbol{footnote}}\footnotetext[2]{Corresponding author: \texttt{nedko.savov@insait.ai}}}

\begin{table*}[t]
\centering
\caption{\textbf{Overview of existing datasets}. Journey is the first egocentric dataset that is recorded while walking through diverse environments, has simultaneous recordings of both egocentric video and 360$^{\circ}$ panoramas, includes long sequences up to 169 km, and provides GPS with per-fix uncertainty.    
}
\resizebox{\textwidth}{!}{%
\begin{tabular}{lrlrllllc}
\toprule
Dataset & Video (h) & Panoramas & Trajectory (km) & GPS Uncertainty &
Longest Traj. (km) & Setting & Scenes & Open \\
\midrule
\multicolumn{9}{l}{\textit{Panoramas}} \\
Google Street View (CityRAG~\cite{chou2026cityrag}) & \xmark & 1.3M (10fps) & \xmark & -- & \xmark &
Driving & Urban & \xmark \\
NAVER Street View (SWM~\cite{seo2026swm}) & \xmark & 440k & \xmark & -- & \xmark &
Driving & Urban & \xmark \\
VIGOR~\cite{zhu2021vigor} & \xmark & 105,214 & \xmark & -- & \xmark &
Driving & Urban & \cmark \\
CV-FSS (Mapillary)~\cite{zheng2026seqloc} & \xmark & 34,783 & \xmark & -- & \xmark &
Driving, walking, cycling & Rural, Natural & \cmark \\
MSD-VMMS-HK~\cite{lu2025multimodal} & \xmark & 76,482 (15fps) & 38.9 & $\sim$50cm & 8.3 & Driving & Urban & \xmark \\
\midrule
\multicolumn{9}{l}{\textit{Video}} \\
LaMAria~\cite{krishnan2025lamaria} & 31.3 & \xmark & 118.5 & 20 cm & 3.09 &
Walking & Urban & \cmark \\
KilometerVision~\cite{mahendran2026kilometervision} & 288 & \xmark & -- & -- (VPS) & -- &
Walking & Urban & \cmark \\
KITTI-CVL~\cite{shi2022beyond} & 0.9 & \xmark & 28.6 & 19 cm & 5 &
Driving & Urban, Rural & \cmark \\
MARS~\cite{li2024mars} & 40 & \xmark & 580 & -- & 0.1 &
Driving & Urban & \cmark \\
\midrule
\multicolumn{9}{l}{\textit{Panoramas + Video}} \\
360+x~\cite{chen2024360x} & $2\times9.84$ & 2.2M (25fps) & Static & \xmark & \xmark &
Human Activities & Indoor, Urban & \cmark \\
KITTI-360~\cite{liao2022kitti360} & 2.3 & $2\times 83$k (10fps) & 73.7 &
2.5 cm & 15.3 & Driving & Urban & \cmark \\
\midrule
\textbf{Journey} & \textbf{102.6} & \textbf{37,250} & \textbf{430.2} &
22 cm (215 km) & \textbf{5.7} & \textbf{Walking} &
\textbf{Urban, Rural} & \cmark \\
 & & & & 1.8 m (212 km) & \textbf{169} (chained) & & \textbf{Natural, Coast} & \\
\bottomrule
\end{tabular}%
}

\label{tab:dataset_comparison}
\vspace{-3mm}
\end{table*}

\begin{abstract}
Understanding and modeling the real world from the perspective of a moving observer is a key aspect of spatial intelligence. These capabilities enable intelligent systems to locate themselves, navigate their surroundings, and predict the consequences of actions. Three dataset properties are particularly important in this setting: \underline{diversity} in scenes and motion supports generalization, 
\underline{scale} in spatial and temporal coverage supports learning and testing over extended environments and trajectories, and \underline{spatiotemporal alignment} connects the observer’s view and motion to the surrounding scene. Yet, existing datasets remain limited in meeting all three requirements together.

Addressing these requirements calls for capturing diverse motion and surroundings over hundreds of kilometers and many hours. We take on this challenge with motion-rich on-foot exploration in varied urban and natural environments beyond roads. We design a low-cost, lightweight rig and collect Journey, to our knowledge the first large-scale pedestrian dataset pairing egocentric video with synchronously captured \(360^\circ\) panoramas. Journey contains 103 hours of video, 37K high-resolution panoramas and 430~km of GPS track along a single diverse route, on and off roads. We further design a processing pipeline to align the sensor streams through dedicated temporal synchronization and spatial registration. We demonstrate Journey in three applications. In world models, Journey enables video generation in real places on long unseen trajectories. SLAM evaluations assess long-horizon and terrain-dependent performance. Geolocalization evaluations expose road and urban biases, which training on Journey reduces. 
We will release anonymized data and code at \href{https://journey.insait.ai}{journey.insait.ai}.

\end{abstract}

\section{Introduction}

Spatial intelligence is the ability to understand and reason about the physical world. Modeling how an observer's view changes with their motion and scene dynamics supports both understanding and simulation of real environments. 
To evaluate these capabilities, datasets must capture complementary temporal and spatial information. The temporal aspect concerns how the observer moves and the environment changes, while the spatial aspect concerns what surrounds the observer and how the scene fits into its wider geographical context. Training and evaluating methods in this setting requires datasets with \textit{diversity} in environments and motion, 
and \textit{scale} in spatial and temporal coverage. Crucially, \textit{spatiotemporal alignment} links the observer’s view and motion to the surrounding scene, enabling joint spatial and temporal reasoning. Yet, existing datasets remain limited in meeting all three requirements together.

Existing datasets capture complementary visual observations of an observer’s experience: video records motion and scene changes over time~\cite{li2024mars,shi2022beyond,krishnan2025lamaria,mahendran2026kilometervision}, while panoramic imagery records the appearance of the surroundings beyond the observer’s current view~\cite{zhu2021vigor,zheng2026seqloc}. However, their coverage remains limited along three dimensions (Table~\ref{tab:dataset_comparison}). \textit{Diversity} is constrained by a focus on driving and urban walking, leaving natural environments and off-road pedestrian motion underrepresented~\cite{li2024mars,shi2022beyond,krishnan2025lamaria,mahendran2026kilometervision,xia2026opencvl}. \textit{Scale} concerns both the geographic extent of the recorded environment and the duration of continuous trajectories, supporting training over large areas and evaluation of long-term consistency and accumulated drift. Large aggregate collections do not necessarily provide both~\cite{krishnan2025lamaria,xia2026opencvl}.

\textit{Spatiotemporal alignment} places observations of the observer’s motion and surroundings in a common spatial and temporal frame. Geographic uncertainty is often unreported~\cite{zheng2026seqloc,li2024mars}, while errors in positioning or timing limit the quality of such alignment, the guarantees on pose accuracy, and the scope of reliable evaluation. Few datasets provide synchronized video and panoramic imagery, and existing examples offer limited coverage of observers moving through diverse environments~\cite{liao2022kitti360,chen2024360x}. Constructing video sequences from successive panoramas~\cite{seo2026swm,chou2026cityrag} provides surrounding context but may fail to reproduce actual observer motion and scene dynamics. Recording both provides observed transitions for training and aligned visual references for evaluation.

We pursue extended on-foot exploration to capture diverse environments and motion along varied paths and viewpoints beyond vehicle-accessible roads. Recording video alongside panoramas captures both motion and surroundings, while synchronizing and spatially registering these observations connects them across space and time. This poses practical challenges in sustaining collection over long distances and aligning heterogeneous sensor streams. We develop a low-cost, lightweight rig and collection protocol that enabled one person to record Journey over 15 days (Figure~\ref{fig:teaser}). The dataset pairs egocentric video with high-resolution \(360^\circ\) panoramas, GPS positions, and inertial measurements along a single connected 430.2~km walking route. Its 102.6 hours of video and 37,250 panoramas cover urban streets, rural settlements, forests, fields, and coastal landscapes, capturing transitions and varied walking motion on and off roads. Spatially adjacent clips can be chained across recording breaks into long sequences.

Turning these recordings into a coherent dataset requires resolving timing offsets and spatial discrepancies across sensors. Our seven-step processing pipeline synchronizes the sensor streams and registers video and panoramas along a common geographic trajectory, providing estimated camera poses. We report per-fix positioning uncertainty, with sub-metre receiver-reported uncertainty over substantial portions of the route. We additionally provide panorama-derived depth, capture-quality annotations, and scene, path-type, and surface labels, and anonymize imagery for release. These aligned observations support training and long-horizon evaluation across diverse environments (Table~\ref{tab:dataset_comparison}).

Journey supports spatial intelligence tasks that relate visual observations to an observer’s motion and surroundings. We demonstrate its value in three representative applications. For \textit{world modeling}, paired video and panoramas enable long generation grounded in real places along arbitrary, unseen camera trajectories, capturing dynamic elements such as waves, cars, and people. We show that paired real recordings improve generation over previous training strategies and study consistency under changes in camera path and over extended rollouts. For \textit{SLAM}, long trajectories and sub-meter GPS references enable evaluation of accumulated drift and reveal terrain-dependent strengths and failures. For \textit{cross-view geolocalization}, geographic references and terrain labels reveal road and urban biases, while fine-tuning on Journey reduces the accuracy gap across terrains.

Our contributions are threefold:
\begin{itemize}
    \item We design a collection rig and protocol and collect Journey, an open dataset of synchronized video, panoramas, and GPS tracks across a large-scale walking route spanning diverse environments and pedestrian motion.
    \item We build methods to synchronize sensor streams and estimate camera poses in a common geographic frame, annotate quality and terrain, anonymize and stabilize videos, and reconstruct panoramic rigs with depth to support applications across spatial intelligence.
    \item We demonstrate Journey across three tasks. Paired recordings enable real-world grounding of world models. Long trajectories expose SLAM drift and terrain-dependent failures. Road and urban biases are revealed in cross-view geolocalization and reduced by our diversity and video-derived motion.
\end{itemize}

\section{Related Work}

\textbf{Navigation Datasets.} 
Existing datasets offer varying scale, trajectory precision, and diversity of scene and motion(Table~\ref{tab:dataset_comparison}). Driving datasets provide large-scale, multi-view recordings, with geographic references~\cite{shi2022beyond,li2024mars,barnes2020oxford,agarwal2020ford,caesar2020nuscenes} or without released GPS~\cite{nvidia2025physicalai,sun2019scalability}. Their scenes are mostly urban and restricted to largely smooth, lane-following vehicle trajectories.
Pedestrian datasets broaden the range of motion. LaMAria~\cite{krishnan2025lamaria} and KilometerVision~\cite{mahendran2026kilometervision} provide large-scale pedestrian recordings. However, they cover urban scenes, and their coverage include repeated routes or short sequences, limiting long-horizon evaluation. Journey captures diverse scenes and motion through long on- and off-road walking across urban and natural environments.

Capturing an observer’s motion together with the surrounding scene requires complementary temporal and spatial observations. Georeferenced panoramic and perspective collections such as VIGOR~\cite{zhu2021vigor}, CV-FSS~\cite{zheng2026seqloc}, OpenCVL~\cite{xia2026opencvl} and the proprietary street-view imagery used by CityRAG~\cite{chou2026cityrag} and Seoul World Model~\cite{seo2026swm} describe the surroundings without synchronized video of intervening motion and dynamics. Their coverage is wide and while often city-focused, they contain rural and even natural scenes. However, coverage remains mostly road-based, with GPS accuracy unreported. Datasets such as KITTI-360~\cite{liao2022kitti360}, Boreas~\cite{burnett2023boreas}, MSD-VMMS-HK~\cite{lu2025multimodal}, NCLT~\cite{carlevaris2016university}, MCD~\cite{nguyen2024mcd}, Oxford Spires~\cite{tao2024oxford}, and ScanNet++~\cite{yeshwanth2023scannet++} combine temporal imagery with explicit 3D geometry. Alternatively, panoramas provide a full view of the surroundings, capturing texture, lighting, and distant landmarks without requiring a particular 3D representation. KITTI-360~\cite{liao2022kitti360} and 360+x~\cite{chen2024360x} combine panoramic views with video, but cover driving trajectories and stationary panoramic viewpoints, respectively. EgoNav~\cite{wang2026learning} provides pedestrian recordings with panoramic visual memory reconstructed from accumulated RGB-D observations, rather than directly captured panoramic imagery. Journey extends this combination to large-scale walking across diverse environments, capturing varied pedestrian motion with synchronized panoramas and video.

\noindent\textbf{Spatial Intelligence Tasks.}
Capturing an observer's view, motion and surroundings supports spatial intelligence tasks ranging from navigation~\cite{xiong2025sensing,chen2024end} and traversability estimation~\cite{shu2025overview,aegidius2025watch} to trajectory prediction~\cite{huang2025vision,pan2025lookout}, scene reconstruction~\cite{wang2025vggt} and novel-view synthesis~\cite{zhang2025advances}.
As Journey supports tasks within this framework, we demonstrate its use on three of them. World models maintain scene consistency through memories of observed or generated content~\cite{chen2026past,ren2025gen3c,wu2025spmem,zhao2026spatia,yu2026worldcrafter}, while few are grounded in real places through panoramic imagery~\cite{chou2026cityrag,seo2026swm} but remain limited by data availability. Journey fills this gap with paired real video and panoramas capturing dynamics and varied observer motion. SLAM~\cite{ORBSLAM3_TRO,teed2023deep,lipson2024deep,murai2024_mast3rslam,chen2026geometric,wang2026amb3r,okvis2x} estimates observer motion and scene geometry. Journey's long pedestrian routes across varied terrain and GPS references with reported uncertainty enable evaluation of tracking robustness and drift.
Cross-view geolocalization~\cite{xia2023ccvpe,wang2023hcnet,xia2025fg2,xia2026loc2,zheng2026seqloc} localizes ground observations to aerial imagery. Journey extends it to off-road and natural environments, with GPS uncertainty separating model from reference errors.

\section{Methodology}

The core of our dataset is capturing the spatial and temporal aspects of real geographical scenes. We use three complementary modalities: sparse panoramas for efficient spatial context, perspective video for dynamics and motion, and GPS tracks for motion and scene information. A 360 camera, action camera and GNSS rover record these alongside IMU streams, timestamps, GPS logs and calibration data.

Our processing pipeline synchronizes and registers the recordings, providing camera poses, position uncertainties, quality and terrain annotations, leveled panoramas, stabilized video, and anonymization. Application-specific outputs include eight-view panorama rigs with depth for world modeling, linked video sequences for long-trajectory SLAM evaluation, and leveled panoramas for geolocalization (\cref{fig:pipeline}).
We release anonymized raw recordings for custom processing, the processed dataset with application-specific outputs, and the complete processing code.

\subsection{Data Collection Rig}

We build our own camera rig for data collection (\cref{sec:suppl_rig}), carried on a backpack by one person walking 6-12~h daily over two weeks without planned external support under potential heat and weather conditions. Therefore the rig must be lightweight, comfortable, easy to maintain and reassemble, and efficient in power use and heat dissipation.

\noindent\textbf{Cameras.}
An Insta360 X4 captures 72~MP panoramas approximately every 11~s, while a DJI Osmo Action 6 records perspective video, primarily in Wide mode at 1080p and 30~fps with stabilization disabled. Both provide 1~kHz inertial measurements. A GoPro Hero 10 captures a small additional set of simultaneous viewpoints. Recordings with different settings are detailed in \cref{sec:suppl_rig_cameras}.

\noindent\textbf{GNSS Rover.}
A UM981.02-based rover supports Galileo HAS precise point positioning (PPP), enabling approximately 20~cm positioning accuracy after convergence. It records a 1~Hz GPS track and a 100~Hz IMU stream. An additional capture day provides 10~Hz GPS data with observations for post-processed kinematic (PPK) positioning.

\noindent\textbf{Rig.}
The panoramic camera and GNSS rover share a pole mounted on the backpack's external frame, while the perspective camera sits on a shoulder strap (\cref{sec:suppl_rig}). Despite a similar relative placement, cameras are not rigidly aligned. We estimate their relative poses during processing.

\noindent\textbf{Power and Storage.}
External batteries power the panoramic camera and GNSS rover for up to two days, while interchangeable batteries power the perspective camera. Memory cards provide 2.7~TB of storage. Equipment specifications and assembly details are provided in \cref{sec:suppl_rig}.

\subsection{Collection Protocol}
\label{sec:collection}
Collection comprises 20 sessions: 15 consecutive walking days and five shorter sessions on an additional day to fill GPS and camera coverage gaps identified after collection.

Each morning begins with a calibration session that synchronizes the camera clocks to UTC (\cref{sec:suppl_protocol}).
Cameras are switched off during stops and restarted, where possible, at the same location to capture route continuity. Batteries are recharged overnight. Detailed session descriptions are provided in \cref{sec:suppl_collection}.

\subsection{Data Processing}

\begin{figure*}[t]
\centering
\includegraphics[width=\textwidth]{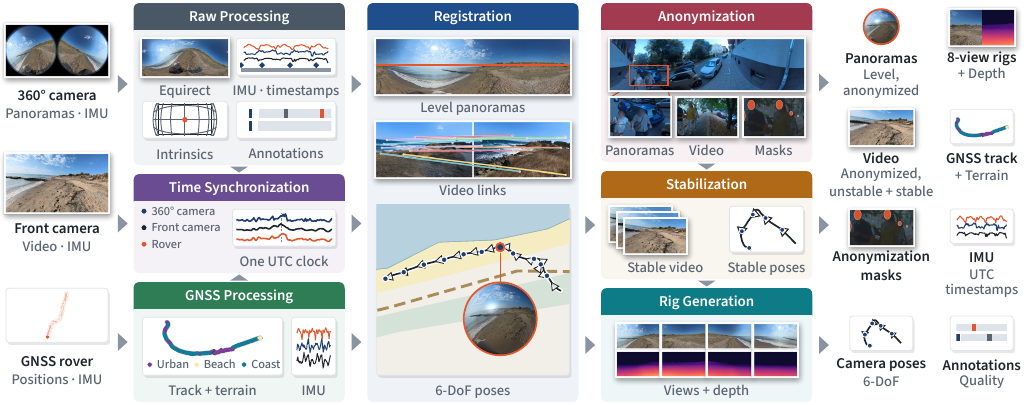}
\caption{\textbf{Processing pipeline.} The raw capture of the three devices
(left) passes through seven stages (middle), each shown with an example of
its output; arrows between stages show which stage feeds which. The processed data is listed on the right.
}
\label{fig:pipeline}
\vspace{-12pt}
\end{figure*}

The pipeline (\cref{fig:pipeline}) is a set of processors, each with declared inputs and outputs, grouped into seven stages. All run per capture day, and we release their code with the data.

\noindent\textbf{Raw Data Processing.}
We record 37,250 panoramas, 315 videos totaling 102.6~h, and 439.4~km of GPS tracks over 456.9~km walked. Filling a 3.9~km GPS gap via SLAM yields 430.2~km of imagery with positions, the length reported throughout. We manually separate calibration footage, flag captures around camera stops, restarts and adjustments for exclusion, and annotate occlusions; all excluded captures remain in the raw dataset. Panoramas are stitched into $11904\times5952$ equirectangular images. For 1,448 panoramas (3.9\%) affected by a loose lens guard, we re-stitch and inpaint the affected regions, providing repair masks. We extract capture time and  1kHz IMU data for panoramas, and per-frame timecodes, 1kHz camera attitude and fisheye intrinsics from videos.
More in \cref{sec:suppl_raw_processing}.

\noindent\textbf{Time Synchronization.}
We align all devices to UTC in two stages. Global synchronization uses the daily QR-code calibration and smartphone GPS logs (\cref{sec:suppl_protocol}). Since camera clocks reset at power cycles, we refine each panorama set and video recording by correlating its vertical-axis rotation rate with the GPS receiver's IMU. Corrected are 99\% of panorama sets and 96\% of videos; the remainder retain global synchronization. An independent check across 188 overlapping panorama-video pairs gives a median timing disagreement of 8.6~ms. We also calibrate the perspective camera's rotational and temporal alignment with its own IMU. Details are provided in \cref{sec:suppl_timesync}.

\begin{figure*}[t]
\centering
\includegraphics[width=\textwidth]{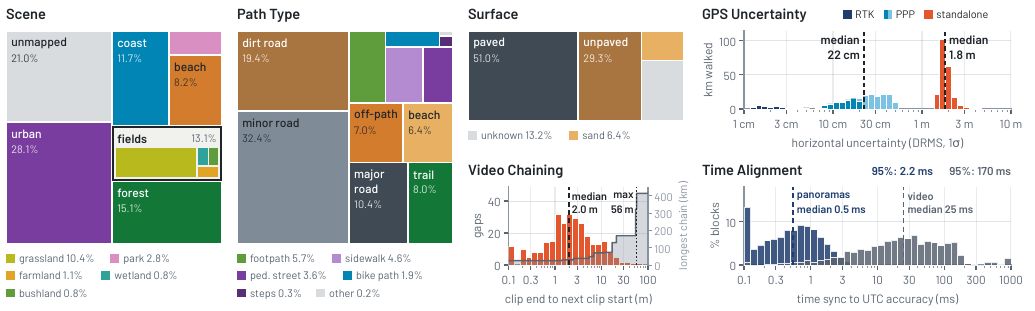}
\vspace{-5mm}
\caption{\textbf{Statistics of Journey.} Journey offers \textit{diversity} in scenes and path types, \textit{scale} through long trajectories and videos, GPS and time accuracy, leading to reliable \textit{synchronization} between panoramas and videos.}
\label{fig:stats}
\vspace{-10pt}
\end{figure*}

\noindent\textbf{GNSS Processing.}
We provide the receiver's 1~Hz track, corrected by Galileo HAS where available, alongside its 100~Hz IMU stream. Per-point timestamps and positioning quality are extracted from NMEA GGA messages, and horizontal position uncertainty (DRMS) is computed from the 1$\sigma$ errors reported in GST messages. Rewalk sessions are post-processed with RTKLIB~\cite{rtklib} and replace corresponding stretches where the tracks agree within 10~m. We annotate the track using OpenStreetMap~\cite{osm} along three complementary dimensions: scene (\eg forest, beach, urban), path type (\eg trail, sidewalk, road), and surface (\eg paved, unpaved). Their distributions in \cref{fig:stats} characterize Journey's environmental diversity, while the labels enable evaluation across different scenes and walking conditions. Annotation details are provided in \cref{sec:suppl_stats}.

\noindent\textbf{Registration.}
We register video frames and panoramas in a common local East-North-Up frame. Panoramas are leveled using IMU gravity estimates, while OKVIS2-X~\cite{okvis2x} tracks video through visual-inertial odometry with uncertainty-weighted GPS measurements. Dense RoMa~v2~\cite{edstedt2025romav2} matching and robust essential-matrix estimation using MAGSAC~\cite{barath2020magsac++} link consecutive clips, revisits and loops. These links are jointly optimized with odometry and GPS constraints in a daily pose graph, reducing median horizontal GPS residuals 
to 0.4--1.1~m. Panoramas are then registered to nearby video frames: 94.6\% obtain full 6-DoF poses with a median reprojection error of 0.5~px; the remainder receive GPS-derived positions (\cref{sec:suppl_registration}).

\noindent\textbf{Anonymization.}
We blur faces and license plates in panoramas and video using EgoBlur~\cite{egoblur}, complementing with SCRFD~\cite{guo2022scrfd}, and YOLO11~\cite{yolo11} license-plate model. Panoramas are processed in 20 overlapping perspective views, with masks refined using MobileSAM~\cite{zhang2023mobilesam}.
Implementation details are provided in \cref{sec:suppl_anonymization}.

\noindent\textbf{Stabilization.}
We stabilize the unstabilized front camera video offline with Gyroflow~\cite{gyroflow} from the camera's own attitude stream, lens profile and rolling-shutter readout, producing high-bitrate pinhole video with a fixed $90.0^\circ\times58.7^\circ$ field of view. Registered poses are updated using per-frame stabilizing rotations, preserving camera positions.

\noindent\textbf{Rig generation.}
For grounding world models, we convert each gravity-leveled panorama into eight $1920\times1080$ pinhole views with a $122^\circ\times91^\circ$ field of view, spaced $45^\circ$ apart in yaw along the horizon, starting in the walking direction. Depth Anything 3~\cite{lin2025da3} jointly estimates metric depth across all views for consistency in overlapping regions. Depth maps are stored losslessly.

\noindent\textbf{Output Dataset.}
\Cref{fig:stats} summarizes Journey's scene, path and surface diversity, positioning uncertainty, synchronization and video chaining. Median receiver-reported horizontal uncertainty is 22~cm for corrected GPS points and 1.8~m for uncorrected points (\cref{sec:suppl_stats}). 
Block-wise timing estimates relative to the GPS IMU deviate from the applied corrections by a median of 0.5~ms for panoramas and 25~ms for video (\cref{sec:suppl_stats_timesync}).
Consecutive video clips are separated by a median of 2.0~m and at most 56~m, enabling them to be
linked into longer trajectories (\cref{tab:dataset_comparison}).

\section{Applications}

\subsection{Geographically Grounded World Models}
\label{sec:wm}

We introduce \textbf{Journey-WorldBench} to evaluate real-world grounding and scene consistency in world models with spatial memory. We then study how Journey's paired video and panoramas enable grounding in real walking scenes through training strategies and finetuning an existing model.

\noindent\textbf{Experimental Setup.} Journey-WorldBench comprises 80 clips from three held-out capture days, 20 each of fields, beach, forest and urban scenes (\cref{sec:suppl_wm_sets}). Given 7.7~s of ground-truth context and the panoramas captured during each clip, models generate video along the recorded camera path; we evaluate the subsequent 28.8~s using mPSNR, mLPIPS, DreamSim, RotErr and TransErr (\cref{sec:suppl_wm_eval}).
We evaluate three open models with pointcloud memory~\cite{ren2025gen3c,zhao2026spatia,wu2025spmem} and one with image memory~\cite{yu2026worldcrafter}, incorporating panoramas into their respective memories through depth reprojection and reference images. For explicit panoramic grounding, we reimplement SWM~\cite{seo2026swm} as SWM-J (\cref{sec:suppl_wm_train}). Models retain their sampler settings.

To compare training data strategies, following SWM~\cite{seo2026swm}, we construct a synthetic CARLA~\cite{dosovitskiy2017carla} dataset with pedestrian, car and flyover trajectories (\cref{sec:suppl_wm_sets}) and generate video between consecutive panoramas using an interpolator trained on Journey (\cref{sec:suppl_wm_interp}). We compare these sources and their combinations with Journey's real paired panoramas and video, using both stabilized and unstabilized recordings.

\noindent\textbf{Journey-WorldBench Results.}
Real panoramas change zero-shot mPSNR by at most 0.35~dB over native imagined memory, suggesting that existing methods can follow real grounding, but only to a limited extent. Pointcloud-based methods struggle with camera control. WorldCrafter's image memory yields better perceptual fidelity and pose accuracy, suggesting that dense pointcloud requirements limit sparse panorama use. Long rollouts also reveal growing pointcloud caches and slower generation. Training on Journey improves grounding: finetuning WorldCrafter reduces translation error by 40\%, while SWM-J achieves the highest mPSNR with comparable pose accuracy, highlighting the value of learning from sparse real observations.

\noindent\textbf{Consistency.}
We evaluate consistency by revisiting identical camera poses after a return loop on 40 test clips (\cref{tab:wm_consistency}) and comparing with the ground truth. All methods lose fidelity on return, and better initial fidelity does not guarantee better revisit consistency. Among zero-shot models, GEN3C and Spatia are more robust to revisits, though this advantage does not extend to all pointcloud methods. Training on Journey considerably narrows the gap between passes, but deviations persist. Similar fidelity scores can conceal large differences in camera-pose accuracy, making both necessary for assessing consistency. We additionally evaluate detours from the recorded path in \cref{sec:suppl_wm_deviation}.

\noindent\textbf{Training Data Strategies.}
Real paired video and panoramas substantially outperform the alternative training strategies (\cref{tab:wm_eval}), improving mPSNR by 3.4~dB and cutting rotation error sevenfold versus interpolated video. Video alone also falls short, highlighting the value of synchronized real grounding. Synthetic data offers little benefit for walking scenes, consistent with its urban setting and limited motion diversity, but helps on urban driving data such as MARS (\cref{sec:driving_embodiment_eval}). Adding unstabilized footage improves even stabilized test results, demonstrating the benefit of motion diversity. Qualitatively, it relies less on reprojections, suggesting greater use of camera poses and temporal context.

\begin{figure}[t]
\centering
\includegraphics[width=\columnwidth]{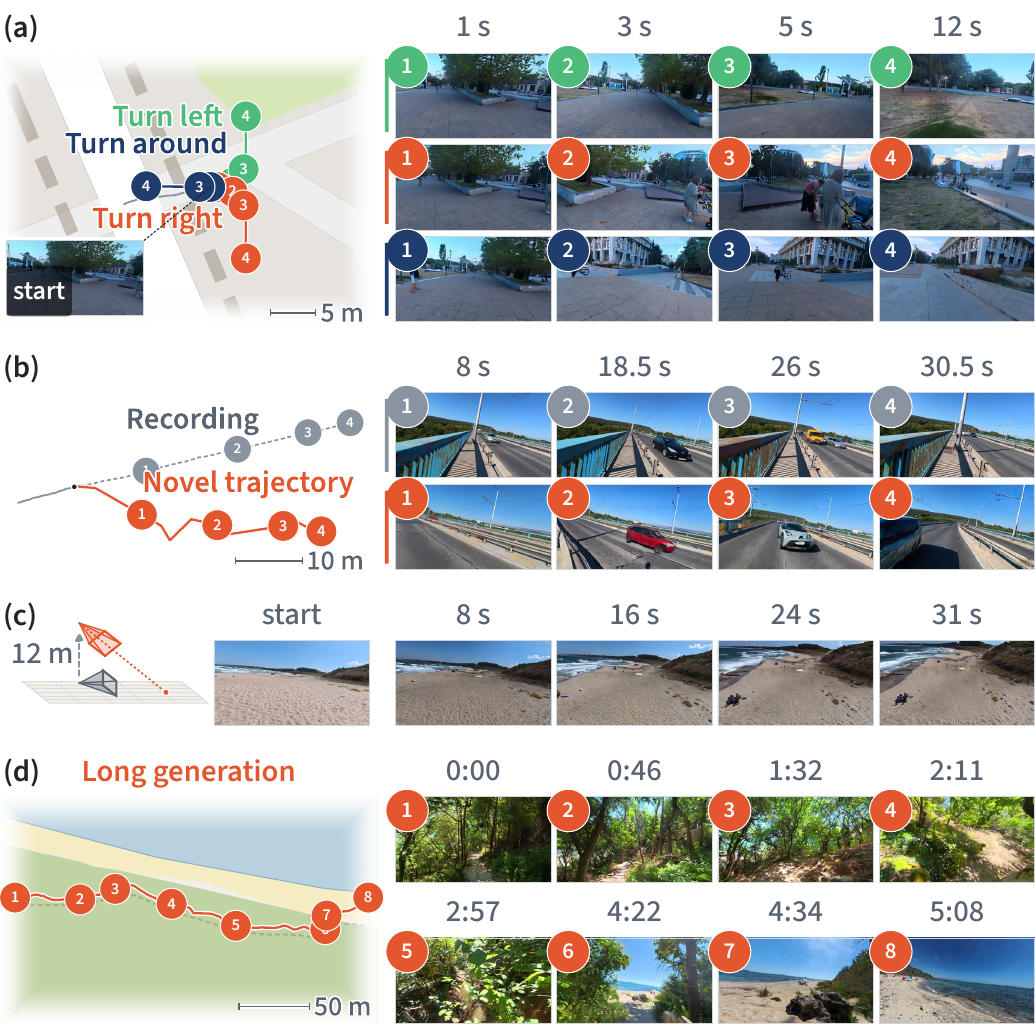}
\caption{\textbf{Grounded World Model Capabilities.} Journey enables generation of arbitrary camera trajectories (a,b,c) in real world scenes with moving objects and dynamic motion, including on long trajectories (d) (290~m route).
}
\label{fig:qualitative}
\vspace{-12pt}
\end{figure}

\noindent\textbf{Grounded World Model Capabilities .}
Training on Journey enables exploration of real places along novel camera trajectories while the scene evolves, with crashing waves, moving cars and pedestrians (\cref{fig:qualitative}). These capabilities extend to long grounded rollouts: in our 5~min examples, generation quality stabilizes within the first minute and remains steady thereafter (\cref{sec:suppl_wm_long}).

\begin{table}[t]
\centering
\caption{\textbf{Grounded world model evaluation.} 
Real-panorama grounding vs.\ each method's imagined memory. Existing methods show limited consistency, which training on our data improves.
}
\vspace{-3mm}
\setlength{\tabcolsep}{4pt}
\resizebox{\linewidth}{!}{%
\begin{tabular}{ll rrrrr}
\toprule
Method & Grounding
& DreamSim$\downarrow$ & mLPIPS$\downarrow$ & mPSNR$\uparrow$ & RotErr$\downarrow$ & TransErr$\downarrow$ \\
\midrule
\multicolumn{7}{l}{\textit{Zero-shot}} \\
SPMem~\cite{wu2025spmem} & Imagined
& \underline{0.394} & \underline{0.672} & \underline{12.61} & 0.068 & 0.316 \\
\textcolor{gray}{Points} & Real
& 0.416 & 0.684 & 12.30 & 0.091 & 0.353 \\
\hdashline[0.5pt/2pt]
Spatia~\cite{zhao2026spatia} & Imagined
& \underline{0.247} & \underline{0.574} & \underline{\textbf{12.93}} & 0.094 & 0.238 \\
\textcolor{gray}{Points + refs.} & Real
& 0.275 & 0.585 & 12.66 & 0.166 & 0.315 \\
\hdashline[0.5pt/2pt]
GEN3C~\cite{ren2025gen3c} & Imagined
& 0.278 & 0.615 & 12.63 & 0.052 & 0.294 \\
\textcolor{gray}{Points} & Real
& \underline{0.261} & \underline{0.608} & \underline{12.81} & 0.047 & 0.260 \\
\hdashline[0.5pt/2pt]
WorldCrafter~\cite{yu2026worldcrafter} & Imagined
& 0.255 & 0.569 & 12.39 & \textbf{0.026} & \textbf{0.072} \\
\textcolor{gray}{Memory frames} & Real
& \underline{\textbf{0.245}} & \underline{\textbf{0.560}} & \underline{12.74} & 0.027 & 0.077 \\
\midrule
\multicolumn{7}{l}{\textit{Trained on Journey}} \\
WorldCrafter-ft & Imagined
& 0.213 & 0.535 & 13.09 & \textbf{0.018} & \textbf{0.044} \\
\textcolor{gray}{Memory frames} & Real
& \underline{0.178} & \underline{0.512} & \underline{13.90} & \textbf{0.018} & \textbf{0.046} \\
\hdashline[0.5pt/2pt]
SWM-J & None
& 0.203 & 0.560 & 12.76 & 0.040 & 0.079 \\
\textcolor{gray}{Reproj. + refs.} & Real
& \underline{\textbf{0.123}} & \underline{\textbf{0.483}} & \underline{\textbf{14.94}} & \textbf{0.019} & \textbf{0.045} \\
\bottomrule
\end{tabular}%
}
\label{tab:wm_baselines}
\vspace{-5pt}
\end{table}

\begin{table}[t]
\centering
\caption{\textbf{Consistency of world model generations.} Revisit: first / second pass at identical poses.
Better initial fidelity does not guarantee better revisit consistency, which improves with Journey training but remains challenging. }
\vspace{-3mm}
\setlength{\tabcolsep}{3pt}
\resizebox{\linewidth}{!}{%
\begin{tabular}{l rrrrr}
\toprule
Method & DreamSim$\downarrow$ & mLPIPS$\downarrow$ & mPSNR$\uparrow$ & RotErr$\downarrow$ & TransErr$\downarrow$ \\
\midrule
SPMem & 0.179\,/\,0.589 & 0.559\,/\,0.787 & 15.02\,/\,11.47 & 0.086\,/\,1.442 & 1.31\,/\,4.85 \\
WorldCrafter & 0.109\,/\,0.302 & 0.482\,/\,0.559 & 15.25\,/\,12.21 & 0.027\,/\,0.325 & 0.54\,/\,2.90 \\
Spatia & 0.131\,/\,0.205 & 0.494\,/\,0.558 & 14.39\,/\,13.31 & 0.132\,/\,0.315 & 1.17\,/\,2.22 \\
GEN3C & 0.163\,/\,0.269 & 0.547\,/\,0.626 & 14.72\,/\,\textbf{13.74} & 0.159\,/\,0.745 & 2.24\,/\,9.09 \\
WorldCrafter-ft & 0.097\,/\,0.187 & 0.447\,/\,0.567 & 15.77\,/\,12.30 & 0.019\,/\,0.173 & 0.37\,/\,2.34 \\
SWM-J & \textbf{0.089}\,/\,\textbf{0.155} & \textbf{0.423}\,/\,\textbf{0.557} & \textbf{16.26}\,/\,13.62 & \textbf{0.016}\,/\,\textbf{0.082} & \textbf{0.23}\,/\,\textbf{1.67} \\
\bottomrule
\end{tabular}%
}
\label{tab:wm_consistency}
\vspace{-12pt}
\end{table}

\begin{table}[t]
\centering
\caption{\textbf{Training data strategies for grounded world models.} Using our real grounding provides significant improvement over synthetic, generated and non-synchronized data. Video with more motion improves the scores even on smooth video. }
\vspace{-3mm}
\setlength{\tabcolsep}{4pt}
\resizebox{\linewidth}{!}{%
\begin{tabular}{lll rrrrr}
\toprule
Method & Pano. & Video
& DreamSim$\downarrow$ & mLPIPS$\downarrow$ & mPSNR$\uparrow$ & RotErr$\downarrow$ & TransErr$\downarrow$ \\
\midrule
\multicolumn{8}{l}{\textit{Panoramas only}} \\
Oracle & Real & \xmark
& 0.529 & 0.716 & 7.66 & 0.072 & 0.260 \\
SWM-J (5k) & Real & Int
& 0.257 & 0.655 & 11.17 & 0.156 & 0.306 \\
SWM-J (5k) & Real+Syn & Int+Syn
& 0.261 & 0.657 & 11.13 & 0.150 & 0.311 \\
\midrule
\multicolumn{8}{l}{\textit{Video only}} \\
SWM-J (5k) & \xmark & Real
& 0.186 & 0.542 & 13.11 & 0.028 & 0.072 \\
\midrule
\multicolumn{8}{l}{\textit{Panoramas + Video}} \\
SWM-J (5k) & Real+Syn & Int+Syn+Real
& 0.261 & 0.659 & 11.20 & 0.158 & 0.293 \\
SWM-J (5k) & Real+Syn & Real+Syn
& 0.149 & 0.527 & 13.99 & 0.027 & 0.062 \\
SWM-J (5k) & Real & Real (stab.)
& 0.135 & 0.513 & 14.28 & 0.023 & 0.063 \\
SWM-J (5k) & Real & Real
& \textbf{0.133} & \textbf{0.503} & \textbf{14.62} & \textbf{0.021} & \textbf{0.052} \\
SWM-J (10k) & Real & Real
& \textbf{0.123} & \textbf{0.483} & \textbf{14.94} & \textbf{0.019} & \textbf{0.045} \\
\bottomrule
\end{tabular}%
}
\label{tab:wm_eval}
\vspace{-5pt}
\end{table}

\subsection{Long-Horizon SLAM Evaluation}
We introduce \textit{Journey-SlamBench}, a benchmark built on the Journey dataset to evaluate the robustness and scalability of SLAM and VIO methods across diverse terrains and long trajectories.
Our evaluation addresses two questions: (i) how do terrain characteristics affect localization accuracy and tracking reliability? (ii) how does performance change with increasing trajectory length?
We evaluate established and state-of-the-art methods to characterize terrain-dependent failure modes and their ability to maintain accurate, continuous localization over extended duration.

\noindent\textbf{Benchmark details.}
Journey-SlamBench uses unstabilized video and inertial recordings from three days (\cref{sec:suppl_slam}). The terrain subset contains 32 five-minute segments, evenly split across fields, beaches, forests, and urban terrain; the long-horizon subset adds 24 recordings of 20--70 minutes and three day-long streams. We evaluate seven established SLAM and VIO methods with fixed, GNSS-free inputs and no Journey-specific tuning. We report absolute trajectory error (ATE) as horizontal RMSE against GNSS, and relative pose error (RPE) over 100~m windows.

\begin{table*}[t]
\centering
\caption{\textbf{Comparison of SLAM across terrains.} Lower is better. \textbf{ATE:} trajectory RMSE after GNSS alignment (Sim(3) for monocular methods). \textbf{RPE:} horizontal translational RMSE over 100~m windows, normalized by window length. Last row: median GNSS uncertainty.}
\resizebox{\textwidth}{!}{%
\begin{tabular}{l rr rr rr rr rr}
\toprule
 & \multicolumn{2}{c}{Fields} & \multicolumn{2}{c}{Beach} & \multicolumn{2}{c}{Forest} & \multicolumn{2}{c}{Urban} & \multicolumn{2}{c}{All} \\
\cmidrule(lr){2-3} \cmidrule(lr){4-5} \cmidrule(lr){6-7} \cmidrule(lr){8-9} \cmidrule(lr){10-11}
Method & ATE [m] & RPE [\%] & ATE [m] & RPE [\%] & ATE [m] & RPE [\%] & ATE [m] & RPE [\%] & ATE [m] & RPE [\%] \\
\midrule
OKVIS2-X~\cite{okvis2x} (VIO)             & \textbf{1.65} & \textbf{0.56} & 4.79 & 1.56 & 4.55 & 1.27 & 4.81 & 1.16 & 3.62 & \textbf{1.10} \\
OKVIS2-X ~\cite{okvis2x}(SLAM)            & 2.31 & 0.75 & 4.81 & 1.43 & 5.04 & 1.37 & 5.30 & 1.42 & 3.79 & 1.23 \\
ORB-SLAM3~\cite{ORBSLAM3_TRO} (VIO)  & 17.30 & 4.66 & 23.11 & 7.15 & 13.73 & 4.29 & 5.62 & 1.71 & 13.33 & 4.29 \\
\midrule
ORB-SLAM3~\cite{ORBSLAM3_TRO} (VO)           & 1.86 & 0.95 & 18.01$^{\dagger}$ & 16.86$^{\dagger}$  & \textbf{3.06} & \textbf{1.08} & \textbf{1.34} & \textbf{0.70} & \textbf{2.99} & 1.27 \\
DPVO~\cite{teed2023deep}                       & 5.53 & 2.17 & \textbf{2.20} & \textbf{0.76} & 5.38 & 1.90 & 4.13 & 1.59 & 3.35 & 1.42 \\
DPV-SLAM~\cite{lipson2024deep}                   & 4.86 & 2.09 & 2.31 & 0.81 & 5.32 & 1.91 & 5.42 & 1.69 & 3.88 & 1.44 \\
MASt3R-SLAM~\cite{murai2024_mast3rslam}                & 32.26 & 27.27 & 61.77 & 28.31 & 69.49 & 28.55 & 6.61 & 5.59 & 32.25 & 29.48 \\

LingBot-Map  ~\cite{chen2026geometric}               & 10.21 & 5.14 & 6.51 & 3.90 & 7.55 & 3.06 & 10.56 & 4.05 & 9.79 & 3.83 \\
AMB3R-SLAM\cite{wang2026amb3r} & 4.08 & 2.18 & 13.81 & 6.84 & 4.85 & 1.24 & 4.73 & 1.43 & 4.93 & 1.79 \\
\midrule
\textit{GNSS truth floor} & 0.55 & 0.41 & 0.41 & 0.29 & 1.66 & 0.52 & 1.17 & 0.52 & 0.64 & 0.44 \\
\bottomrule
\end{tabular}%
}
\label{tab:slam_comparison}
\end{table*}

\begin{table*}[t]
\centering
\caption{\textbf{SLAM performance across increasing run durations}, from 5-minute segments to day-long sequences (4.8–8.4 h). We report median GNSS-aligned horizontal ATE (m) and 100 m RPE (\%)}
\vspace{-3mm}
\resizebox{\textwidth}{!}{%
\begin{tabular}{l rr rr rr rr rr}
\toprule
 & \multicolumn{2}{c}{5 min [0.27 -- 0.45km ]} & \multicolumn{2}{c}{20--30 min[1.44 - 2.38 km ]} & \multicolumn{2}{c}{30--45 min[2.28 - 3.56 km]} & \multicolumn{2}{c}{45--70 min[3.36-5.10 km]} & \multicolumn{2}{c}{Day-long[ 21.9 - 36.0 km]} \\
\cmidrule(lr){2-3} \cmidrule(lr){4-5} \cmidrule(lr){6-7} \cmidrule(lr){8-9} \cmidrule(lr){10-11}
Method & ATE [m] & RPE [\%] & ATE [m] & RPE [\%] & ATE [m] & RPE [\%] & ATE [m] & RPE [\%] & ATE [m] & RPE [\%] \\
\midrule
OKVIS2-X~\cite{okvis2x} (VIO)             & 3.62 & \textbf{1.10} & 24.45 & 1.32 & \textbf{55.37} & \textbf{1.56} & \textbf{62.27} & 1.46 & 1,754 & 1.23 \\
OKVIS2-X~\cite{okvis2x} (SLAM)            & 3.79 & 1.23 & \textbf{21.93} & \textbf{1.21} & 59.14 & 1.67 & 63.63 & \textbf{1.17} & \textbf{1,501} & 1.24 \\
ORB-SLAM3~\cite{ORBSLAM3_TRO} (VIO)  & 13.33 & 4.29 & 113.84 & 5.08 & 130.95 & 10.03 & 160.50 & 6.40 &  1,618 & 4.53 \\
\midrule

ORB-SLAM3~\cite{ORBSLAM3_TRO} (VO)        & \textbf{2.99} & 1.27 & 10.70$^{\dagger}$ & 3.52 & 24.30$^{\dagger}$ & 4.10 & 15.25$^{\dagger}$  & 8.76 & 3,376 & 20.60 \\

DPVO~\cite{teed2023deep}                       & 3.35 & 1.42 & 92.90 & 9.66 & 184.53 & 7.43 & 506.86 & 9.85 & 4,158 & 27.75 \\
DPV-SLAM~\cite{lipson2024deep}                   & 3.88 & 1.44 & 95.28 & 9.70 & 191.48 & 7.51 & 193.91 & 9.87 & 4,839 & 28.93 \\

MASt3R-SLAM~\cite{murai2024_mast3rslam}                & 32.25 & 29.48 & 95.75 & 28.83 & 70.18 & 22.91 & 84.13 & 26.63 & OOM & OOM \\
LingBot-Map~\cite{chen2026geometric}               & 9.79 & 3.83 & 204.36 & 19.52 & 526.43 & 14.24 & 505.16 & 23.03 & 4,581 & 28.82 \\
AMB3R-SLAM~\cite{wang2026amb3r}  & 4.93 & 1.79 & 76.11 & 2.28 & 101.13 & 3.62 & 307.93 & 3.15 & 2,847 & 14.28 \\
\midrule
\textit{GNSS truth floor} & 0.64 & 0.44 & 0.74 & 0.47 & 2.39 & 0.52 & 2.75 & 0.29 & 3.03 & 0.41 \\
\bottomrule
\end{tabular}%
}
\label{tab:slam_long}
\vspace{-10pt}
\end{table*}

\noindent\textbf{Journey-SlamBench Results.} Terrain exposes distinct weaknesses across method families. On the \textit{beach}, sand, moving water, and strong sun glare challenge keypoint tracking and depth-prior scale estimation: ORB-SLAM3 tracks only 52\% of the trajectory, while AMB3R-SLAM incurs errors of 14--16~m, approximately $2$--$3\times$ its overall average. In contrast, the learned patch-based method DPVO achieves its lowest error on this terrain, suggesting benefits from the finely textured ground plane. Open \textit{fields} favour visual-inertial estimation (OKVIS2-X: 1.65~m), while distant horizons and repetitive grass offer limited parallax and distinctive visual features for monocular methods. Tree-lined roads and \textit{urban} scenes favour keypoint-based tracking (ORB-SLAM3: 1.3--3.1~m). After normalizing errors by each method's overall mean and averaging across methods, the beach is the most challenging terrain, followed by forest, urban scenes and fields. Methods incorporating inertial sensing exhibit more consistent errors across terrains.

OKVIS2-X maintains nearly constant local RPE as sequences lengthen, but ATE rises from 3.62 m on five-minute segments to 1.75 km on day-long runs. Loop closure reduces the latter to 1.50 km, underscoring the difficulty of maintaining global consistency along predominantly forward-moving trajectories with sparse loop-closure opportunities.
In contrast, camera-only methods exhibit substantial degradation over longer trajectories. Among these, AMB3R-SLAM shows particularly promising local accuracy, achieving an RPE of 1.79\% on five-minute segments and remaining below 4\% on runs up to 70 minutes, although it deteriorates sharply at day scale. This gap between short-term tracking accuracy and long-horizon consistency suggests incorporating inertial constraints into learning-based SLAM for robust day-scale localization.

\subsection{Cross-View Localization Beyond Roads}
Cross-view localization estimates a ground image’s geographic position and camera heading by matching it to an aerial image of the area.
Existing benchmarks for this task were recorded in cities, mostly on roads.
With \textit{Journey-CVL} we ask how well current models work with images in different terrains and off the road, and whether training on data collected by walking in diverse terrains closes the gap.

\noindent\textbf{Benchmark Details.}
Each test panorama is paired with a VIGOR-style~\cite{zhu2021vigor} aerial image with the camera near its centre. Models must find the camera's position and, unless given (known vs.\ unknown orientation~\cite{xia2023ccvpe,xia2025fg2,xia2026loc2}), its heading. Ground truth comes from GNSS and panorama registration. The test set covers 9,729 panoramas from three days and one beach segment, labeled by scene (urban, fields, forest, beach) and path type (road, dirt track, off-road). We evaluate four methods pretrained on VIGOR, zero-shot and fine-tuned on the other recordings (\cref{sec:supp_geoloc}).

\begin{table}[t]
\centering
\caption{\textbf{Journey-CVL Evaluation.} All models favor urban areas, with 2--3.5$\times$ higher errors off-road than on roads. Journey fine-tuning (FT) narrows the gap, but off-road localization remains challenging. $^\dagger$Heading within $45^\circ$. Underlined: best per block. Bold: easiest terrain/path per model. Full results: \cref{sec:supp_cvl_full}.}
\label{tab:cvl_terrain}
\setlength{\tabcolsep}{4pt}
\resizebox{\columnwidth}{!}{%
\begin{tabular}{lcccccccc}
\toprule
 & \multicolumn{8}{c}{Position error [m]} \\
\cmidrule(l){2-9}
 & All & \multicolumn{4}{c}{Terrain (median)} & \multicolumn{3}{c}{Path (median)} \\
\cmidrule(lr){2-2} \cmidrule(lr){3-6} \cmidrule(l){7-9}
Method & Mean / med. & Urban & Fields & Forest & Beach & Road & Dirt & Off-road \\
\midrule
\multicolumn{9}{l}{\textit{Known orientation}} \\
CCVPE & 15.8 / 8.6 & \textbf{5.9} & 16.6 & 15.3 & 9.5 & \textbf{5.8} & 10.2 & 19.9 \\
HC-Net$^\dagger$ & 10.7 / 7.8 & \textbf{5.1} & 15.4 & 14.9 & 7.9 & \textbf{5.1} & 13.4 & 13.5 \\
FG$^2$ & \underline{8.0} / \underline{5.3} & \textbf{4.1} & \underline{8.4} & \underline{7.0} & 7.4 & \textbf{4.0} & \underline{6.7} & \underline{10.7} \\
Loc$^2$ & 9.4 / \underline{5.3} & \textbf{\underline{3.9}} & 9.5 & 8.9 & \underline{6.8} & \textbf{\underline{3.8}} & 7.5 & 11.5 \\
\hdashline[0.5pt/2pt]
CCVPE + FT & 8.7 / 3.2 & \textbf{2.9} & 3.1 & \underline{4.8} & 3.9 & 2.8 & \textbf{\underline{2.6}} & 6.7 \\
HC-Net$^\dagger$ + FT & 7.5 / 5.4 & \textbf{4.2} & 7.4 & 10.6 & 5.6 & \textbf{4.2} & 6.3 & 9.3 \\
FG$^2$ + FT & \underline{5.3} / 3.3 & \textbf{2.8} & 3.9 & 5.1 & 3.9 & \textbf{2.8} & 3.4 & 5.7 \\
Loc$^2$ + FT & 5.7 / \underline{2.8} & \textbf{\underline{2.4}} & \underline{3.0} & 5.2 & \underline{3.5} & \textbf{\underline{2.4}} & 3.0 & \underline{4.8} \\
\midrule
\multicolumn{9}{l}{\textit{Unknown orientation}} \\
CCVPE & 13.3 / 10.4 & \textbf{7.5} & 13.4 & 13.7 & 13.0 & \textbf{7.4} & 11.8 & 15.6 \\
FG$^2$ & \underline{11.3} / 9.4 & \textbf{6.8} & 12.7 & \underline{11.6} & 12.2 & \textbf{6.7} & 11.7 & 14.3 \\
Loc$^2$ & 11.8 / \underline{8.7} & \textbf{\underline{5.7}} & \underline{12.2} & 14.3 & \underline{11.5} & \textbf{\underline{5.6}} & \underline{11.4} & \underline{14.1} \\
\hdashline[0.5pt/2pt]
CCVPE + FT & 8.2 / \underline{3.7} & \textbf{2.9} & \underline{3.6} & \underline{5.7} & 6.7 & \textbf{\underline{2.8}} & \underline{3.2} & 8.3 \\
FG$^2$ + FT & 7.4 / 5.1 & \textbf{3.9} & 5.2 & 7.1 & 7.3 & \textbf{3.9} & 4.9 & 8.2 \\
Loc$^2$ + FT & \underline{7.3} / 3.9 & \textbf{\underline{2.8}} & 4.9 & 8.3 & \underline{6.0} & \textbf{\underline{2.8}} & 4.7 & \underline{7.9} \\
\midrule
\textit{Centre guess} & 13.9 / 14.5 & 14.5 & 14.6 & 14.1 & 14.5 & 14.4 & 14.5 & 14.7 \\
\bottomrule
\end{tabular}%
}
\vspace{-15pt}
\end{table}

\noindent\textbf{Journey-CVL Results.}
Journey-CVL is challenging for all models: zero-shot errors are several times higher than on city benchmarks (Table~\ref{tab:cvl_terrain}).
The results reveal biases towards urban and road terrains, with errors increasing on dirt tracks and off-road terrain, sometimes on par with a centre-guessing oracle.
Single-view localization proves more accurate along roads than sideways, consistent with vehicle-mounted training cameras (Section~\ref{sec:supp_cvl_views}).
Fine-tuning on Journey improves all models, especially away from roads, yet the off-road error stays significantly higher than on roads.
With aerial imagery, camera, and evaluation settings held fixed, these performance differences reflect the effect of terrain, which road-only benchmarks cannot reveal.
Combining consecutive panoramas with the synchronized video's camera motion lowers every model's error by up to a quarter without retraining (\cref{sec:supp_cvl_motion}).

\section{Conclusion}
We introduced Journey, pairing 103 hours of egocentric video with 37K panoramas recorded over 430~km along a single walking route through urban and natural environments. Its diversity, scale, and spatiotemporal alignment connect an observer’s motion and changing view to the surrounding scene. We demonstrated its utility in three representative spatial intelligence tasks, including world modeling, SLAM, and cross-view geolocalization. Collected by a single person in one region and season during daylight, Journey could be extended with additional participants, locations, and capture conditions to study broader generalization. %
We hope Journey will support broader community research on understanding and modeling real environments on and beyond roads.

\section{LLM Usage Statement}
In this work, we used LLMs (Claude Opus 5.5, Fable 5.2, GPT6 Astra) to support the implementation of our experiments and data processing. We also used them to help us draft sections of the paper, to polish the writing and improve readability. We did NOT use generative AI tools to formulate any claim of our paper or design our conceptual framework. We have reviewed all AI-assisted work. We take responsibility for the final content of this work, including text, claims and figures.

\section{Acknowledgments}
This research was partially funded by the Ministry of Education and Science of Bulgaria (support for INSAIT, part of the Bulgarian National Roadmap for Research Infrastructure). This research is partially supported by the European Union’s Horizon Europe project ForeSight (Grant Agreement No. 10116852). 

{
    \small
    \bibliographystyle{ieeenat_fullname}
    \bibliography{main}

\begin{thebibliography}{58}
\providecommand{\natexlab}[1]{#1}
\providecommand{\url}[1]{\texttt{#1}}
\expandafter\ifx\csname urlstyle\endcsname\relax
  \providecommand{\doi}[1]{doi: #1}\else
  \providecommand{\doi}{doi: \begingroup \urlstyle{rm}\Url}\fi

\bibitem[gyr(2025)]{gyroflow}
Gyroflow: Video stabilization using gyroscope data.
\newblock \url{https://gyroflow.xyz}, 2025.
\newblock Version 1.6.3.

\bibitem[{\AE}gidius et~al.(2025){\AE}gidius, Hadjivelichkov, Jiao, Embley-Riches, and Kanoulas]{aegidius2025watch}
Sebastian {\AE}gidius, Dennis Hadjivelichkov, Jianhao Jiao, Jonathan Embley-Riches, and Dimitrios Kanoulas.
\newblock Watch your stepp: Semantic traversability estimation using pose projected features.
\newblock In \emph{2025 IEEE International Conference on Robotics and Automation (ICRA)}, pages 2376--2382. IEEE, 2025.

\bibitem[Agarwal et~al.(2020)Agarwal, Vora, Pandey, Williams, Kourous, and McBride]{agarwal2020ford}
Siddharth Agarwal, Ankit Vora, Gaurav Pandey, Wayne Williams, Helen Kourous, and James McBride.
\newblock Ford multi-av seasonal dataset.
\newblock \emph{The International Journal of Robotics Research}, 39\penalty0 (12):\penalty0 1367--1376, 2020.

\bibitem[Barath et~al.(2020)Barath, Noskova, Ivashechkin, and Matas]{barath2020magsac++}
Daniel Barath, Jana Noskova, Maksym Ivashechkin, and Jiri Matas.
\newblock {MAGSAC++}, a fast, reliable and accurate robust estimator.
\newblock In \emph{CVPR}, pages 1304--1312, 2020.

\bibitem[Barnes et~al.(2020)Barnes, Gadd, Murcutt, Newman, and Posner]{barnes2020oxford}
Dan Barnes, Matthew Gadd, Paul Murcutt, Paul Newman, and Ingmar Posner.
\newblock The oxford radar robotcar dataset: A radar extension to the oxford robotcar dataset.
\newblock In \emph{2020 IEEE international conference on robotics and automation (ICRA)}, pages 6433--6438. IEEE, 2020.

\bibitem[Boche et~al.(2025)Boche, Jung, Barbas~Laina, and Leutenegger]{okvis2x}
Simon Boche, Jaehyung Jung, Sebasti{\'a}n Barbas~Laina, and Stefan Leutenegger.
\newblock {OKVIS2-X}: Open keyframe-based visual-inertial {SLAM} configurable with dense depth or {LiDAR}, and {GNSS}.
\newblock \emph{IEEE Transactions on Robotics}, 41:\penalty0 6064--6083, 2025.

\bibitem[Burnett et~al.(2023)Burnett, Yoon, Wu, Li, Zhang, Lu, Qian, Tseng, Lambert, Leung, et~al.]{burnett2023boreas}
Keenan Burnett, David~J Yoon, Yuchen Wu, Andrew~Z Li, Haowei Zhang, Shichen Lu, Jingxing Qian, Wei-Kang Tseng, Andrew Lambert, Keith~YK Leung, et~al.
\newblock Boreas: A multi-season autonomous driving dataset.
\newblock \emph{The International Journal of Robotics Research}, 42\penalty0 (1-2):\penalty0 33--42, 2023.

\bibitem[Caesar et~al.(2020)Caesar, Bankiti, Lang, Vora, Liong, Xu, Krishnan, Pan, Baldan, and Beijbom]{caesar2020nuscenes}
Holger Caesar, Varun Bankiti, Alex~H Lang, Sourabh Vora, Venice~Erin Liong, Qiang Xu, Anush Krishnan, Yu Pan, Giancarlo Baldan, and Oscar Beijbom.
\newblock nuscenes: A multimodal dataset for autonomous driving.
\newblock In \emph{2020 IEEE/CVF conference on computer vision and pattern recognition (CVPR)}, pages 11618--11628. IEEE, 2020.

\bibitem[Campos et~al.(2021)Campos, Elvira, G\'omez, Montiel, and Tard\'os]{ORBSLAM3_TRO}
Carlos Campos, Richard Elvira, Juan~J. G\'omez, Jos\'e M.~M. Montiel, and Juan~D. Tard\'os.
\newblock {ORB-SLAM3}: An accurate open-source library for visual, visual-inertial and multi-map {SLAM}.
\newblock \emph{IEEE Transactions on Robotics}, 37\penalty0 (6):\penalty0 1874--1890, 2021.

\bibitem[Carlevaris-Bianco et~al.(2016)Carlevaris-Bianco, Ushani, and Eustice]{carlevaris2016university}
Nicholas Carlevaris-Bianco, Arash~K Ushani, and Ryan~M Eustice.
\newblock University of michigan north campus long-term vision and lidar dataset.
\newblock \emph{The International Journal of Robotics Research}, 35\penalty0 (9):\penalty0 1023--1035, 2016.

\bibitem[Chen et~al.(2024{\natexlab{a}})Chen, Hou, Qu, Testini, Hong, and Jiao]{chen2024360x}
Hao Chen, Yuqi Hou, Chenyuan Qu, Irene Testini, Xiaohan Hong, and Jianbo Jiao.
\newblock 360+x: A panoptic multi-modal scene understanding dataset.
\newblock In \emph{CVPR}, 2024{\natexlab{a}}.

\bibitem[Chen et~al.(2026{\natexlab{a}})Chen, Guo, Lan, Shu, Zhang, Hu, Yao, Zhang, Zhang, Rao, et~al.]{chen2026past}
Harold~Haodong Chen, Rongjin Guo, Disen Lan, Wen-Jie Shu, Hongfei Zhang, Hanzhe Hu, Shengtao Yao, Zixin Zhang, Guibin Zhang, Zhefan Rao, et~al.
\newblock The past frames the future: Memory for autoregressive video generation.
\newblock \emph{arXiv preprint arXiv:2609.28466}, 2026{\natexlab{a}}.

\bibitem[Chen et~al.(2024{\natexlab{b}})Chen, Wu, Chitta, Jaeger, Geiger, and Li]{chen2024end}
Li Chen, Penghao Wu, Kashyap Chitta, Bernhard Jaeger, Andreas Geiger, and Hongyang Li.
\newblock End-to-end autonomous driving: Challenges and frontiers.
\newblock \emph{IEEE Transactions on Pattern Analysis and Machine Intelligence}, 46\penalty0 (12):\penalty0 10164--10183, 2024{\natexlab{b}}.

\bibitem[Chen et~al.(2026{\natexlab{b}})Chen, Gao, Zhang, Chen, Xue, Wang, Rupprecht, Cao, Zhu, Shen, Yao, and Xu]{chen2026geometric}
Lin-Zhuo Chen, Jian Gao, Shangzhan Zhang, Yihang Chen, Nan Xue, Jianyuan Wang, Christian Rupprecht, Xun Cao, Xing Zhu, Yujun Shen, Yao Yao, and Yinghao Xu.
\newblock Geometric context transformer for streaming {3D} reconstruction.
\newblock In \emph{European Conference on Computer Vision (ECCV)}, pages 293--314. Springer, 2026{\natexlab{b}}.

\bibitem[Chou et~al.(2026)Chou, Herrmann, Genova, Deng, Peng, Hariharan, Zhang, Snavely, and Henzler]{chou2026cityrag}
Gene Chou, Charles Herrmann, Kyle Genova, Boyang Deng, Songyou Peng, Bharath Hariharan, Jason~Y. Zhang, Noah Snavely, and Philipp Henzler.
\newblock {CityRAG}: Stepping into a city via spatially-grounded video generation.
\newblock \emph{arXiv preprint arXiv:2604.19741}, 2026.

\bibitem[Dosovitskiy et~al.(2017)Dosovitskiy, Ros, Codevilla, Lopez, and Koltun]{dosovitskiy2017carla}
Alexey Dosovitskiy, German Ros, Felipe Codevilla, Antonio Lopez, and Vladlen Koltun.
\newblock {CARLA}: An open urban driving simulator.
\newblock In \emph{Conference on Robot Learning (CoRL)}, 2017.

\bibitem[Edstedt et~al.(2025)]{edstedt2025romav2}
Johan Edstedt et~al.
\newblock {RoMa v2}: Harder better faster denser feature matching.
\newblock \emph{arXiv preprint arXiv:2511.15706}, 2025.

\bibitem[Guo et~al.(2022)Guo, Deng, Lattas, and Zafeiriou]{guo2022scrfd}
Jia Guo, Jiankang Deng, Alexandros Lattas, and Stefanos Zafeiriou.
\newblock Sample and computation redistribution for efficient face detection.
\newblock In \emph{ICLR}, 2022.

\bibitem[Huang et~al.(2025)Huang, Xue, Pagnucco, Salim, and Song]{huang2025vision}
Renhao Huang, Hao Xue, Maurice Pagnucco, Flora~D Salim, and Yang Song.
\newblock Vision-based multi-future trajectory prediction: A survey.
\newblock \emph{IEEE Transactions on Neural Networks and Learning Systems}, 36\penalty0 (8):\penalty0 13691--13708, 2025.

\bibitem[Jocher and Qiu(2024)]{yolo11}
Glenn Jocher and Jing Qiu.
\newblock Ultralytics {YOLO11}.
\newblock \url{https://github.com/ultralytics/ultralytics}, 2024.

\bibitem[Krishnan et~al.(2025)Krishnan, Liu, Sarlin, Gentilhomme, Caruso, Monge, Newcombe, Engel, and Pollefeys]{krishnan2025lamaria}
Anusha Krishnan, Shaohui Liu, Paul-Edouard Sarlin, Oscar Gentilhomme, David Caruso, Maurizio Monge, Richard Newcombe, Jakob Engel, and Marc Pollefeys.
\newblock Benchmarking egocentric visual-inertial {SLAM} at city scale.
\newblock In \emph{ICCV}, 2025.

\bibitem[Li et~al.(2024)Li, Li, Chen, Gong, Lyu, Wang, Jiang, and Feng]{li2024mars}
Yiming Li, Zhiheng Li, Nuo Chen, Moonjun Gong, Zonglin Lyu, Zehong Wang, Peili Jiang, and Chen Feng.
\newblock Multiagent multitraversal multimodal self-driving: Open {MARS} dataset.
\newblock In \emph{CVPR}, pages 22041--22051, 2024.

\bibitem[Liao et~al.(2023)Liao, Xie, and Geiger]{liao2022kitti360}
Yiyi Liao, Jun Xie, and Andreas Geiger.
\newblock {KITTI-360}: A novel dataset and benchmarks for urban scene understanding in {2D} and {3D}.
\newblock \emph{IEEE TPAMI}, 45\penalty0 (3):\penalty0 3292--3310, 2023.

\bibitem[Lin et~al.(2026)Lin, Chen, Liew, Chen, Li, Zhao, Peng, Guo, Zhou, Shi, Feng, and Kang]{lin2025da3}
Haotong Lin, Sili Chen, Jun~Hao Liew, Donny~Y. Chen, Zhenyu Li, Yang Zhao, Sida Peng, Hengkai Guo, Xiaowei Zhou, Guang Shi, Jiashi Feng, and Bingyi Kang.
\newblock Depth anything 3: Recovering the visual space from any views.
\newblock In \emph{ICLR}, 2026.

\bibitem[Lipson et~al.(2024)Lipson, Teed, and Deng]{lipson2024deep}
Lahav Lipson, Zachary Teed, and Jia Deng.
\newblock Deep patch visual slam.
\newblock In \emph{European Conference on Computer Vision}, pages 424--440. Springer, 2024.

\bibitem[Lu et~al.(2025)Lu, Bao, Shi, Wei, Zhang, and Yang]{lu2025multimodal}
Shengyu Lu, Sheng Bao, Wenzhong Shi, Yitao Wei, Shuyu Zhang, and Daping Yang.
\newblock Multimodal sensor dataset from vehicle-mounted mobile mapping system for comprehensive urban scenes.
\newblock \emph{Scientific data}, 12\penalty0 (1):\penalty0 1411, 2025.

\bibitem[Mahendran et~al.(2026)Mahendran, King, Grimes, Yang, Zhu, Heyward, Han, Ginosar, Sun, Damen, Osindero, Snavely, Lynen, Carreira, and P{\u{a}}tr{\u{a}}ucean]{mahendran2026kilometervision}
Aravindh Mahendran, Michael King, Matthew~Koichi Grimes, Antoine Yang, Tyler Zhu, Joseph Heyward, Tengda Han, Shiry Ginosar, Chen Sun, Dima Damen, Simon Osindero, Noah Snavely, Simon Lynen, Jo{\~a}o Carreira, and Viorica P{\u{a}}tr{\u{a}}ucean.
\newblock {KilometerVision}: A new frontier for large-scale spatial intelligence in {VLMs}.
\newblock In \emph{ECCV}, 2026.

\bibitem[Murai et~al.(2025)Murai, Dexheimer, and Davison]{murai2024_mast3rslam}
Riku Murai, Eric Dexheimer, and Andrew~J. Davison.
\newblock {MASt3R-SLAM}: Real-time dense {SLAM} with {3D} reconstruction priors.
\newblock In \emph{Proceedings of the IEEE/CVF Conference on Computer Vision and Pattern Recognition}, 2025.

\bibitem[Nguyen et~al.(2024)Nguyen, Yuan, Nguyen, Yin, Cao, Xie, Wozniak, Jensfelt, Thiel, Ziegenbein, et~al.]{nguyen2024mcd}
Thien-Minh Nguyen, Shenghai Yuan, Thien~Hoang Nguyen, Pengyu Yin, Haozhi Cao, Lihua Xie, Maciej Wozniak, Patric Jensfelt, Marko Thiel, Justin Ziegenbein, et~al.
\newblock Mcd: Diverse large-scale multi-campus dataset for robot perception.
\newblock In \emph{2024 IEEE/CVF Conference on Computer Vision and Pattern Recognition (CVPR)}, pages 22304--22313. IEEE, 2024.

\bibitem[{NVIDIA}(2025)]{nvidia2025physicalai}
{NVIDIA}.
\newblock {Physical AI Autonomous Vehicles Dataset}, 2025.

\bibitem[{OpenStreetMap contributors}(2025)]{osm}
{OpenStreetMap contributors}.
\newblock {OpenStreetMap}.
\newblock \url{https://www.openstreetmap.org}, 2025.

\bibitem[Pan et~al.(2025)Pan, Harley, Engelmann, Liu, and Guibas]{pan2025lookout}
Boxiao Pan, Adam~W Harley, Francis Engelmann, C~Karen Liu, and Leonidas~J Guibas.
\newblock Lookout: Real-world humanoid egocentric navigation.
\newblock In \emph{2025 IEEE/CVF International Conference on Computer Vision (ICCV)}, pages 24977--24988. IEEE, 2025.

\bibitem[Raina et~al.(2023)Raina, Somasundaram, Zheng, Miglani, Saarinen, Meissner, Schwesinger, Pesqueira, Prasad, Miller, Gupta, Yan, Newcombe, Ren, and Parkhi]{egoblur}
Nikhil Raina, Guruprasad Somasundaram, Kang Zheng, Sagar Miglani, Steve Saarinen, Jeff Meissner, Mark Schwesinger, Luis Pesqueira, Ishita Prasad, Edward Miller, Prince Gupta, Mingfei Yan, Richard Newcombe, Carl Ren, and Omkar Parkhi.
\newblock Egoblur model, 2023.

\bibitem[Ren et~al.(2025)Ren, Shen, Huang, Ling, Lu, Nimier-David, M{\"u}ller, Keller, Fidler, and Gao]{ren2025gen3c}
Xuanchi Ren, Tianchang Shen, Jiahui Huang, Huan Ling, Yifan Lu, Merlin Nimier-David, Thomas M{\"u}ller, Alexander Keller, Sanja Fidler, and Jun Gao.
\newblock {GEN3C}: 3d-informed world-consistent video generation with precise camera control.
\newblock In \emph{CVPR}, 2025.

\bibitem[Seo et~al.(2026)Seo, Choi, Kwon, Choi, Jin, Lee, Kim, Lee, Gu, Han, Yun, Kim, and Kim]{seo2026swm}
Junyoung Seo, Hyunwook Choi, Minkyung Kwon, Jinhyeok Choi, Siyoon Jin, Gayoung Lee, Junho Kim, JoungBin Lee, Geonmo Gu, Dongyoon Han, Sangdoo Yun, Seungryong Kim, and Jin-Hwa Kim.
\newblock Seoul world model: Grounding world simulation models in a real-world metropolis.
\newblock In \emph{ECCV}, 2026.

\bibitem[Shi and Li(2022)]{shi2022beyond}
Yujiao Shi and Hongdong Li.
\newblock Beyond cross-view image retrieval: Highly accurate vehicle localization using satellite image.
\newblock In \emph{Proceedings of the IEEE/CVF Conference on Computer Vision and Pattern Recognition (CVPR)}, pages 17010--17020, 2022.

\bibitem[Shu et~al.(2025)Shu, Dong, Liu, Liu, and Wei]{shu2025overview}
Yongjie Shu, Linwei Dong, Jianfeng Liu, Cheng Liu, and Wei Wei.
\newblock Overview of terrain traversability evaluation for autonomous robots.
\newblock \emph{Journal of Field Robotics}, 42\penalty0 (5):\penalty0 1724--1765, 2025.

\bibitem[Sun et~al.(2019)Sun, Kretzschmar, Dotiwalla, Chouard, Patnaik, Tsui, Guo, Zhou, Chai, Caine, et~al.]{sun2019scalability}
P Sun, H Kretzschmar, X Dotiwalla, A Chouard, V Patnaik, P Tsui, J Guo, Y Zhou, Y Chai, B Caine, et~al.
\newblock Scalability in perception for autonomous driving: Waymo open dataset. arxiv.
\newblock \emph{arXiv preprint arXiv:1912.04838}, 2019.

\bibitem[Takasu and Yasuda(2009)]{rtklib}
Tomoji Takasu and Akio Yasuda.
\newblock Development of the low-cost {RTK-GPS} receiver with an open source program package {RTKLIB}.
\newblock In \emph{International Symposium on GPS/GNSS}, 2009.

\bibitem[Tao et~al.(2024)Tao, Munoz-Ban{\'o}n, Zhang, Wang, Fu, and Fallon]{tao2024oxford}
Yifu Tao, Miguel~Angel Munoz-Ban{\'o}n, Lintong Zhang, Jiahao Wang, Lanke Frank~Tarimo Fu, and Maurice Fallon.
\newblock The oxford spires dataset: Benchmarking large-scale lidar-visual localisation.
\newblock \emph{Reconstruction and Radiance Field Methods}, 6\penalty0 (7):\penalty0 3, 2024.

\bibitem[Teed et~al.(2023)Teed, Lipson, and Deng]{teed2023deep}
Zachary Teed, Lahav Lipson, and Jia Deng.
\newblock Deep patch visual odometry.
\newblock \emph{Advances in Neural Information Processing Systems}, 2023.

\bibitem[Wang and Agapito(2026)]{wang2026amb3r}
Hengyi Wang and Lourdes Agapito.
\newblock Amb3r-slam: Kilometer-scale slam with hierarchical backend.
\newblock \emph{arXiv preprint arXiv:2609.19518}, 2026.

\bibitem[Wang et~al.(2025)Wang, Chen, Karaev, Vedaldi, Rupprecht, and Novotny]{wang2025vggt}
Jianyuan Wang, Minghao Chen, Nikita Karaev, Andrea Vedaldi, Christian Rupprecht, and David Novotny.
\newblock Vggt: Visual geometry grounded transformer.
\newblock In \emph{2025 IEEE/CVF Conference on Computer Vision and Pattern Recognition (CVPR)}, pages 5294--5306. IEEE, 2025.

\bibitem[Wang et~al.(2026)Wang, Ze, Liu, and Kennedy]{wang2026learning}
Weizhuo Wang, Yanjie Ze, C~Karen Liu, and Monroe Kennedy.
\newblock Learning humanoid navigation from human data.
\newblock \emph{IEEE Robotics and Automation Letters}, 2026.

\bibitem[Wang et~al.(2023)Wang, Xu, Cui, Wan, and Zhang]{wang2023hcnet}
Xiaolong Wang, Runsen Xu, Zuofan Cui, Zeyu Wan, and Yu Zhang.
\newblock Fine-grained cross-view geo-localization using a correlation-aware homography estimator, 2023.

\bibitem[Wu et~al.(2025)Wu, Yang, Po, Xu, Liu, Lin, and Wetzstein]{wu2025spmem}
Tong Wu, Shuai Yang, Ryan Po, Yinghao Xu, Ziwei Liu, Dahua Lin, and Gordon Wetzstein.
\newblock Video world models with long-term spatial memory.
\newblock In \emph{NeurIPS}, 2025.

\bibitem[Xia and Alahi(2025)]{xia2025fg2}
Zimin Xia and Alexandre Alahi.
\newblock Fg{\textasciicircum}2: Fine-grained cross-view localization by fine-grained feature matching.
\newblock In \emph{Proceedings of the IEEE/CVF Conference on Computer Vision and Pattern Recognition (CVPR)}, pages 6362--6372, 2025.

\bibitem[Xia et~al.(2023)Xia, Booij, and Kooij]{xia2023ccvpe}
Zimin Xia, Olaf Booij, and Julian F.~P. Kooij.
\newblock Convolutional cross-view pose estimation, 2023.

\bibitem[Xia et~al.(2026{\natexlab{a}})Xia, Xu, and Alahi]{xia2026loc2}
Zimin Xia, Chenghao Xu, and Alexandre Alahi.
\newblock Loc$^2$: Interpretable cross-view localization via depth-lifted local feature matching, 2026{\natexlab{a}}.

\bibitem[Xia et~al.(2026{\natexlab{b}})Xia, Zaffar, Fu, Alahi, and Kooij]{xia2026opencvl}
Zimin Xia, Mubariz Zaffar, Junsheng Fu, Alexandre Alahi, and Julian F.~P. Kooij.
\newblock Opencvl: An open, diverse, and large-scale dataset for fine-grained cross-view localization, 2026{\natexlab{b}}.

\bibitem[Xiong et~al.(2025)Xiong, Huang, Yu, Chen, Wang, Xia, and Pei]{xiong2025sensing}
Chaoran Xiong, Yulong Huang, Fangwen Yu, Changhao Chen, Yue Wang, Songpengchen Xia, and Ling Pei.
\newblock Sensing, social, and motion intelligence in embodied navigation: A comprehensive survey.
\newblock \emph{arXiv preprint arXiv:2508.15354}, 2025.

\bibitem[Yeshwanth et~al.(2023)Yeshwanth, Liu, Nie{\ss}ner, and Dai]{yeshwanth2023scannet++}
Chandan Yeshwanth, Yueh-Cheng Liu, Matthias Nie{\ss}ner, and Angela Dai.
\newblock Scannet++: A high-fidelity dataset of 3d indoor scenes.
\newblock In \emph{2023 IEEE/CVF International Conference on Computer Vision (ICCV)}, pages 12--22. IEEE, 2023.

\bibitem[Yu et~al.(2026)Yu, Liu, Hu, Yuan, Feng, Zhou, Huang, Wang, Zhao, Luo, and Shan]{yu2026worldcrafter}
Wangbo Yu, Kunhao Liu, Wenbo Hu, Shenghai Yuan, Chaoran Feng, Haiyang Zhou, Yukun Huang, Yiran Wang, Wang Zhao, Yingmin Luo, and Ying Shan.
\newblock {WorldCrafter}: Consistent video world model with implicit 3d-aware memory.
\newblock \emph{arXiv preprint arXiv:2609.24984}, 2026.

\bibitem[Zhang et~al.(2023)Zhang, Han, Qiao, Kim, Bae, Lee, and Hong]{zhang2023mobilesam}
Chaoning Zhang, Dongshen Han, Yu Qiao, Jung~Uk Kim, Sung-Ho Bae, Seungkyu Lee, and Choong~Seon Hong.
\newblock Faster segment anything: Towards lightweight {SAM} for mobile applications.
\newblock \emph{arXiv preprint arXiv:2306.14289}, 2023.

\bibitem[Zhang et~al.(2025)Zhang, Li, Chen, Xu, Liu, Wang, Long, Liang, Xu, Su, et~al.]{zhang2025advances}
Jiahui Zhang, Yuelei Li, Anpei Chen, Muyu Xu, Kunhao Liu, Jianyuan Wang, Xiao-Xiao Long, Hanxue Liang, Zexiang Xu, Hao Su, et~al.
\newblock Advances in feed-forward 3d reconstruction and view synthesis: A survey.
\newblock In \emph{Computer Graphics Forum}, page e70494. Wiley Online Library, 2025.

\bibitem[Zhao et~al.(2026)Zhao, Wei, Liu, Zhang, Xu, and Lu]{zhao2026spatia}
Jinjing Zhao, Fangyun Wei, Zhening Liu, Hongyang Zhang, Chang Xu, and Yan Lu.
\newblock Spatia: Video generation with updatable spatial memory.
\newblock In \emph{CVPR}, 2026.

\bibitem[Zheng et~al.(2026)Zheng, Huang, Dai, Liu, Chen, Peng, Yang, Zhang, Wang, Wysocki, and Stiefelhagen]{zheng2026seqloc}
Junwei Zheng, Yun Huang, Ruize Dai, Ruiping Liu, Yufan Chen, Kunyu Peng, Kailun Yang, Jiaming Zhang, Guangming Wang, Olaf Wysocki, and Rainer Stiefelhagen.
\newblock Seqloc: Beyond the single frame for cross-view geo-localization in feature-sparse scenes, 2026.

\bibitem[Zhu et~al.(2021)Zhu, Yang, and Chen]{zhu2021vigor}
Sijie Zhu, Taojiannan Yang, and Chen Chen.
\newblock Vigor: Cross-view image geo-localization beyond one-to-one retrieval, 2021.

\end{thebibliography}


\begin{thebibliography}{35}
\providecommand{\natexlab}[1]{#1}
\providecommand{\url}[1]{\texttt{#1}}
\expandafter\ifx\csname urlstyle\endcsname\relax
  \providecommand{\doi}[1]{doi: #1}\else
  \providecommand{\doi}{doi: \begingroup \urlstyle{rm}\Url}\fi

\bibitem[zxi(2025)]{zxingcpp}
zxing-cpp: {C++} port of the {ZXing} barcode library.
\newblock \url{https://github.com/zxing-cpp/zxing-cpp}, 2025.

\bibitem[Boche et~al.(2025)Boche, Jung, Barbas~Laina, and Leutenegger]{okvis2x}
Simon Boche, Jaehyung Jung, Sebasti{\'a}n Barbas~Laina, and Stefan Leutenegger.
\newblock {OKVIS2-X}: Open keyframe-based visual-inertial {SLAM} configurable with dense depth or {LiDAR}, and {GNSS}.
\newblock \emph{IEEE Transactions on Robotics}, 41:\penalty0 6064--6083, 2025.

\bibitem[Campos et~al.(2021)Campos, Elvira, G\'omez, Montiel, and Tard\'os]{ORBSLAM3_TRO}
Carlos Campos, Richard Elvira, Juan~J. G\'omez, Jos\'e M.~M. Montiel, and Juan~D. Tard\'os.
\newblock {ORB-SLAM3}: An accurate open-source library for visual, visual-inertial and multi-map {SLAM}.
\newblock \emph{IEEE Transactions on Robotics}, 37\penalty0 (6):\penalty0 1874--1890, 2021.

\bibitem[Carion et~al.(2025)]{carion2025sam3}
Nicolas Carion et~al.
\newblock {SAM} 3: Segment anything with concepts.
\newblock \emph{arXiv preprint arXiv:2511.16719}, 2025.

\bibitem[Chen et~al.(2026)Chen, Gao, Zhang, Chen, Xue, Wang, Rupprecht, Cao, Zhu, Shen, Yao, and Xu]{chen2026geometric}
Lin-Zhuo Chen, Jian Gao, Shangzhan Zhang, Yihang Chen, Nan Xue, Jianyuan Wang, Christian Rupprecht, Xun Cao, Xing Zhu, Yujun Shen, Yao Yao, and Yinghao Xu.
\newblock Geometric context transformer for streaming {3D} reconstruction.
\newblock In \emph{European Conference on Computer Vision (ECCV)}, pages 293--314. Springer, 2026.

\bibitem[Dosovitskiy et~al.(2017)Dosovitskiy, Ros, Codevilla, Lopez, and Koltun]{dosovitskiy2017carla}
Alexey Dosovitskiy, German Ros, Felipe Codevilla, Antonio Lopez, and Vladlen Koltun.
\newblock {CARLA}: An open urban driving simulator.
\newblock In \emph{Conference on Robot Learning (CoRL)}, 2017.

\bibitem[Fervers et~al.(2023)Fervers, Bullinger, Bodensteiner, Arens, and Stiefelhagen]{fervers2023uncertainty}
Florian Fervers, Sebastian Bullinger, Christoph Bodensteiner, Michael Arens, and Rainer Stiefelhagen.
\newblock Uncertainty-aware vision-based metric cross-view geolocalization.
\newblock In \emph{Proceedings of the IEEE/CVF Conference on Computer Vision and Pattern Recognition (CVPR)}, pages 21621--21631, 2023.

\bibitem[Fu et~al.(2023)Fu, Tamir, Sundaram, Chai, Zhang, Dekel, and Isola]{fu2023dreamsim}
Stephanie Fu, Netanel Tamir, Shobhita Sundaram, Lucy Chai, Richard Zhang, Tali Dekel, and Phillip Isola.
\newblock Dreamsim: Learning new dimensions of human visual similarity using synthetic data.
\newblock In \emph{NeurIPS}, 2023.

\bibitem[Guo et~al.(2022)Guo, Deng, Lattas, and Zafeiriou]{guo2022scrfd}
Jia Guo, Jiankang Deng, Alexandros Lattas, and Stefanos Zafeiriou.
\newblock Sample and computation redistribution for efficient face detection.
\newblock In \emph{ICLR}, 2022.

\bibitem[Ho and Salimans(2022)]{ho2022cfg}
Jonathan Ho and Tim Salimans.
\newblock Classifier-free diffusion guidance.
\newblock \emph{arXiv preprint arXiv:2207.12598}, 2022.

\bibitem[Jocher and Qiu(2024)]{yolo11}
Glenn Jocher and Jing Qiu.
\newblock Ultralytics {YOLO11}.
\newblock \url{https://github.com/ultralytics/ultralytics}, 2024.

\bibitem[Li et~al.(2024)Li, Li, Chen, Gong, Lyu, Wang, Jiang, and Feng]{li2024mars}
Yiming Li, Zhiheng Li, Nuo Chen, Moonjun Gong, Zonglin Lyu, Zehong Wang, Peili Jiang, and Chen Feng.
\newblock Multiagent multitraversal multimodal self-driving: Open {MARS} dataset.
\newblock In \emph{CVPR}, pages 22041--22051, 2024.

\bibitem[Lin et~al.(2026)Lin, Chen, Liew, Chen, Li, Zhao, Peng, Guo, Zhou, Shi, Feng, and Kang]{lin2025da3}
Haotong Lin, Sili Chen, Jun~Hao Liew, Donny~Y. Chen, Zhenyu Li, Yang Zhao, Sida Peng, Hengkai Guo, Xiaowei Zhou, Guang Shi, Jiashi Feng, and Bingyi Kang.
\newblock Depth anything 3: Recovering the visual space from any views.
\newblock In \emph{ICLR}, 2026.

\bibitem[Lipson et~al.(2024)Lipson, Teed, and Deng]{lipson2024deep}
Lahav Lipson, Zachary Teed, and Jia Deng.
\newblock Deep patch visual slam.
\newblock In \emph{European Conference on Computer Vision}, pages 424--440. Springer, 2024.

\bibitem[Murai et~al.(2025)Murai, Dexheimer, and Davison]{murai2024_mast3rslam}
Riku Murai, Eric Dexheimer, and Andrew~J. Davison.
\newblock {MASt3R-SLAM}: Real-time dense {SLAM} with {3D} reconstruction priors.
\newblock In \emph{Proceedings of the IEEE/CVF Conference on Computer Vision and Pattern Recognition}, 2025.

\bibitem[{NVIDIA}(2025)]{nvidia2025cosmos25}
{NVIDIA}.
\newblock World simulation with video foundation models for physical {AI}.
\newblock \emph{arXiv preprint arXiv:2511.00062}, 2025.

\bibitem[{OpenStreetMap contributors}(2025)]{osm}
{OpenStreetMap contributors}.
\newblock {OpenStreetMap}.
\newblock \url{https://www.openstreetmap.org}, 2025.

\bibitem[Raina et~al.(2023)Raina, Somasundaram, Zheng, Miglani, Saarinen, Meissner, Schwesinger, Pesqueira, Prasad, Miller, Gupta, Yan, Newcombe, Ren, and Parkhi]{egoblur}
Nikhil Raina, Guruprasad Somasundaram, Kang Zheng, Sagar Miglani, Steve Saarinen, Jeff Meissner, Mark Schwesinger, Luis Pesqueira, Ishita Prasad, Edward Miller, Prince Gupta, Mingfei Yan, Richard Newcombe, Carl Ren, and Omkar Parkhi.
\newblock Egoblur model, 2023.

\bibitem[Ren et~al.(2025)Ren, Shen, Huang, Ling, Lu, Nimier-David, M{\"u}ller, Keller, Fidler, and Gao]{ren2025gen3c}
Xuanchi Ren, Tianchang Shen, Jiahui Huang, Huan Ling, Yifan Lu, Merlin Nimier-David, Thomas M{\"u}ller, Alexander Keller, Sanja Fidler, and Jun Gao.
\newblock {GEN3C}: 3d-informed world-consistent video generation with precise camera control.
\newblock In \emph{CVPR}, 2025.

\bibitem[Seo et~al.(2026)Seo, Choi, Kwon, Choi, Jin, Lee, Kim, Lee, Gu, Han, Yun, Kim, and Kim]{seo2026swm}
Junyoung Seo, Hyunwook Choi, Minkyung Kwon, Jinhyeok Choi, Siyoon Jin, Gayoung Lee, Junho Kim, JoungBin Lee, Geonmo Gu, Dongyoon Han, Sangdoo Yun, Seungryong Kim, and Jin-Hwa Kim.
\newblock Seoul world model: Grounding world simulation models in a real-world metropolis.
\newblock In \emph{ECCV}, 2026.

\bibitem[Shi and Li(2022)]{shi2022beyond}
Yujiao Shi and Hongdong Li.
\newblock Beyond cross-view image retrieval: Highly accurate vehicle localization using satellite image.
\newblock In \emph{Proceedings of the IEEE/CVF Conference on Computer Vision and Pattern Recognition (CVPR)}, pages 17010--17020, 2022.

\bibitem[Suvorov et~al.(2022)Suvorov, Logacheva, Mashikhin, Remizova, Ashukha, Silvestrov, Kong, Goka, Park, and Lempitsky]{suvorov2022lama}
Roman Suvorov, Elizaveta Logacheva, Anton Mashikhin, Anastasia Remizova, Arsenii Ashukha, Aleksei Silvestrov, Naejin Kong, Harshith Goka, Kiwoong Park, and Victor Lempitsky.
\newblock Resolution-robust large mask inpainting with fourier convolutions.
\newblock In \emph{WACV}, pages 2149--2159, 2022.

\bibitem[Teed et~al.(2023)Teed, Lipson, and Deng]{teed2023deep}
Zachary Teed, Lahav Lipson, and Jia Deng.
\newblock Deep patch visual odometry.
\newblock \emph{Advances in Neural Information Processing Systems}, 2023.

\bibitem[Wang and Agapito(2026)]{wang2026amb3r}
Hengyi Wang and Lourdes Agapito.
\newblock Amb3r-slam: Kilometer-scale slam with hierarchical backend.
\newblock \emph{arXiv preprint arXiv:2609.19518}, 2026.

\bibitem[Wang et~al.(2023)Wang, Xu, Cui, Wan, and Zhang]{wang2023hcnet}
Xiaolong Wang, Runsen Xu, Zuofan Cui, Zeyu Wan, and Yu Zhang.
\newblock Fine-grained cross-view geo-localization using a correlation-aware homography estimator, 2023.

\bibitem[Wu et~al.(2025)Wu, Yang, Po, Xu, Liu, Lin, and Wetzstein]{wu2025spmem}
Tong Wu, Shuai Yang, Ryan Po, Yinghao Xu, Ziwei Liu, Dahua Lin, and Gordon Wetzstein.
\newblock Video world models with long-term spatial memory.
\newblock In \emph{NeurIPS}, 2025.

\bibitem[Xia and Alahi(2025)]{xia2025fg2}
Zimin Xia and Alexandre Alahi.
\newblock Fg{\textasciicircum}2: Fine-grained cross-view localization by fine-grained feature matching.
\newblock In \emph{Proceedings of the IEEE/CVF Conference on Computer Vision and Pattern Recognition (CVPR)}, pages 6362--6372, 2025.

\bibitem[Xia et~al.(2023)Xia, Booij, and Kooij]{xia2023ccvpe}
Zimin Xia, Olaf Booij, and Julian F.~P. Kooij.
\newblock Convolutional cross-view pose estimation, 2023.

\bibitem[Xia et~al.(2026)Xia, Xu, and Alahi]{xia2026loc2}
Zimin Xia, Chenghao Xu, and Alexandre Alahi.
\newblock Loc$^2$: Interpretable cross-view localization via depth-lifted local feature matching, 2026.

\bibitem[Yu et~al.(2026)Yu, Liu, Hu, Yuan, Feng, Zhou, Huang, Wang, Zhao, Luo, and Shan]{yu2026worldcrafter}
Wangbo Yu, Kunhao Liu, Wenbo Hu, Shenghai Yuan, Chaoran Feng, Haiyang Zhou, Yukun Huang, Yiran Wang, Wang Zhao, Yingmin Luo, and Ying Shan.
\newblock {WorldCrafter}: Consistent video world model with implicit 3d-aware memory.
\newblock \emph{arXiv preprint arXiv:2609.24984}, 2026.

\bibitem[Zhang et~al.(2018)Zhang, Isola, Efros, Shechtman, and Wang]{zhang2018lpips}
Richard Zhang, Phillip Isola, Alexei~A. Efros, Eli Shechtman, and Oliver Wang.
\newblock The unreasonable effectiveness of deep features as a perceptual metric.
\newblock In \emph{CVPR}, 2018.

\bibitem[Zhang et~al.(2022)Zhang, Sun, Jiang, Yu, Weng, Yuan, Luo, Liu, and Wang]{zhang2022bytetrack}
Yifu Zhang, Peize Sun, Yi Jiang, Dongdong Yu, Fucheng Weng, Zehuan Yuan, Ping Luo, Wenyu Liu, and Xinggang Wang.
\newblock {ByteTrack}: Multi-object tracking by associating every detection box.
\newblock In \emph{ECCV}, 2022.

\bibitem[Zhao et~al.(2026)Zhao, Wei, Liu, Zhang, Xu, and Lu]{zhao2026spatia}
Jinjing Zhao, Fangyun Wei, Zhening Liu, Hongyang Zhang, Chang Xu, and Yan Lu.
\newblock Spatia: Video generation with updatable spatial memory.
\newblock In \emph{CVPR}, 2026.

\bibitem[Zheng et~al.(2026)Zheng, Huang, Dai, Liu, Chen, Peng, Yang, Zhang, Wang, Wysocki, and Stiefelhagen]{zheng2026seqloc}
Junwei Zheng, Yun Huang, Ruize Dai, Ruiping Liu, Yufan Chen, Kunyu Peng, Kailun Yang, Jiaming Zhang, Guangming Wang, Olaf Wysocki, and Rainer Stiefelhagen.
\newblock Seqloc: Beyond the single frame for cross-view geo-localization in feature-sparse scenes, 2026.

\bibitem[Zhu et~al.(2021)Zhu, Yang, and Chen]{zhu2021vigor}
Sijie Zhu, Taojiannan Yang, and Chen Chen.
\newblock Vigor: Cross-view image geo-localization beyond one-to-one retrieval, 2021.

\end{thebibliography}
}

\clearpage
\setcounter{page}{1}
\maketitlesupplementary
\setcounter{section}{0}
\renewcommand{\thesection}{\Alph{section}}
\setcounter{figure}{0}
\renewcommand{\thefigure}{S\arabic{figure}}
\setcounter{table}{0}
\renewcommand{\thetable}{S\arabic{table}}
\renewcommand{\theHsection}{supp.\Alph{section}}
\renewcommand{\theHfigure}{supp.\arabic{figure}}
\renewcommand{\theHtable}{supp.\arabic{table}}

  \definecolor{cOKVIS}{HTML}{2A78D6}
  \definecolor{cORB}{HTML}{EB6834}
  \definecolor{cDPVO}{HTML}{1BAF7A}
  \definecolor{cMASt3R}{HTML}{EDA100}
  \definecolor{cAMB3R}{HTML}{E87BA4}
  \definecolor{cLingBot}{HTML}{008300}
  \DeclareRobustCommand{\trajsolid}[1]{\tikz[baseline=-0.6ex]\draw[#1,line width=1.2pt] (0,0)
  -- (1.2em,0);}
  \DeclareRobustCommand{\trajdashed}[1]{\tikz[baseline=-0.6ex]\draw[#1,line width=1.2pt,dash
  pattern=on 2.4pt off 1.6pt] (0,0) -- (1.2em,0);}

\makeatletter
\newwrite\supp@bibout
\begingroup                                   %
  \let\citation\@gobble \let\bibstyle\@gobble \let\bibdata\@gobble
  \def\supp@bibcite#1#2{\global\@namedef{supp@num@#1}{#2}}
  \InputIfFileExists{suppref.aux}{}{}
\endgroup
\if@filesw
  \immediate\openout\supp@bibout=suppref.aux
  \immediate\write\supp@bibout{\string\bibstyle{ieeenat_fullname}}
  \immediate\write\supp@bibout{\string\bibdata{main}}
\fi
\def\supp@citeone#1{%
  \if@filesw\immediate\write\supp@bibout{\string\citation{#1}}\fi
  \@ifundefined{supp@num@#1}{\textbf{?}\G@refundefinedtrue
    \@latex@warning{Supplementary citation `#1' undefined}}%
  {\hyperlink{suppcite.#1}{\@nameuse{supp@num@#1}}}}
\DeclareRobustCommand\supp@cite[1]{\leavevmode[\def\supp@sep{}%
  \@for\supp@key:=#1\do{\supp@sep\def\supp@sep{, }\edef\supp@key{\expandafter\@firstofone\supp@key\@empty}%
    \expandafter\supp@citeone\expandafter{\supp@key}}]}
\let\cite\supp@cite
\makeatother

\etocdepthtag.toc{supplementary}
\etocsettagdepth{mainpaper}{none}
\etocsettagdepth{supplementary}{subsubsection}
\tableofcontents
\bigskip

\section{Dataset Statistics}
\label{sec:suppl_stats}

\begin{figure*}[t]
\centering
\includegraphics[width=0.85\textwidth]{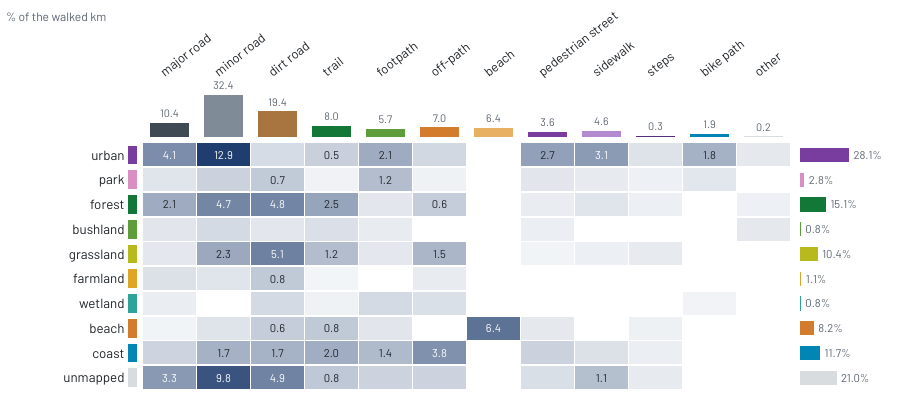}
\caption{Terrain composition of the route: the share of the walked distance (\%) for each combination of
scene (rows) and path type (columns), from the OpenStreetMap-derived terrain labels. The bars give the
total of each row and column. Shaded cells without a number are below 0.5\%; white cells are empty.}
\label{fig:terrain_matrix}
\end{figure*}

\subsection{Terrain Annotation}
Every stretch of the GPS track carries three labels derived from OpenStreetMap~\cite{osm}: the scene
it crosses, the type of path it follows and the surface of that path. We cut the 1~Hz track into steps,
keeping a fix once it lies 5~m from the last kept one.
Each step is labelled at its
midpoint against a country extract of OpenStreetMap:
\begin{itemize}
    \item \emph{Scene}: the mapped area containing the point (natural, land-use, leisure, tourism and
    place tags), grouped into urban, park, forest, bushland, grassland, farmland, wetland (including
    water), beach and coast. Where areas overlap, the more specific one wins. Where no area is mapped,
    three or more buildings within 50~m make the point urban and the coastline within 60~m makes it
    coast - otherwise it remains unmapped.
    \item \emph{Path type}: the nearest way within 15~m, grouped into major road, minor road, dirt road,
    trail, footpath, pedestrian street, sidewalk, steps, bike path and other. With no way that close,
    the step is off-path, or beach when it lies on a beach.
    \item \emph{Surface}: the surface tag of that way, grouped into paved and unpaved. Untagged roads are
    taken to be paved and untagged tracks and paths unpaved. Off-path steps on a beach are sand, and the
    remaining steps are unknown.
\end{itemize}
The terrain categories used in the paper group these labels: \emph{fields} are
bushland, grassland, farmland and wetland.

A sidewalk lies only a few metres from its road, so the
nearest way is usually the road even when the walker was on its sidewalk. We therefore label a road step
as sidewalk only where OpenStreetMap records one: the road carries a sidewalk tag, or a sidewalk mapped
as its own way lies within twice the horizontal uncertainty reported for the fix (2~DRMS).
The remaining minor and major roads thus denote walking along the road.

\begin{figure}[t]
\centering
\includegraphics[width=\linewidth]{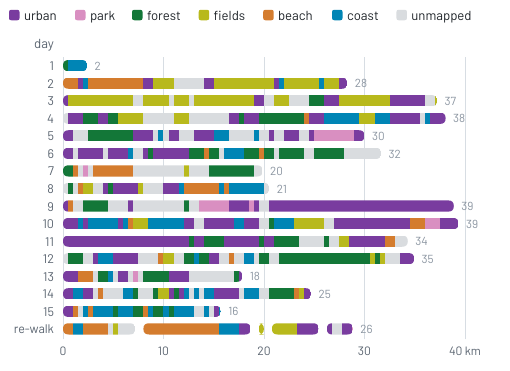}
\caption{Terrain along the walk: each day unrolled into a strip on a common distance axis, coloured by
scene in walking order (the majority label of every 0.5~km); the number gives the distance walked that
day. Day 1 is short because most of it fell into a GPS outage; the re-walk session covers the untracked
stretches of days 1 and 2.}
\label{fig:terrain_days}
\end{figure}

\Cref{fig:terrain_matrix} shows
how scene and path type combine. While urban scenes are predominantly on minor roads (12.9\% share), the
natural scenes are largely walked away from paved roads: about half of the grassland on dirt roads, about
half of the coast off-path or on trails.
\Cref{fig:terrain_days} shows where along the route the scenes occur: fields dominate days 2 and 3, days 9
to 11 contain long urban stretches, and coast and forest alternate on days 14 and 15.

\subsection{GPS Uncertainty}
\begin{figure}[t]
\centering
\includegraphics[width=\linewidth]{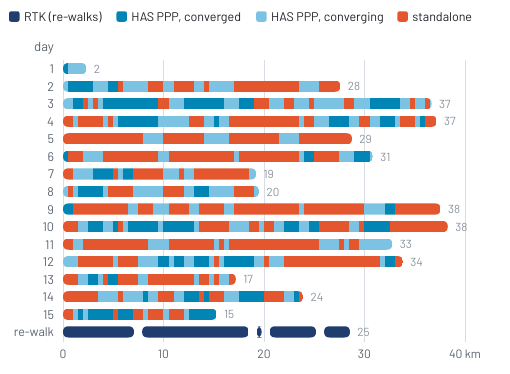}
\caption{Correction of the GPS fixes along the walk: each day unrolled into a strip on a common distance
axis, coloured by correction in walking order (the majority of every 0.5~km), over the track covered by
footage; the number gives the day's distance.}
\label{fig:gnss_days}
\end{figure}

For every 1~Hz fix the receiver reports the $1\sigma$ position error along latitude and longitude (NMEA
GST messages). We summarize them as the receiver-reported horizontal DRMS, the $1\sigma$ radius that contains 63--68\% of
the horizontal error. The
accuracy depends on how a fix is corrected: standalone, with Galileo HAS precise point positioning while
it converges and once it has converged, or post-processed RTK for the re-walk sessions. We weight every
fix by the distance walked from it and evaluate the GPS track covered by video or panoramas. The fixes form two clusters, separated at 0.6~m,
which coincide with the correction: all corrected fixes lie below and all standalone fixes above
(\cref{tab:gnss_accuracy}). Half of the route is corrected, with a median DRMS of 22~cm, 
and the other half is standalone, with a median of 1.8~m.
The means are close
to the medians, since the largest errors occur at stops, outside the footage.
\Cref{fig:gnss_days} shows the distribution of GPS uncertainty for each of the sessions.

\begin{table}[t]
\centering
\caption{Receiver-reported horizontal position uncertainty of the GPS track covered by footage,
weighted by walked distance, for the corrected and uncorrected fixes and by correction type (PPP:
Galileo HAS precise point positioning).}
\resizebox{\linewidth}{!}{%
\begin{tabular}{@{}lrrr@{}}%
\toprule
& Distance & \multicolumn{2}{c}{$1\sigma$ (DRMS, m)} \\ %
\cmidrule(lr){3-4} %
Fixes & (km) & median & mean \\ %
\midrule
Corrected & 214.6 & 0.22 & 0.23 \\ %
\quad RTK (re-walks) & 25.4 & 0.02 & 0.03 \\ %
\quad PPP, converged & 72.9 & 0.14 & 0.14 \\ %
\quad PPP, converging & 116.4 & 0.32 & 0.33 \\ %
Uncorrected (standalone) & 211.7 & 1.80 & 1.89 \\ %
\bottomrule
\end{tabular}}
\label{tab:gnss_accuracy}
\end{table}

\subsection{Time Alignment}
\label{sec:suppl_stats_timesync}
The local time synchronization aligns every camera to UTC time through motion: all
devices on the rig turn together, and the receiver's 100~Hz IMU is timestamped in GPS time. For each
device we compute the angular rate about the vertical (the gyroscope projected on gravity, independent of
how the device is mounted). The unit that receives one correction is an \emph{item}: a panorama set or a
video recording, within which the camera clock runs from one power-up and its offset to GPS time is
constant. Every item is cut into \emph{blocks}, 10 consecutive panoramas (about two minutes of walking) or
60~s of video, and every block is matched to the receiver on its own: we bin the camera signal at 30~Hz,
compute the Pearson correlation with the receiver signal for lags between $-6$ and $+6$~s in 10~ms steps,
take the lag of the strongest correlation, refine it with a parabola through its neighbours, and keep the
block if $|r| > 0.5$. The item's correction is the median of the lags of its kept blocks (at least three);
items without enough blocks are anchored to a corrected neighbour and are not part of this evaluation.

To measure the accuracy, we take the deviation of every kept block's lag from the correction of its item:
how far one independent, short match lands from the value applied to the whole item. Its median over the
blocks of an item is the item's median absolute deviation (MAD), from which we derive the uncertainty
stored with every correction.
The deviation has
a median of 0.5~ms for the panoramas (95\%: 2.2~ms) and 25~ms for the video (95\%: 170~ms)
(\cref{fig:stats}). The video scatters more, as it is not rigidly aligned to the GNSS rover like the panorama camera is. As an independent check, on %
overlapping pairs of a panorama set and a recording, each matched to the receiver on its own, the lag
measured directly between the two cameras agrees with the difference of their corrections to a median of
8.6~ms.

\subsection{Video Chaining}
The video is recorded as a sequence of clips: recording stops at every break
and restarts, if possible, from the spot where it stopped. We measure
how well this worked by the straight-line distance from the GPS position at
the end of one clip to the position at the start of the next
(\cref{fig:stats}, bottom middle), over the 15 main days, including the transitions between
days. The gaps
add up to 1.27~km, i.e.\ 0.3\% of the 430~km route: the median gap is
2.0~m, 88\% of the gaps are shorter than 10~m, and the largest is 56~m. The
transitions between consecutive days are all within 8~m. The route is
therefore covered by video almost without interruption, and the footage can
be chained into trajectories much longer than a single clip
(\cref{tab:dataset_comparison}).

\section{Dataset Collection}

\subsection{Rig Details}
\label{sec:suppl_rig}

\Cref{tab:rig_hardware} lists every component of the rig with its exact model, main properties and purpose, providing all hardware details needed to reproduce it.

\begin{table*}[t]
\centering
\caption{\textbf{Hardware of the data collection rig.}}
\footnotesize
\begin{tabular}{@{}p{1.3cm}p{2.2cm}p{4.7cm}p{3.9cm}p{3.3cm}@{}}
\toprule
Group & Component & Device & Properties & Purpose \\
\midrule
Cameras & 360$^\circ$ camera & Insta360 X4 & 72~MP stills in Interval mode; 1~kHz IMU around each capture & panoramas \\
\cdashline{2-5}[0.5pt/2pt]
 & Perspective camera & DJI Osmo Action 6 (Standard Combo) & $1920\times1080$, 10-bit HEVC; 1~kHz IMU & primary video \\
\cdashline{2-5}[0.5pt/2pt]
 & Protection & Insta360 X4 Thermo Grip Cover; X4 Lens Guards; X4 Lens Cap & -- & heat management and lens protection of the 360$^\circ$ camera \\
\midrule
GNSS & GNSS rover & Eltehs UM981 RTK all-band GNSS rover (UM981-02, Agriculture) & all-band GNSS with integrated IMU; Galileo HAS PPP ($\sim$20~cm after convergence); 1~Hz fixes, 100~Hz IMU & position track and uncertainty \\
\midrule
Mounting & Backpack & Osprey Rook 65 & $75\times38\times41$~cm (H$\times$W$\times$D) & carries the pole, the shoulder mount and the power banks \\
\cdashline{2-5}[0.5pt/2pt]
 & Pole & Insta360 Invisible Selfie Stick; 1tech TS-V02 quick-release bracket & 114~cm; last two sections retracted & 360$^\circ$ camera on top, GNSS rover on the side bracket \\
\cdashline{2-5}[0.5pt/2pt]
 & Shoulder mount & DJI Osmo Backpack Strap Mount; 3-way pivot arm; 1/4-inch thread adapters & pitch and yaw adjustable & perspective camera on the right shoulder strap \\
\midrule
Power & Power bank & INIU power bank & 25,000~mAh, 140~W & 360$^\circ$ camera (continuous power); recharging the camera batteries \\
\cdashline{2-5}[0.5pt/2pt]
 & Power bank & 3mk power bank & 20,000~mAh, 22.5~W & GNSS rover \\
\cdashline{2-5}[0.5pt/2pt]
 & Camera batteries & DJI Osmo Action Extreme Battery Plus $\times3$; DJI Osmo Action Multifunctional Battery Case 2 & 1950~mAh each & interchangeable power for the perspective camera; the case carries and charges them \\
\cdashline{2-5}[0.5pt/2pt]
 & Charger & INIU GaN charger & 100~W & overnight recharging \\
\midrule
Storage & Memory cards & SanDisk Extreme microSD 512~GB $\times4$, 128~GB, 32~GB; SanDisk Extreme Go 256~GB; Samsung 256~GB & UHS-I, U3, V30; 2.7~TB in total & on-camera storage \\
\bottomrule
\end{tabular}
\label{tab:rig_hardware}
\end{table*}

\noindent\textbf{Cameras.}
\label{sec:suppl_rig_cameras}
The Insta360 X4 uses Interval mode with a 3~s wait between captures, which onboard processing extends to the approximately 11~s interval; its 1~kHz IMU stream is stored around each capture. Both cameras use automatic exposure, adaptive color and a fixed white balance of 5500~K, and selected calibration sessions include gray-card footage for color calibration. The GoPro Hero 10 records in Wide mode at 2K resolution with onboard stabilization.

The DJI Osmo Action 6 records all video at $1920\times1080$ in one of four settings. The standard setting records at 29.97~fps in the Wide field of view with stabilization disabled, so that every file stores its lens calibration and the 1~kHz inertial stream. It is used on all 15 days and in the five re-walk sessions, 88.0~h in total. The rest is recorded with RockSteady stabilization enabled: a low-light setting at 29.97~fps in the Wide field of view (day 4, 4.4~h), a high-frame-rate setting at 47.95~fps in the Narrow field of view (day 11, 5.6~h), and a setting at 29.97~fps in the Flat field of view (day 7, 4.7~h). With stabilization enabled, the camera stores no lens calibration, so we calibrate the intrinsics of these settings separately with a ChArUco board and provide them in the dataset.

\begin{figure}[t]
\centering
\includegraphics[width=\linewidth]{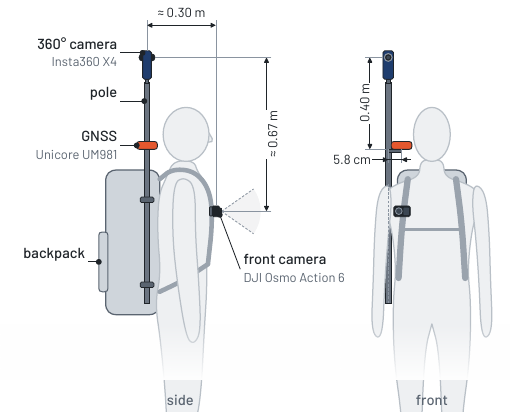}
\caption{\textbf{Our data collection rig.} The distances between the two cameras can vary with motion.}
\label{fig:rig}
\end{figure}

\noindent\textbf{Rig.}
\cref{fig:rig} shows the rig. An Insta360 Selfie Stick carries the panoramic camera on top and the GPS rover on a side bracket (stabilized further by a velcro strip), with its final two sections retracted for stability. Zip ties attach the pole to the backpack's external frame. The perspective camera is mounted on the right shoulder strap through a bracket and three connecting components allowing pitch and yaw adjustment. An ArUco tag on top of this camera is visible from the panoramic camera and provides an approximate distance reference for pose validation.

\noindent\textbf{Power and Storage.}
The power banks sit at the top of the backpack; the panoramic camera keeps its internal battery to buffer power fluctuations, and the perspective camera's batteries are recharged from the INIU power bank during the walk and by the charger overnight. \Cref{tab:rig_hardware} details the power and storage components.

\subsection{Collection Protocol}
\label{sec:suppl_protocol}
Each morning, we assemble the rig and collect calibration data linking both cameras to UTC in three steps: (1) connect the cameras to a smartphone to update their clocks; (2) record the phone screen with each camera, displaying a rapidly updated QR code encoding phone time, to measure the remaining clock offsets; and (3) record smartphone GPS logs to link phone time to UTC. Selected sessions also include gray and white reference-card footage for color calibration.

\subsection{Collection Sessions}
\label{sec:suppl_collection}
The main collection took place over 15 consecutive days (\cref{tab:sessions_days}). We report the numbers on the pre-filtered data: without calibration captures and excluded panoramas and videos, and with the GPS track only where it is covered by footage. The SLAM-filled GPS gap on day 8 is not included.

During collection, power failures of the GNSS rover left parts of the route without a GPS track, and SD card problems interrupted the recording of panoramas and video on some stretches. We handle this with an additional collection day of five re-walk sessions, which record affected stretches again (\cref{tab:sessions_patches}). Re-walks 1 and 2 re-record the stretches of days 1 and 2 that lack a GPS track. The only remaining GPS outage, on day 8, is filled with OKVIS2-X~\cite{okvis2x}. Re-walks 3 and 4 re-record the stretch of day 3 affected by a significant panorama camera outage, and re-walk 5 the stretch of day 5 where the recording of both video and panoramas failed.

\begin{table}[t]
\centering
\caption{\textbf{Main collection days.} Capture time in local time; numbers after pre-filtering (see text).}
\footnotesize
\setlength{\tabcolsep}{3pt}
\resizebox{\columnwidth}{!}{%
\begin{tabular}{@{}rllrrr@{}}
\toprule
Day & Date & Time & Video (h) & Panoramas & GPS (km) \\
\midrule
1 & 15 Aug & 17:41--19:05 & 1.4 & 568 & 2.3 \\
2 & 16 Aug & 07:39--19:40 & 8.0 & 3,377 & 27.6 \\
3 & 17 Aug & 07:30--19:17 & 8.6 & 2,693 & 36.7 \\
4 & 18 Aug & 07:56--19:35 & 8.8 & 2,024 & 37.2 \\
5 & 19 Aug & 08:05--17:53 & 6.3 & 1,434 & 28.7 \\
6 & 20 Aug & 08:53--19:50 & 7.4 & 2,926 & 30.8 \\
7 & 21 Aug & 10:08--18:31 & 4.7 & 1,801 & 19.2 \\
8 & 22 Aug & 07:39--17:43 & 6.0 & 2,420 & 19.5 \\
9 & 23 Aug & 07:39--19:36 & 8.7 & 3,338 & 37.6 \\
10 & 24 Aug & 07:42--19:49 & 8.0 & 2,930 & 38.3 \\
11 & 25 Aug & 07:56--19:42 & 7.1 & 2,667 & 32.8 \\
12 & 26 Aug & 08:21--20:02 & 8.1 & 3,171 & 33.8 \\
13 & 27 Aug & 08:47--15:17 & 3.9 & 1,616 & 17.2 \\
14 & 28 Aug & 09:54--17:56 & 5.8 & 2,367 & 23.9 \\
15 & 29 Aug & 10:57--17:58 & 4.5 & 1,785 & 15.3 \\
\bottomrule
\end{tabular}%
}
\label{tab:sessions_days}
\end{table}

\begin{table}[t]
\centering
\caption{\textbf{Re-walk sessions recorded on 4 October}, re-recording stretches of the main collection with recording gaps. Capture time in local time; numbers after pre-filtering (see text).}
\footnotesize
\setlength{\tabcolsep}{2pt}
\resizebox{\columnwidth}{!}{%
\begin{tabular}{@{}rlp{1.5cm}rrr@{}}
\toprule
Re-walk & Time & Gap & Video (h) & Panoramas & GPS (km) \\
\midrule
1 & 10:18--11:51 & day 1: GPS & 1.5 & 616 & 7.1 \\
2 & 11:51--14:42 & day 2: GPS & 2.3 & 935 & 10.6 \\
3 & 15:50--15:56 & \raggedright day 3: panoramas & 0.1 & 40 & 0.5 \\
4 & 16:13--17:04 & \raggedright day 3: panoramas & 0.8 & 342 & 4.6 \\
5 & 18:12--18:42 & \raggedright day 5: video, panoramas & 0.5 & 200 & 2.6 \\
\bottomrule
\end{tabular}%
}
\label{tab:sessions_patches}
\end{table}

\subsection{Ethics Statement}

Journey aims to support research on spatial intelligence in real-world environments, without seeking to identify or study individuals. During data collection, bystanders and their property may be incidentally captured, and we take care to protect their privacy. We employ established anonymization tools with demonstrated high accuracy (EgoBlur), further strengthened by additional detection and tracking. We comply with applicable local laws and established institutional data-protection procedures, with internal reviews and securely storing raw recordings with access restricted to the project team. Only verified anonymized data and models trained exclusively on anonymized data will be released. Individuals may contact the project team to report privacy concerns and request further anonymization of specific content.

\section{Dataset Processing}

\begin{figure*}[t]
\centering
\includegraphics[width=\textwidth]{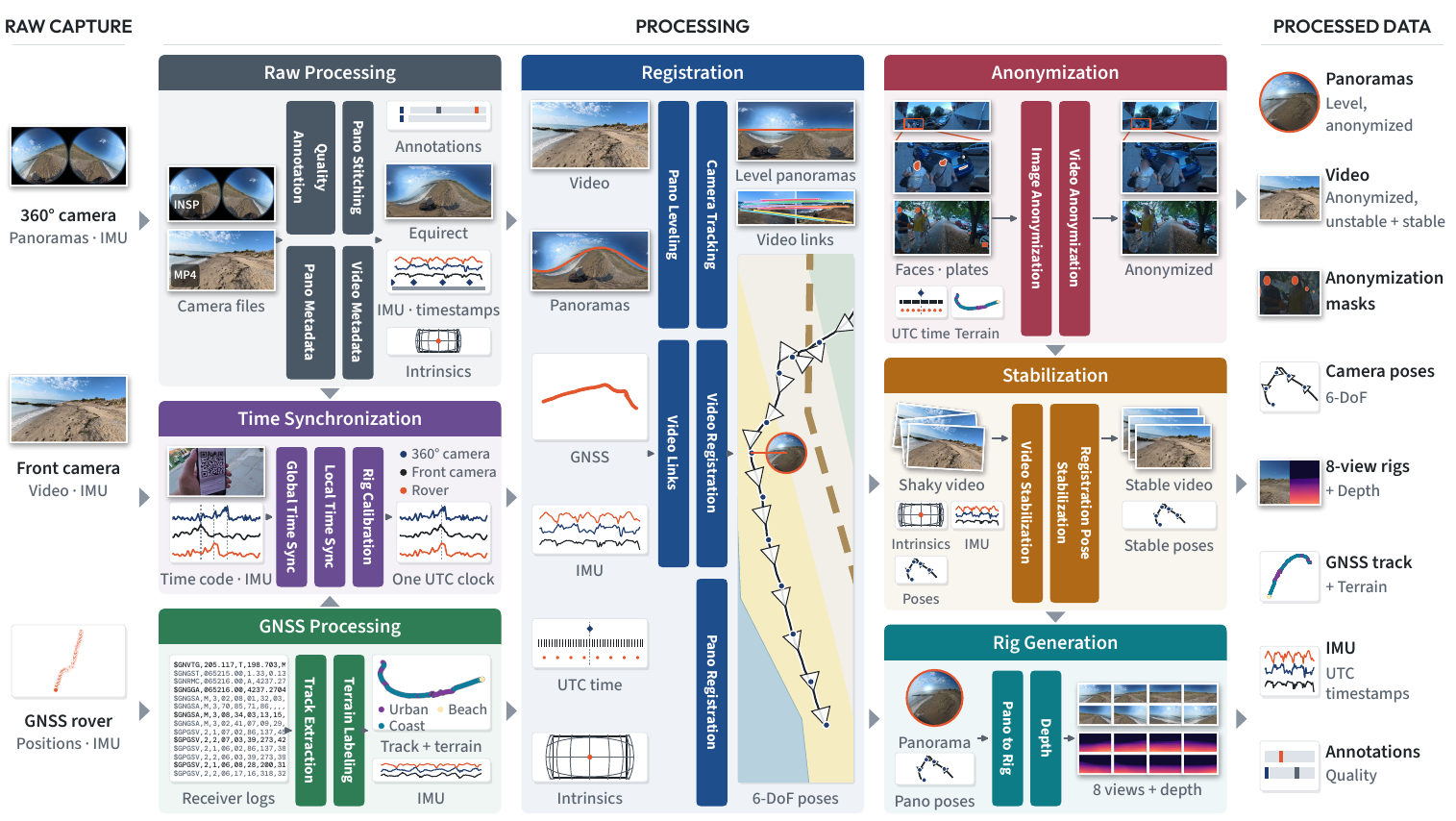}
\caption{\textbf{Detailed processing pipeline.} Each of the seven stages of \cref{fig:pipeline} is broken down into its processors (vertical labels), with examples of their intermediate outputs; arrows show which outputs feed which processors. The raw capture is on the left and the processed data on the right.}
\label{fig:suppl_pipeline}
\end{figure*}

\cref{fig:suppl_pipeline} details the pipeline of \cref{fig:pipeline}, showing the processors within each stage and the intermediate data passed between them.

\subsection{Raw Data Processing}
\label{sec:suppl_raw_processing}

\noindent\textbf{Route Coverage.}
The estimated route length is 431.3~km. GPS power issues initially left 17.5~km untracked, partially recovered through a 25.6~km re-walk, bringing total walking distance to 456.9~km. Of the recorded GPS tracks, 426.3~km overlaps imagery. 

\noindent\textbf{Annotation.}
We separate calibration videos and images from the remaining captures. We mark 973 panoramas and 1~h~46~min of video for potential exclusion, and label 32~min of occlusion while static and 14~min during movement. Exclusion and static occlusion intervals are selected so that their start and end frames match. All excluded videos and panoramas remain in the raw dataset.

\noindent\textbf{Panorama Repair.}
Panoramas are stitched in Insta360 Studio. For 1,448 panoramas affected by a loose lens guard on one capture day, we re-stitch using factory lens calibration and inpaint the affected 7\% of the sphere with LaMa~\cite{suvorov2022lama}. We provide both original and inpainted panoramas, together with masks identifying the repaired regions.

\subsection{Time Synchronization}
\label{sec:suppl_timesync}

\noindent\textbf{Global Synchronization.}
We decode the daily time QR codes using zxing-cpp~\cite{zxingcpp} to estimate a camera-to-phone offset per camera and day. The smartphone's GPS NMEA logs link its clock to UTC.

\noindent\textbf{Local Synchronization.}
We independently refine each panorama set and video recording by cross-correlating its vertical-axis rotation rate with the GPS receiver's 100~Hz IMU. We use blocks of 10 panoramas or 60~s of video, searching within $\pm6$~s at 10~ms intervals. 
The final coverage is 99\% and 96\%, respectively; unmatched captures retain global synchronization. Median corrections relative to global synchronization are 0.4~s for panoramas and 0.7~s for video.

\noindent\textbf{Validation and Camera-IMU Calibration.}
For 188 overlapping panorama-video pairs independently aligned to the GPS receiver, direct camera-to-camera lag estimates agree with the difference between their corrections to a median of 8.6~ms. We additionally estimate the perspective camera's rotation and time offset relative to its own IMU by aligning inter-frame rotations recovered from essential matrices with inertial rotations. This yields a median deviation of $1.2^\circ$ from the nominal mounting and a 5~ms delay.

\subsection{Registration}
\label{sec:suppl_registration}
\noindent\textbf{Video Registration.} We undo the panorama leveling applied during stitching and re-level each panorama using gravity estimated from its own IMU. Each continuous video range is tracked with OKVIS2-X~\cite{okvis2x}, incorporating GPS positions with their reported uncertainties. A daily pose graph combines odometry, inter-sequence links and every GPS measurement, weighted by receiver-reported uncertainty and a robust loss.

\noindent\textbf{Panorama Registration.} For panorama registration, we extract eight perspective views and match them to nearby video frames using RoMa~v2. We optimize each panorama's pose against the fixed video poses, with a position prior derived from the GPS antenna below the panoramic camera. 

\subsection{Anonymization}
\label{sec:suppl_anonymization}
We use EgoBlur~\cite{egoblur} for anonymization. Its original model reports 93.8\% face recall and 99.2\% license-plate recall on RGB Aria benchmarks. To further improve recall, we supplement it with SCRFD~\cite{guo2022scrfd} for faces and a YOLO11-based license-plate detector~\cite{yolo11}, accepting low-confidence detections only within detected people or vehicles, respectively. We run detection on every video frame and use ByteTrack-style association with optical flow~\cite{zhang2022bytetrack} to fill short detection gaps. Blur is applied only within identified regions. For panoramas, only affected JPEG blocks are re-encoded.

\section{Grounded World Models}
\label{sec:suppl_wm}

\subsection{Training and Test Set Split}
\label{sec:suppl_wm_sets}

\noindent\textbf{Journey Training Set.}
We train on days 3, 10 and 12 and re-walk session 2. We hold out the last sessions of each day (about 5\%) for validation that we only use for analysis of the models while training.
We select those days as they collectively provide good diversity of terrains. Both the stabilized
pinhole video and the unstabilized fisheye video are used, each with its own camera model. Panoramas with a full 6-DoF pose are used for conditioning. The training set has 22,356 windows of 194
frames (7.7~s of context, a 7.7~s target and a lookahead of up to 4~s for the sink frame), one per 77 frames
of video.

\noindent\textbf{Journey Test Set.}
We test on capture days that never appear in training (days 6, 8 and 14). The
test set has 80 clips of 365 frames (36.5~s at 10~fps) from the stabilized video, 20 for each terrain
category: fields, beach, forest and urban. To select them, we take candidate windows on a 5~s grid
and keep those in which at least 80\% of the seconds carry the category's OpenStreetMap label (fields
must also be off-road) and the median walking speed is at least 0.7~m/s. We pick 20 windows per
category, spread geographically by farthest-point sampling and kept apart in time and space so that no
stretch of path is used twice. Each clip is grounded only by the 3-5 panoramas
captured during it.

\noindent\textbf{Synthetic Training Set.}
SWM~\cite{seo2026swm} adds synthetic CARLA~\cite{dosovitskiy2017carla} video to broaden its motion
coverage beyond lane-following driving. We rebuild this set: in each of six CARLA towns (Town01--06) we render 115
sessions, and each session follows three kinds of trajectory through the same scene: a driving vehicle,
a walking pedestrian, and a free-flying camera. This gives 2,070 videos of 425 frames at 10~fps (8,280
training windows). For grounding, each town also has street-view panoramas with rendered depth,
captured every ${\sim}20$~m under randomized weather and with traffic actors. When mixed
with the Journey training set (which contains both stabilized and unstabilized versions of the videos), the synthetic set is sampled twice, so that it makes up 42.6\% of the training windows, which approaches the 40\% used in Seoul World Model.

\subsection{Interpolation Training Set}
\label{sec:suppl_wm_interp}

\noindent\textbf{Interpolator.}
For street-view data, which has no video, SWM synthesizes target sequences by interpolating between
sparse panoramas with an intermittent freeze-frame (IFF) interpolator. To compare this with real video,
we train such an interpolator on Journey. We fine-tune Cosmos-Predict2.5-2B~\cite{nvidia2025cosmos25} on the Journey training set
to generate the frames between two keyframes, using real training-split video in which the end keyframe
is frozen into its own latent. Both keyframes are encoded on their own, as they are at inference. Gap
lengths are 8.9, 10.1 and 11.3~s, sampled in proportion to the measured intervals between consecutive
panorama captures (${\sim}9$~s). We train at $384\times704$ on 16 H200 GPUs with a batch of 32 for
2.5k iterations, with the optimizer settings of the world model (\cref{sec:suppl_wm_train}).

\noindent\textbf{Generating the training set.}
We re-create the training recordings from the panoramas alone. Every pair of consecutive panoramas gives
two keyframes, each a perspective crop of the gravity-leveled panorama at its capture position, facing
the walking direction. The interpolator fills the 8,008 gaps between them (20.6~h of video, 84\% of the
training recordings), and the poses of the generated frames are interpolated between the keyframe
poses. The result has 9,082 training windows. A world model trained on this video sees the same
panoramas as one trained on the real recordings, so the two differ only in whether the target video is
real or interpolated.

\subsection{SWM-J Training}
\label{sec:suppl_wm_train}

\noindent\textbf{Architecture.}
We reimplement SWM~\cite{seo2026swm} on top of the pretrained Cosmos-Predict2.5-2B video
model~\cite{nvidia2025cosmos25}, following its teacher-forcing variant. The model generates video
autoregressively in chunks of 77 frames (20 latent frames). Each chunk is conditioned on the last five
latent frames of the preceding video, on the camera trajectory (as Pl\"ucker rays), and on the
surrounding place in three ways: up to five reference views taken from the nearest panoramas, a
geometric warp that reprojects those panoramas with their metric depth into the target cameras, and a
lookahead (sink) frame placed ahead of the chunk, which in training is a ground-truth future frame.
For fisheye video, both the warp and the Pl\"ucker rays use the fisheye camera model. Panoramas farther
than 40~m from the camera give no conditioning. All recordings share one fixed caption, so the text
embedding is computed once.

\noindent\textbf{Optimization.}
All models start from the same Cosmos-Predict2.5-2B weights and train at resolution $384\times704$ on 16 H200
GPUs, with a batch of 32, AdamW at a learning rate of $4.8\times10^{-5}$ (weight decay $10^{-3}$, 100
warm-up steps), for 5k iterations (about seven epochs). We continue the best configuration to 10k
iterations. Unless marked otherwise, we use the 10k-iteration model.

\noindent\textbf{Variants.}
The variants in \cref{tab:wm_eval} change only the training data. \emph{Video only} trains the same
model without any panorama conditioning (no references, warp or sink). \emph{Real (stab.)} drops the
unstabilized video. \emph{+Syn} adds the CARLA set, and \emph{Int} replaces the real recordings with
the interpolated ones. In \emph{Int+Syn+Real}, 20\% of the real windows (4,564) are added
without their panorama conditioning, drawn with a quarter each of fields, beach, forest and urban by their
majority OpenStreetMap label~\cite{osm}. This follows the training strategy of Seoul World Model.

\noindent\textbf{Inference.}
SWM-J generates at $384\times704$ in four autoregressive chunks of 77 frames along the recorded
camera path. The first chunk continues from the 77 ground-truth context frames; from the second chunk
on, the history comes from the model's own previous chunk. The reference views and the reprojection
are built as in training, from the panoramas captured during the clip. The sink is the exception:
in training it is the ground-truth frame at the end of the chunk, which is unavailable at test time.
SWM replaces it with retrieved street-view imagery, and we likewise use the panorama nearest to the
end of the chunk, so no future ground-truth frame enters the conditioning. The four chunks span
30.8~s; the last 20 frames fall past the end of the clip and are dropped, leaving the 288 frames
that are scored. We sample with 35 steps and classifier-free guidance~\cite{ho2022cfg} of 3.0,
using EMA weights and a fixed seed.

\subsection{World Model Evaluation}
\label{sec:suppl_wm_eval}

\noindent\textbf{Inference.} All models receive the same inputs: the first 77 ground-truth frames (7.7~s) as context, the recorded camera pose of every frame, and the panoramas captured during the clip. Each model generates the remaining 288 frames (28.8~s) at 10~fps along the recorded camera path, and no ground-truth frame after the context is used. Each model generates at its native resolution with its own sampler settings. Predictions and ground truth are then scored at resolution $384\times704$.

\noindent\textbf{Revisit Probe.}
The revisit probe of \cref{tab:wm_consistency} uses the first 40 test clips and the same inputs as above, changing only the camera path. The camera follows the first 7.6~s of the recorded path, turns 180° in place, walks back to the start facing back, turns 180° again and repeats the same 7.6~s. The second pass therefore revisits each pose about 21~s after the first. Both passes are scored against the same ground-truth frames.

\noindent\textbf{Metrics.}
Visual fidelity is measured on the static scene, since the panoramas do not determine object motion: many different but equally plausible motions are consistent with them. We segment vehicles, pedestrians, animals and bicycles with
SAM~3~\cite{carion2025sam3} in both the generated and the ground-truth video. mPSNR is the PSNR over the
remaining pixels, pooled per clip. mLPIPS is LPIPS~\cite{zhang2018lpips} after the dynamic pixels of the
prediction are replaced by ground truth. Together they measure scene fidelity. Camera-pose accuracy is measured by estimating the camera poses of both videos with Depth Anything 3~\cite{lin2025da3}. For the main evaluation, the poses within each 32-frame chunk are taken relative to the chunk's first frame. RotErr is the mean geodesic rotation distance in radians, and TransErr is the mean distance between translations, each normalized by the chunk's largest translation. The revisit and detour probes (\cref{tab:wm_consistency,tab:wm_deviation}) instead ask whether the camera returns to the recorded poses after leaving them, which chunk-relative poses cannot show. For these probes, the generated frames are passed to Depth Anything 3 together with the ground-truth frames, and a similarity transform from the ground-truth estimates to the recorded poses maps the generated cameras into the recorded metric frame, where they are compared with the recorded poses. RotErr is then the absolute rotation distance in radians, and TransErr the camera-centre distance in metres.
DreamSim~\cite{fu2023dreamsim} measures semantic closeness on the full frames. All metrics are
averaged over the clips.

\noindent\textbf{Oracle.}
As a reference, the oracle scores the conditioning warp itself: the panoramas reprojected into the
ground-truth cameras, with unfilled pixels left black. It therefore reflects how much of each frame the
panoramas cover and how accurately, and serves as a simple baseline.

\subsection{Extra Experiments}
\label{sec:suppl_wm_extra}

\subsubsection{Computational Efficiency Evaluation}
\label{sec:suppl_wm_efficiency}

\Cref{tab:wm_efficiency} reports the inference cost of the models compared in \cref{tab:wm_baselines}, each
run with panoramas in its memory. Compute is given per generated frame in TFLOPs and memory as the peak GPU
allocation in GiB. Both are measured on one clip at batch size 1 on a single H200 and count every network
each method runs (including VAE, text encoder). WorldCrafter-ft shares the architecture and sampler settings of WorldCrafter and hence its
cost. SWM-J needs the least compute per frame, which makes it suitable for the more extensive training and inference evaluations. GEN3C remains the most memory-efficient.

\begin{table}[t]
\centering
\caption{\textbf{Computational efficiency.} Compute per generated frame and peak GPU memory of the world
models of \cref{tab:wm_baselines}, measured on one clip at batch size 1 on a single H200 and counting every
network each method runs (with panoramas).}
\resizebox{\linewidth}{!}{%
\begin{tabular}{ll rr}
\toprule
Method & Grounding & TFLOPs / frame$\downarrow$ & Peak VRAM (GiB)$\downarrow$ \\
\midrule
SPMem~\cite{wu2025spmem} & Points & 1314 & 123.8 \\
Spatia~\cite{zhao2026spatia} & Points + references & 602 & 106.8 \\
GEN3C~\cite{ren2025gen3c} & Points & 1614 & \textbf{40.8} \\
WorldCrafter~\cite{yu2026worldcrafter} & Memory frames & 2267 & 53.3 \\
SWM-J (10k) & Reproj. + references & \textbf{330} & 50.5 \\
\bottomrule
\end{tabular}%
}
\label{tab:wm_efficiency}
\end{table}

\begin{table*}[t]
\centering
\caption{\textbf{Grounded world model evaluation per terrain category} (20 test clips each). Real-panorama grounding vs.\ each method's imagined memory; the averages over all categories are in \cref{tab:wm_baselines}.}
\label{tab:wm_baselines_terrain}
\setlength{\tabcolsep}{4pt}
\begin{subtable}{\textwidth}
\centering
\caption{Fields and beach.}
\label{tab:wm_baselines_terrain_a}
\resizebox{\textwidth}{!}{%
\begin{tabular}{ll rrrrr rrrrr}
\toprule
& & \multicolumn{5}{c}{Fields} & \multicolumn{5}{c}{Beach} \\
\cmidrule(lr){3-7} \cmidrule(lr){8-12}
Method & Grounding
& DreamSim$\downarrow$ & mLPIPS$\downarrow$ & mPSNR$\uparrow$ & RotErr$\downarrow$ & TransErr$\downarrow$
& DreamSim$\downarrow$ & mLPIPS$\downarrow$ & mPSNR$\uparrow$ & RotErr$\downarrow$ & TransErr$\downarrow$ \\
\midrule
\multicolumn{12}{l}{\textit{Zero-shot}} \\
SPMem~\cite{wu2025spmem} & Imagined
& \underline{0.358} & \underline{0.688} & \underline{12.77} & 0.054 & 0.305
& \underline{0.385} & \underline{0.618} & \underline{13.67} & 0.064 & 0.423 \\
\textcolor{gray}{Points} & Real
& 0.368 & 0.708 & 12.35 & 0.084 & 0.342
& 0.430 & 0.642 & 12.90 & 0.092 & 0.452 \\
\hdashline[0.5pt/2pt]
Spatia~\cite{zhao2026spatia} & Imagined
& \underline{0.208} & \underline{0.564} & \underline{13.73} & 0.071 & 0.197
& \underline{0.232} & \underline{0.547} & \underline{13.77} & 0.087 & 0.287 \\
\textcolor{gray}{Points + refs.} & Real
& 0.209 & 0.568 & 13.69 & 0.111 & 0.232
& 0.294 & 0.581 & 13.04 & 0.209 & 0.434 \\
\hdashline[0.5pt/2pt]
GEN3C~\cite{ren2025gen3c} & Imagined
& 0.197 & 0.607 & \textbf{\underline{13.85}} & 0.033 & 0.268
& 0.281 & 0.594 & 13.59 & 0.044 & 0.292 \\
\textcolor{gray}{Points} & Real
& \textbf{\underline{0.190}} & \underline{0.602} & 13.76 & 0.034 & 0.210
& \underline{0.264} & \underline{0.581} & \textbf{\underline{13.99}} & 0.044 & 0.266 \\
\hdashline[0.5pt/2pt]
WorldCrafter~\cite{yu2026worldcrafter} & Imagined
& 0.225 & 0.550 & 13.14 & \textbf{0.024} & 0.080
& \textbf{\underline{0.215}} & 0.524 & 13.67 & \textbf{0.021} & \textbf{0.080} \\
\textcolor{gray}{Memory frames} & Real
& \underline{0.224} & \textbf{\underline{0.546}} & \underline{13.62} & \textbf{0.024} & \textbf{0.075}
& 0.218 & \textbf{\underline{0.523}} & \underline{13.68} & 0.025 & 0.099 \\
\midrule
\multicolumn{12}{l}{\textit{Trained on Journey}} \\
WorldCrafter-ft & Imagined
& 0.171 & 0.519 & 14.20 & 0.017 & \textbf{0.041}
& 0.174 & 0.494 & 14.12 & \textbf{0.016} & \textbf{0.040} \\
\textcolor{gray}{Memory frames} & Real
& \underline{0.150} & \underline{0.495} & \underline{14.98} & \textbf{0.016} & 0.043
& \underline{0.154} & \underline{0.479} & \underline{14.66} & \textbf{0.016} & 0.041 \\
\hdashline[0.5pt/2pt]
SWM-J & None
& 0.155 & 0.542 & 13.76 & 0.034 & 0.064
& 0.174 & 0.525 & 13.76 & 0.037 & 0.078 \\
\textcolor{gray}{Reproj. + refs.} & Real
& \textbf{\underline{0.108}} & \textbf{\underline{0.470}} & \textbf{\underline{16.15}} & \textbf{0.016} & 0.045
& \textbf{\underline{0.105}} & \textbf{\underline{0.449}} & \textbf{\underline{15.50}} & \textbf{0.016} & 0.042 \\
\bottomrule
\end{tabular}%
}
\end{subtable}
\vspace{3mm}
\begin{subtable}{\textwidth}
\centering
\caption{Forest and urban.}
\label{tab:wm_baselines_terrain_b}
\resizebox{\textwidth}{!}{%
\begin{tabular}{ll rrrrr rrrrr}
\toprule
& & \multicolumn{5}{c}{Forest} & \multicolumn{5}{c}{Urban} \\
\cmidrule(lr){3-7} \cmidrule(lr){8-12}
Method & Grounding
& DreamSim$\downarrow$ & mLPIPS$\downarrow$ & mPSNR$\uparrow$ & RotErr$\downarrow$ & TransErr$\downarrow$
& DreamSim$\downarrow$ & mLPIPS$\downarrow$ & mPSNR$\uparrow$ & RotErr$\downarrow$ & TransErr$\downarrow$ \\
\midrule
\multicolumn{12}{l}{\textit{Zero-shot}} \\
SPMem~\cite{wu2025spmem} & Imagined
& \underline{0.411} & 0.738 & \underline{12.38} & 0.101 & 0.322
& \underline{0.423} & \underline{0.645} & 11.62 & 0.053 & 0.213 \\
\textcolor{gray}{Points} & Real
& 0.422 & 0.738 & 12.24 & 0.115 & 0.357
& 0.443 & 0.651 & \underline{11.71} & 0.072 & 0.259 \\
\hdashline[0.5pt/2pt]
Spatia~\cite{zhao2026spatia} & Imagined
& \textbf{\underline{0.242}} & 0.622 & \underline{12.41} & 0.129 & 0.278
& \underline{0.303} & \underline{0.564} & \underline{11.81} & 0.090 & 0.190 \\
\textcolor{gray}{Points + refs.} & Real
& 0.274 & \textbf{\underline{0.618}} & 12.11 & 0.217 & 0.312
& 0.324 & 0.572 & 11.80 & 0.127 & 0.282 \\
\hdashline[0.5pt/2pt]
GEN3C~\cite{ren2025gen3c} & Imagined
& 0.258 & 0.658 & 12.19 & 0.083 & 0.300
& 0.376 & 0.600 & 10.91 & 0.047 & 0.317 \\
\textcolor{gray}{Points} & Real
& 0.258 & \underline{0.655} & \textbf{\underline{12.59}} & 0.075 & 0.269
& \underline{0.333} & \underline{0.594} & \underline{10.92} & 0.037 & 0.296 \\
\hdashline[0.5pt/2pt]
WorldCrafter~\cite{yu2026worldcrafter} & Imagined
& \underline{0.290} & 0.641 & 11.46 & \textbf{0.033} & \textbf{0.071}
& 0.288 & 0.562 & 11.28 & 0.026 & 0.057 \\
\textcolor{gray}{Memory frames} & Real
& 0.291 & \underline{0.631} & \underline{11.69} & \textbf{0.033} & 0.081
& \textbf{\underline{0.247}} & \textbf{\underline{0.540}} & \textbf{\underline{11.97}} & \textbf{0.025} & \textbf{0.053} \\
\midrule
\multicolumn{12}{l}{\textit{Trained on Journey}} \\
WorldCrafter-ft & Imagined
& 0.250 & 0.592 & 12.33 & \textbf{0.023} & 0.059
& 0.256 & 0.533 & 11.69 & \textbf{0.014} & 0.037 \\
\textcolor{gray}{Memory frames} & Real
& \underline{0.210} & \underline{0.576} & \underline{12.92} & 0.025 & \textbf{0.058}
& \underline{0.199} & \underline{0.496} & \underline{13.03} & 0.015 & 0.040 \\
\hdashline[0.5pt/2pt]
SWM-J & None
& 0.215 & 0.615 & 12.21 & 0.052 & 0.112
& 0.269 & 0.559 & 11.33 & 0.039 & 0.062 \\
\textcolor{gray}{Reproj. + refs.} & Real
& \textbf{\underline{0.151}} & \textbf{\underline{0.564}} & \textbf{\underline{13.88}} & 0.029 & 0.059
& \textbf{\underline{0.129}} & \textbf{\underline{0.451}} & \textbf{\underline{14.23}} & \textbf{0.014} & \textbf{0.036} \\
\bottomrule
\end{tabular}%
}
\end{subtable}
\end{table*}

\begin{table*}[t]
\centering
\caption{World model evaluation on the Journey test set, per terrain
category. %
The oracle reprojects the panoramas
into the ground-truth cameras.}
\label{tab:wm_eval_terrain}
\setlength{\tabcolsep}{4pt}
\begin{subtable}{\textwidth}
\centering
\caption{Fields and beach.}
\label{tab:wm_eval_terrain_a}
\resizebox{\textwidth}{!}{%
\begin{tabular}{lll rrrrr rrrrr}
\toprule
& & & \multicolumn{5}{c}{Fields} & \multicolumn{5}{c}{Beach} \\
\cmidrule(lr){4-8} \cmidrule(lr){9-13}
Method & Pano. & Video
& DreamSim$\downarrow$ & mLPIPS$\downarrow$ & mPSNR$\uparrow$ & RotErr$\downarrow$ & TransErr$\downarrow$
& DreamSim$\downarrow$ & mLPIPS$\downarrow$ & mPSNR$\uparrow$ & RotErr$\downarrow$ & TransErr$\downarrow$ \\
\midrule
\multicolumn{13}{l}{\textit{Panoramas only}} \\
Oracle & Real & \xmark
& 0.526 & 0.728 & 7.79 & 0.070 & 0.285 & 0.572 & 0.737 & 6.90 & 0.068 & 0.315 \\
SWM-J (5k) & Real & Int
& 0.237 & 0.663 & 11.50 & 0.144 & 0.332 & 0.276 & 0.652 & 11.35 & 0.164 & 0.294 \\
SWM-J (5k) & Real+Syn & Int+Syn
& 0.241 & 0.668 & 11.39 & 0.147 & 0.326 & 0.278 & 0.654 & 11.34 & 0.148 & 0.310 \\
\midrule
\multicolumn{13}{l}{\textit{Video only}} \\
SWM-J (5k) & \xmark & Real
& 0.140 & 0.522 & 14.17 & 0.027 & 0.058 & 0.153 & 0.499 & 14.09 & 0.024 & 0.066 \\
\midrule
\multicolumn{13}{l}{\textit{Panoramas + Video}} \\
SWM-J (5k) & Real+Syn & Int+Syn+Real
& 0.236 & 0.667 & 11.59 & 0.142 & 0.280 & 0.280 & 0.656 & 11.34 & 0.157 & 0.299 \\
SWM-J (5k) & Real+Syn & Real+Syn
& 0.124 & 0.506 & 15.35 & 0.020 & 0.053 & 0.142 & 0.517 & 14.01 & 0.030 & 0.072 \\
SWM-J (5k) & Real & Real (stab.)
& \textbf{0.116} & 0.493 & 15.42 & 0.018 & 0.051 & \textbf{0.117} & 0.487 & 14.81 & 0.020 & 0.054 \\
SWM-J (5k) & Real & Real
& \textbf{0.116} & \textbf{0.484} & \textbf{15.90} & \textbf{0.017} & \textbf{0.048} & 0.119 & \textbf{0.475} & \textbf{15.06} & \textbf{0.019} & \textbf{0.050} \\
SWM-J (10k) & Real & Real
& \textbf{0.108} & \textbf{0.470} & \textbf{16.15} & \textbf{0.016} & \textbf{0.045} & \textbf{0.105} & \textbf{0.449} & \textbf{15.50} & \textbf{0.016} & \textbf{0.042} \\
\bottomrule
\end{tabular}%
}
\end{subtable}
\vspace{3mm}
\begin{subtable}{\textwidth}
\centering
\caption{Forest and urban.}
\label{tab:wm_eval_terrain_b}
\resizebox{\textwidth}{!}{%
\begin{tabular}{lll rrrrr rrrrr}
\toprule
& & & \multicolumn{5}{c}{Forest} & \multicolumn{5}{c}{Urban} \\
\cmidrule(lr){4-8} \cmidrule(lr){9-13}
Method & Pano. & Video
& DreamSim$\downarrow$ & mLPIPS$\downarrow$ & mPSNR$\uparrow$ & RotErr$\downarrow$ & TransErr$\downarrow$
& DreamSim$\downarrow$ & mLPIPS$\downarrow$ & mPSNR$\uparrow$ & RotErr$\downarrow$ & TransErr$\downarrow$ \\
\midrule
\multicolumn{13}{l}{\textit{Panoramas only}} \\
Oracle & Real & \xmark
& 0.507 & 0.706 & 8.79 & 0.096 & 0.240 & 0.509 & 0.693 & 7.17 & 0.054 & 0.201 \\
SWM-J (5k) & Real & Int
& 0.239 & 0.671 & 11.40 & 0.176 & 0.332 & 0.277 & 0.634 & 10.45 & 0.138 & 0.266 \\
SWM-J (5k) & Real+Syn & Int+Syn
& 0.247 & 0.674 & 11.35 & 0.168 & 0.315 & 0.278 & 0.633 & 10.46 & 0.135 & 0.295 \\
\midrule
\multicolumn{13}{l}{\textit{Video only}} \\
SWM-J (5k) & \xmark & Real
& 0.202 & 0.602 & 12.47 & 0.034 & 0.106 & 0.247 & 0.545 & 11.72 & 0.029 & 0.060 \\
\midrule
\multicolumn{13}{l}{\textit{Panoramas + Video}} \\
SWM-J (5k) & Real+Syn & Int+Syn+Real
& 0.251 & 0.678 & 11.38 & 0.196 & 0.330 & 0.278 & 0.634 & 10.52 & 0.139 & 0.264 \\
SWM-J (5k) & Real+Syn & Real+Syn
& 0.178 & 0.598 & 13.07 & 0.040 & 0.083 & 0.151 & 0.487 & 13.53 & 0.017 & \textbf{0.041} \\
SWM-J (5k) & Real & Real (stab.)
& 0.167 & 0.592 & 13.24 & 0.037 & 0.097 & 0.141 & 0.479 & 13.66 & 0.016 & 0.049 \\
SWM-J (5k) & Real & Real
& \textbf{0.161} & \textbf{0.585} & \textbf{13.53} & \textbf{0.033} & \textbf{0.067} & \textbf{0.138} & \textbf{0.467} & \textbf{13.97} & \textbf{0.015} & 0.043 \\
SWM-J (10k) & Real & Real
& \textbf{0.151} & \textbf{0.564} & \textbf{13.88} & \textbf{0.029} & \textbf{0.059} & \textbf{0.129} & \textbf{0.451} & \textbf{14.23} & \textbf{0.014} & \textbf{0.036} \\
\bottomrule
\end{tabular}%
}
\end{subtable}
\end{table*}

\subsubsection{Terrain Diversity Evaluation}
\label{sec:suppl_wm_terrain}

\Cref{tab:wm_baselines_terrain} breaks the comparison of world models (\cref{tab:wm_baselines}) down by terrain
category, running each method with its imagined memory and with real panoramas, and \cref{tab:wm_eval_terrain}
does the same for the training data strategies (\cref{tab:wm_eval}). The setup is that of \cref{sec:wm}: each
model generates 28.8~s along the recorded camera path of the 80 WM Test Set clips, and the metrics are averaged
over the 20 clips of each category. %

\noindent\textbf{Zero-shot use of panoramas is concentrated in urban scenes.} Of the zero-shot models, only WorldCrafter
and GEN3C significantly benefit from real panoramas, and the clearest gain for both is in urban scenes, where their
DreamSim improves in nearly every clip. Elsewhere they gain mainly in mPSNR, WorldCrafter on fields and GEN3C on beach
and in forest. Urban scenes are also where the zero-shot models are weakest without grounding: buildings that come
into view must be invented from the context alone, while the panoramas provide their structure and appearance.

\noindent\textbf{The ranking of training data strategies holds in every terrain.} SWM-J (10k) trained on real paired
video and panoramas leads on every metric in each category, and its 5k version on nearly all of them. The
variants trained on interpolated video score lowest everywhere, with rotation errors 5--10 times those of real
video, so their weakness is not tied to a scene type. Adding synthetic data to the real paired data lowers
fidelity in every category, most on beach, and training on stabilized video costs a little in every category.

\noindent\textbf{Forest is the hardest terrain.} Every world model in \cref{tab:wm_baselines_terrain,tab:wm_eval_terrain},
zero-shot or trained, has its highest mLPIPS and rotation error in forest, and even SWM-J (10k) scores its lowest
mPSNR there. Foliage has fine, repetitive texture and changing light under the canopy, which is hard to generate
and gives the pose estimator few stable features. Urban clips, in contrast, give SWM-J its smallest pose
errors, as building geometry constrains both the generated structure and the pose estimate.

\subsubsection{Driving Dataset Evaluation}
\label{sec:driving_embodiment_eval}

Journey's test set covers walking through diverse terrain, whereas the synthetic CARLA set depicts urban
streets, including vehicle trajectories. To study the training data in a setting that matches the synthetic data, we evaluate the 5k SWM-J
variants of \cref{tab:wm_eval} trained on panoramas and video on car-mounted video from the MARS multitraversal
dataset~\cite{li2024mars} (\cref{tab:wm_eval_mars}), a different embodiment in unseen places. We ask whether
synthetic data helps when the test domain matches it, whether real paired data still matters there, and whether
the benefit of unstabilized video carries over to driving. MARS records the same routes in Ann Arbor many times, so other traversals of a
place can take the role that Journey's panoramas play. We sample 34 windows of 365 frames (36.5~s) from the
front-center camera at 10~Hz. MARS has no
panoramas: the reference views, the warp and the lookahead frame come from frames of other traversals of the
same location, whose depth we estimate with Depth Anything 3~\cite{lin2025da3}, scale to metric with the GPS
displacement and reproject into the target cameras. Because those traversals are recorded at other times of
day, we use daytime windows and only take references from daytime traversals. All other settings follow
\cref{sec:suppl_wm_eval}: 7.7~s of ground-truth context, four chunks along the recorded camera path, 288
scored frames, and the same fixed caption.
Every model is trained on walking video, apart from the CARLA vehicle trajectories in the +Syn variants, so
driving lies outside the training distribution of the real data. These results support the findings on
driving in the Training Data Strategies evaluation of \cref{sec:wm}.

\noindent\textbf{Synthetic data helps when the test domain matches it.} On Journey, adding the CARLA set to the real
paired data lowers fidelity in every terrain (\cref{tab:wm_eval,tab:wm_eval_terrain}). On MARS, the same
addition gives the best model, improving on Real by 1.0~dB mPSNR. CARLA's vehicle trajectories through city
streets expose the model to driving speeds and lane-following motion, which walking video does not contain,
while they add little for walking through fields, beaches and forests.

\noindent\textbf{Real paired data still matters.} Real+Syn also outperforms Int+Syn+Real on every metric, the original SWM training
strategy where real data constitutes 20\% of the training set. Synthetic data therefore complements the real paired recordings rather than
replacing them, even in the domain it was built for.

\noindent\textbf{Unstabilized footage matters more on driving.} Training on stabilized video costs 1.1~dB mPSNR on MARS,
three times its cost on Journey (\cref{tab:wm_eval}), although it gives the lowest rotation error.
Qualitatively, the model trained only on stabilized video follows the reprojections more closely. On MARS
these come from other traversals, with different parked cars, vegetation and lighting, so following them costs
fidelity; the unstabilized footage appears to make the model rely more on the camera poses and its history.

\begin{table}[t]
\centering
\caption{Evaluation on MARS~\cite{li2024mars}: the SWM-J (5k) variants of \cref{tab:wm_eval} trained on
panoramas and video, on 34 Ann-Arbor driving windows, conditioned on other traversals of the same places
(\cref{sec:driving_embodiment_eval}).}
\resizebox{\linewidth}{!}{%
\begin{tabular}{lll rrrrrr}
\toprule
Method & Pano. & Video
& mPSNR$\uparrow$ & mLPIPS$\downarrow$ & PSNR$\uparrow$ & LPIPS$\downarrow$ & RotErr$\downarrow$ & TransErr$\downarrow$ \\
\midrule
SWM-J (5k) & Real+Syn & Int+Syn+Real
& 16.14 & 0.456 & 16.57 & 0.500 & 0.035 & 0.274 \\
SWM-J (5k) & Real+Syn & Real+Syn
& \textbf{16.53} & \textbf{0.432} & \textbf{17.03} & \textbf{0.476} & 0.030 & \textbf{0.231} \\
SWM-J (5k) & Real & Real (stab.)
& 14.43 & 0.475 & 14.63 & 0.520 & \textbf{0.023} & 0.250 \\
SWM-J (5k) & Real & Real
& 15.50 & 0.454 & 15.88 & 0.498 & 0.030 & 0.234 \\
\bottomrule
\end{tabular}%
}
\label{tab:wm_eval_mars}
\end{table}

\begin{figure*}[t]
\centering
\includegraphics[width=\textwidth]{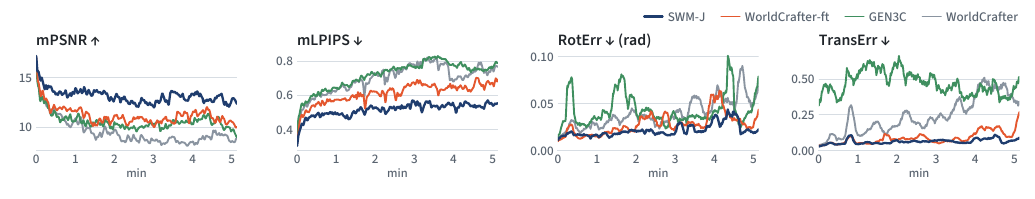}
\caption{Long generation: per-frame metrics over 40 autoregressive chunks (5~min) for SWM-J (10k) and the
baselines, averaged over the 8 test clips. Curves are smoothed over
2~s (mPSNR, mLPIPS) and 10~s (pose errors).}
\label{fig:long_generation}
\end{figure*}

\subsubsection{Action Effect on Consistency}
\label{sec:suppl_wm_deviation}

Alongside the revisit probe of \cref{tab:wm_consistency}, we measure how actions affect the final generation,
on the same 40 test clips and again changing only the camera path (\cref{tab:wm_deviation}). The camera takes
a 6~m detour left or right and rejoins the recording, and we score the last 2~s, averaged over the two
directions.
A detour costs SWM-J 1.0~dB mPSNR, yet it stays ahead of every baseline (13.1 vs.\ at most 12.4~dB), and only
SWM-J and WorldCrafter-ft keep rotation error low after it (0.19 and 0.58~rad, vs.\ 1.00--1.24~rad for
the zero-shot models).

\begin{table}[t]
\centering
\caption{\textbf{Action effect on consistency.} Deviation: return to the original trajectory after a detour,
scored on the last 2~s after rejoining the recorded path.}
\resizebox{\linewidth}{!}{%
\begin{tabular}{l rrrrr}
\toprule
Method & DreamSim$\downarrow$ & mLPIPS$\downarrow$ & mPSNR$\uparrow$ & RotErr$\downarrow$ & TransErr$\downarrow$ \\
\midrule
\textbf{SPMem} & 0.662 & 0.793 & 10.40 & 1.000 & \textbf{1.81} \\
\textbf{WorldCrafter} & 0.439 & 0.658 & 10.65 & 1.087 & 4.97 \\
\textbf{Spatia} & 0.362 & 0.675 & 11.03 & 1.195 & 5.70 \\
\textbf{GEN3C} & 0.396 & 0.679 & 11.63 & 1.242 & 4.77 \\
\textbf{WorldCrafter-ft} & 0.284 & 0.581 & 12.43 & 0.583 & 5.25 \\
\textbf{SWM-J} & \textbf{0.188} & \textbf{0.579} & \textbf{13.09} & \textbf{0.189} & 3.34 \\
\bottomrule
\end{tabular}%
}
\label{tab:wm_deviation}
\end{table}

\subsubsection{Long Generation}
\label{sec:suppl_wm_long}

We study long generation on 8 test clips covering all four terrain categories (3 beach, 1 fields, 1 forest
and 3 urban). Each rollout continues a clip along its recording: from 7.7~s of ground-truth context, a model
generates 40 autoregressive chunks (5~min) along the recorded camera path, grounded only by the panoramas.

We roll out SWM-J (10k) with the inference settings of \cref{sec:suppl_wm_eval} and WorldCrafter-ft, GEN3C
and WorldCrafter with their own sampler settings, all with the same context, camera path and panoramas
(\cref{fig:long_generation}). SWM-J (10k)
keeps the highest mPSNR and the lowest mLPIPS throughout the 5~min and has the lowest pose
errors on average; WorldCrafter-ft follows closely in pose. SWM-J's quality stabilizes at about 13~dB
mPSNR, while the baselines settle 2--4~dB lower. This stability suggests much longer generation is possible without strong autoregressive drift, stabilized by the grounding. GEN3C's camera drifts furthest from the
recorded path. Spatia and SPMem are not included: their point-cloud memory grows over time, which makes
generating long videos along a long trajectory impractical. Videos of long generations are included in the
project page (\cref{sec:suppl_wm_qual}).

\subsubsection{Qualitative Results}
\label{sec:suppl_wm_qual}

\begin{figure*}[p]
\begin{minipage}[t][0.995\textheight][s]{\textwidth}
\centering
\begin{subfigure}{\linewidth}
\centering
\includegraphics[width=0.75\linewidth]{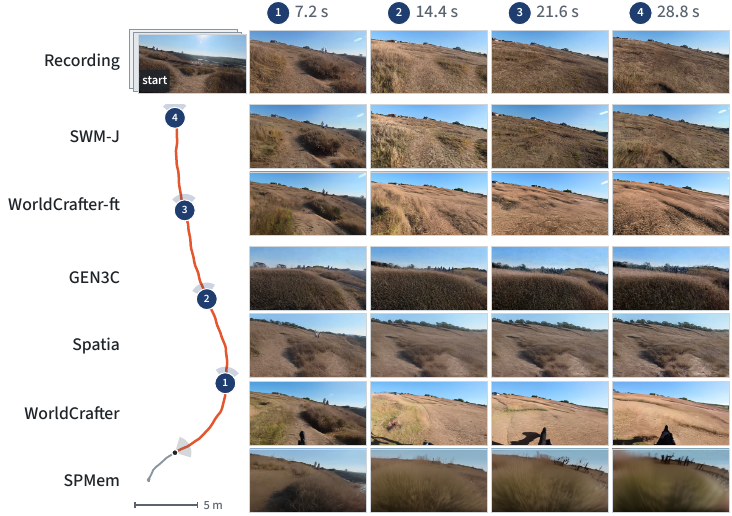}
\caption{Fields.}
\label{fig:baselines_qual_fields}
\end{subfigure}
\vfill
\begin{subfigure}{\linewidth}
\centering
\includegraphics[width=0.75\linewidth]{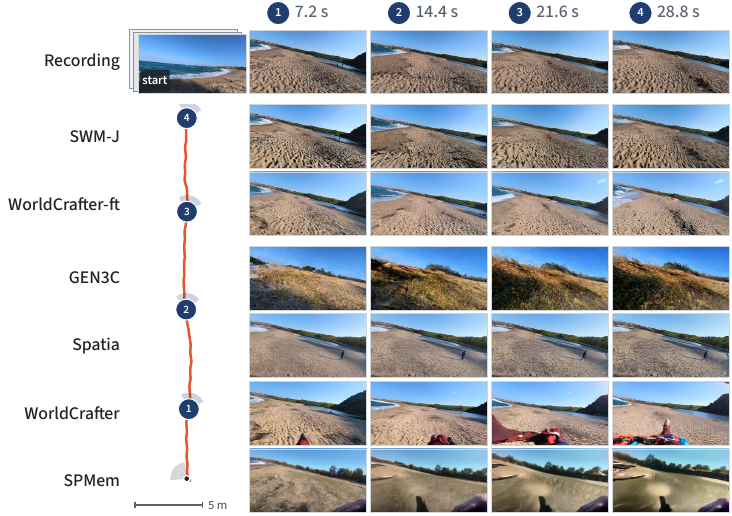}
\caption{Beach.}
\label{fig:baselines_qual_beach}
\end{subfigure}
\vfill
\caption{Qualitative comparison with camera-controlled video world models (\cref{tab:wm_baselines}) on
fields and beach clips. SWM-J is the 10k model. Each panel starts from the last frame of the 7.7~s
ground-truth context (stack); below it, the camera path seen from above, with the context in gray and the
28.8~s to generate in orange. Numbers link the frames, 7.2 to 28.8~s after the start, to their positions on
the path.}
\label{fig:baselines_qual}
\end{minipage}
\end{figure*}

\begin{figure*}[p]
\begin{minipage}[t][0.995\textheight][s]{\textwidth}
\centering
\begin{subfigure}{\linewidth}
\centering
\includegraphics[width=0.75\linewidth]{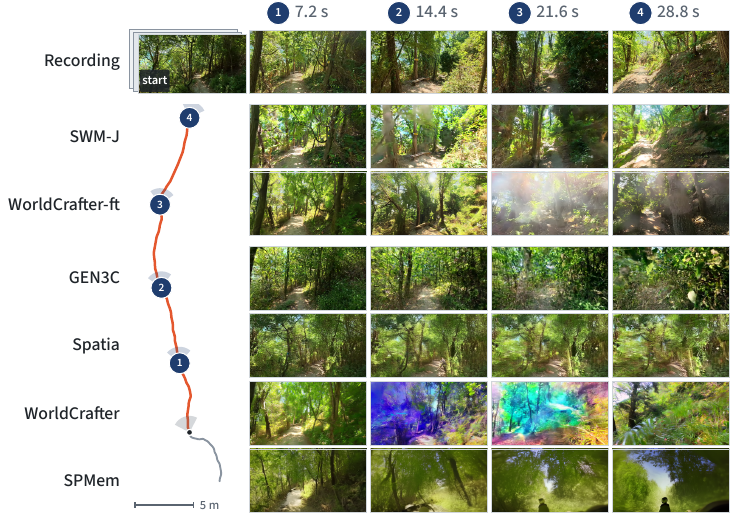}
\caption{Forest.}
\label{fig:baselines_qual_forest}
\end{subfigure}
\vfill
\begin{subfigure}{\linewidth}
\centering
\includegraphics[width=0.75\linewidth]{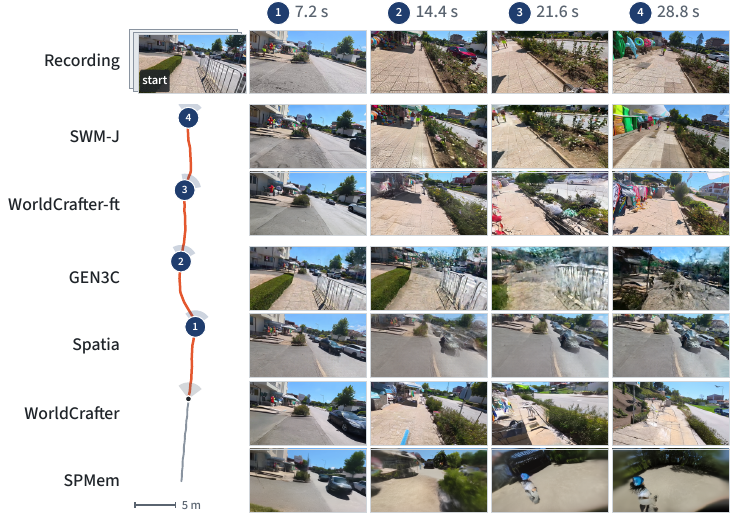}
\caption{Urban.}
\label{fig:baselines_qual_urban}
\end{subfigure}
\vfill
\caption{Qualitative comparison with camera-controlled video world models (\cref{tab:wm_baselines}) on
forest and urban clips, as in \cref{fig:baselines_qual}.}
\label{fig:baselines_qual_2}
\end{minipage}
\end{figure*}

\Cref{fig:baselines_qual,fig:baselines_qual_2} compare SWM-J (10k) with the methods of \cref{tab:wm_baselines}
on four of the 80 comparison clips, one per terrain category. All methods receive the same 7.7~s of
ground-truth context, the recorded camera path and the panoramas within 40~m, and generate the 28.8~s that
follow; the figures show four frames of each generation next to the recording at the same times.

\noindent\textbf{Videos.}
The project page contains videos demonstrating new capabilities enabled by world models
grounded on Journey. We show model comparisons and various novel trajectories, including the camera rising
up, turning away from the recorded trajectory, and long generation.

\section{SLAM and Visual Odometry}
\label{sec:supp_slam}
\label{sec:suppl_slam}%

\subsection{Data}

\noindent\textbf{Ground truth.}
We evaluate against GNSS positions recorded at 1\,Hz, independently of all SLAM and odometry estimates.
We account for the offset between the antenna and camera when comparing trajectories and the tables include the error expected from GNSS uncertainty.

\begin{figure*}[t]
\centering
\includegraphics[width=\linewidth]{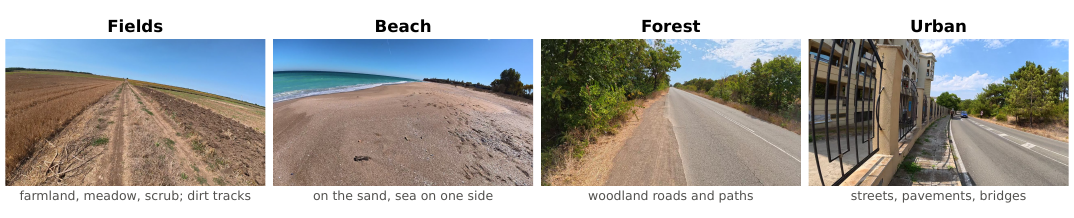}
\caption{Visual conditions and motion across the four terrains with a representative frame per terrain.}
\label{fig:supp_terrain_details}
\end{figure*}

\noindent\textbf{Test sets.}
We select test recordings covering diverse terrains, visual conditions, and walking trajectories, with each run initialized from an empty map. The terrain benchmark comprises 32 five-minute segments, evenly distributed across urban, field, forest, and beach environments. To assess long-horizon performance, we use recordings from three distinct days, with the trajectory length spanning from 22 - 36kms.
\subsection{Methods}

\noindent\textbf{Published systems.}
We use the authors' implementations and published configurations, without any tuning on Journey.
OKVIS2-X~\cite{okvis2x} is evaluated as both visual-inertial odometry and with loop closure enabled; ORB-SLAM3~\cite{ORBSLAM3_TRO} is evaluated in both monocular and mono-inertial modes.
DPVO~\cite{teed2023deep} and DPV-SLAM~\cite{lipson2024deep} provide a second comparison of odometry and SLAM, and MASt3R-SLAM~\cite{murai2024_mast3rslam} runs in calibrated mode.
AMB3R-SLAM~\cite{wang2026amb3r} is evaluated with its \emph{metric scale} variant that preserves the network's predicted depth scale at each link.
LingBot-Map~\cite{chen2026geometric} is evaluated using its recommended inference configurations: streaming inference for sequences up to 3,000 frames (5\,min at 10\,fps) and windowed inference for longer sequences, with 128-keyframe windows, 16-keyframe overlap, and a keyframe interval of 2.

\subsection{Evaluation}

\noindent\textbf{Trajectory evaluation.}
Estimated camera poses are transformed into antenna positions, interpolated at GNSS timestamps, and aligned to the GNSS fixes using yaw and translation for visual-inertial methods, preserving metric scale and gravity direction, and Sim(3) for camera-only methods, allowing scale correction.
Absolute trajectory error (ATE) is the horizontal RMSE of the reconstructed trajectory.
Relative pose error (RPE) measures local drift over 100\,m walking windows, each independently aligned in yaw and translation while retaining the tilt and scale from the global alignment, with horizontal RMSE normalized by distance traveled.
We report the median RPE across windows within each run, followed by the median across runs for both metrics, giving each run equal weight.

\subsection{Experiments}
\label{sec:supp_slam_extra}

\noindent\textbf{Terrain characteristics.}
Figure~\ref{fig:supp_terrain_details} characterises the visual conditions and motion in the terrain comparison.

Beach segments contain large textureless regions while having the most accurate GNSS. Field segments feature dense, repetitive vegetation, whereas urban segments contain trajectories with the most turns. Forest clips are highly textured with extensive tree cover, but have slightly less accurate GNSS. These differences help distinguish visual tracking challenges from uncertainty in the reference positions.

\renewcommand{\dblfloatpagefraction}{0.85}
\begin{figure*}[!tp]
\centering
\includegraphics[width=\linewidth]{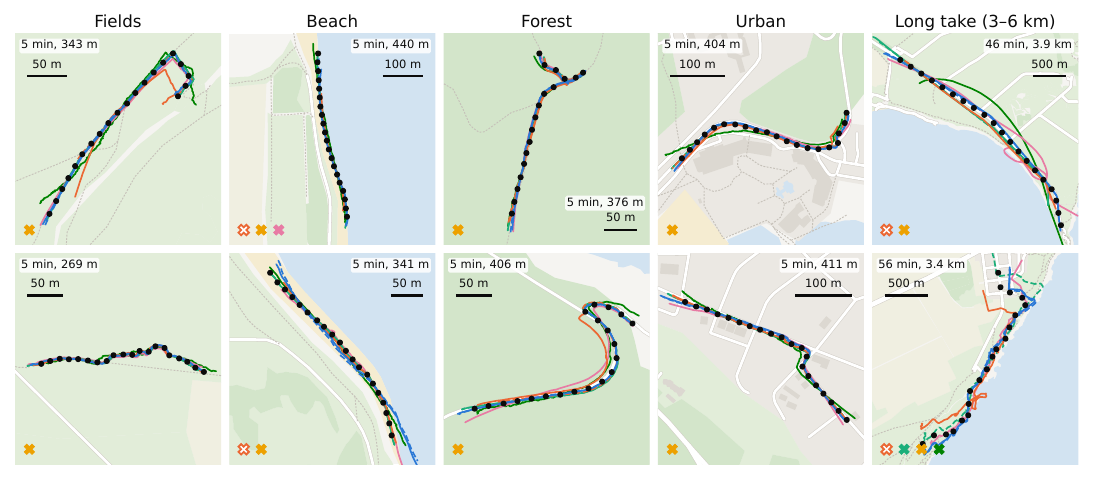}
  \caption{\textbf{Visualizations of the trajectories estimated by different systems:}
  \textcolor{cOKVIS}{OKVIS2-X (VIO)}~\trajsolid{cOKVIS},
  \textcolor{cOKVIS}{OKVIS2-X (SLAM)}~\trajdashed{cOKVIS},
  \textcolor{cORB}{ORB-SLAM3 (mono-inertial)}~\trajsolid{cORB},
  \textcolor{cORB}{ORB-SLAM3 (mono)}~\trajdashed{cORB},
  \textcolor{cDPVO}{DPVO}~\trajsolid{cDPVO},
  \textcolor{cDPVO}{DPV-SLAM}~\trajdashed{cDPVO},
  \textcolor{cMASt3R}{MASt3R-SLAM}~\trajsolid{cMASt3R},
  \textcolor{cAMB3R}{AMB3R-SLAM}~\trajsolid{cAMB3R}, and
  \textcolor{cLingBot}{LingBot-Map}~\trajsolid{cLingBot}.
  For each terrain we show two short segments, the last column shows the two 3--6\,km segments. 
  Each method's trajectory is aligned to the GNSS: yaw and translation for visual-inertial methods and Sim(3) for monocular methods.
  Map data \copyright{} OpenStreetMap contributors.}

\label{fig:supp_terrain_results}
\end{figure*}

\noindent\textbf{Day-long operation.}
We evaluate each day as a single continuous run initialized from an empty map, processing all usable recordings in chronological order without resetting the SLAM system between clips. Each day comprises 4.8--8.4\,h of video and 22--36\,km of walking, with 12--23 camera-off breaks that are not explicitly signaled to the methods. GNSS is used exclusively for evaluation, with observations during recording gaps excluded from scoring. We report horizontal ATE of the largest reconstructed map after a single global alignment per day, and RPE over 100\,m walking windows, excluding windows spanning recording breaks. Both metrics are reported as medians across the three days.
Qualitative results in Fig.~\ref{fig:supp_terrain_results} show that most evaluated systems face drift and failures as the recordings get longer.
\section{Cross-View Localization}
\label{sec:supp_geoloc}

\begin{table*}[!tp]
\centering
\caption{Errors grow from roads to trails and off-path, and the beach away from paths is the hardest ground for nearly every model, with and without fine-tuning (FT). $^\dagger$Given a heading up to 45$^\circ$ off. Underlined: best per block, without and with FT. Bold: easiest terrain and path for each model. Road: main and minor roads. Sidewalk: also pedestrian streets and bike paths. Trail: also footpaths and steps.}
\label{tab:supp_cvl_full}
\resizebox{\textwidth}{!}{%
\begin{tabular}{lcccccccccccc}
\toprule
 & \multicolumn{2}{c}{Mean / median} & \multicolumn{10}{c}{Median position [m]} \\
\cmidrule(lr){2-3} \cmidrule(l){4-13}
 & & & \multicolumn{4}{c}{Terrain} & \multicolumn{6}{c}{Path} \\
\cmidrule(lr){4-7} \cmidrule(l){8-13}
Method & Pos. [m] & Ori. [$^\circ$] & Urban & Fields & Forest & Beach & Road & Sidewalk & Dirt & Trail & Off-path & \begin{tabular}{@{}c@{}}Beach\\off-path\end{tabular} \\
\midrule
\multicolumn{13}{l}{\textit{Known orientation}} \\
CCVPE & 15.8 / 8.6 & 42.7 / 20.3 & \textbf{5.9} & 16.6 & 15.3 & 9.5 & \textbf{5.7} & 6.8 & 10.2 & 19.4 & 17.1 & 24.9 \\
HC-Net$^\dagger$ & 10.7 / 7.8 & 11.4 / 5.3 & \textbf{5.1} & 15.4 & 14.9 & 7.9 & \textbf{4.9} & 5.6 & 13.4 & 13.2 & 13.9 & \underline{14.4} \\
FG$^2$ & \underline{8.0} / \underline{5.3} & \underline{4.2} / \underline{2.9} & \textbf{4.1} & \underline{8.4} & \underline{7.0} & 7.4 & \textbf{4.0} & 4.4 & \underline{6.7} & \underline{10.1} & \underline{9.9} & 16.8 \\
Loc$^2$ & 9.4 / \underline{5.3} & 5.7 / 3.5 & \textbf{\underline{3.9}} & 9.5 & 8.9 & \underline{6.8} & \textbf{\underline{3.8}} & \underline{4.3} & 7.5 & \underline{10.1} & 11.4 & 18.8 \\
CCVPE + FT & 8.7 / 3.2 & 23.8 / 12.1 & \textbf{2.9} & 3.1 & \underline{4.8} & 3.9 & 2.7 & 3.6 & \textbf{\underline{2.6}} & 5.9 & 5.8 & 10.8 \\
HC-Net$^\dagger$ + FT & 7.5 / 5.4 & 8.3 / 5.2 & \textbf{4.2} & 7.4 & 10.6 & 5.6 & \textbf{4.1} & 4.7 & 6.3 & 8.7 & 10.0 & 10.4 \\
FG$^2$ + FT & \underline{5.3} / 3.3 & \underline{4.1} / \underline{3.4} & \textbf{2.8} & 3.9 & 5.1 & 3.9 & \textbf{2.8} & 3.2 & 3.4 & 5.0 & 5.7 & 10.3 \\
Loc$^2$ + FT & 5.7 / \underline{2.8} & 5.1 / 4.1 & \textbf{\underline{2.4}} & \underline{3.0} & 5.2 & \underline{3.5} & \textbf{\underline{2.4}} & \underline{2.8} & 3.0 & \underline{4.1} & \underline{4.7} & \underline{9.0} \\
\midrule
\multicolumn{13}{l}{\textit{Unknown orientation}} \\
CCVPE & 13.3 / 10.4 & 52.0 / 30.3 & \textbf{7.5} & 13.4 & 13.7 & 13.0 & \textbf{7.3} & 8.0 & 11.8 & 14.5 & 14.8 & 18.2 \\
FG$^2$ & \underline{11.3} / 9.4 & 48.6 / 14.7 & \textbf{6.8} & 12.7 & \underline{11.6} & 12.2 & 6.8 & \textbf{6.5} & 11.7 & 13.8 & 13.8 & \underline{15.7} \\
Loc$^2$ & 11.8 / \underline{8.7} & \underline{44.0} / \underline{9.0} & \textbf{\underline{5.7}} & \underline{12.2} & 14.3 & \underline{11.5} & \textbf{\underline{5.5}} & \underline{6.4} & \underline{11.4} & \underline{13.6} & \underline{13.5} & 16.0 \\
CCVPE + FT & 8.2 / \underline{3.7} & 25.9 / 12.8 & \textbf{2.9} & \underline{3.6} & \underline{5.7} & 6.7 & \textbf{\underline{2.7}} & 3.9 & \underline{3.2} & 6.4 & 8.4 & 12.3 \\
FG$^2$ + FT & 7.4 / 5.1 & 36.7 / 14.4 & \textbf{3.9} & 5.2 & 7.1 & 7.3 & \textbf{3.8} & 4.2 & 4.9 & 7.2 & 8.1 & \underline{9.8} \\
Loc$^2$ + FT & \underline{7.3} / 3.9 & \underline{21.9} / \underline{5.7} & \textbf{\underline{2.8}} & 4.9 & 8.3 & \underline{6.0} & \textbf{\underline{2.7}} & \underline{3.3} & 4.7 & \underline{6.3} & \underline{7.7} & 10.7 \\
\midrule
\textit{Centre guess} & 13.9 / 14.5 & -- & 14.5 & 14.6 & 14.1 & 14.5 & 14.5 & 14.2 & 14.5 & 14.7 & 14.6 & 14.8 \\
\bottomrule
\end{tabular}%
}
\end{table*}

\begin{figure*}[!tp]
\centering
\caption{\textbf{Fine-tuning helps most off-road.} Zero-shot guesses spread out or land far from the camera away from cities. After fine-tuning on Journey (FT), they gather around the true position.}
\label{fig:cvl_types}
\includegraphics[width=\textwidth]{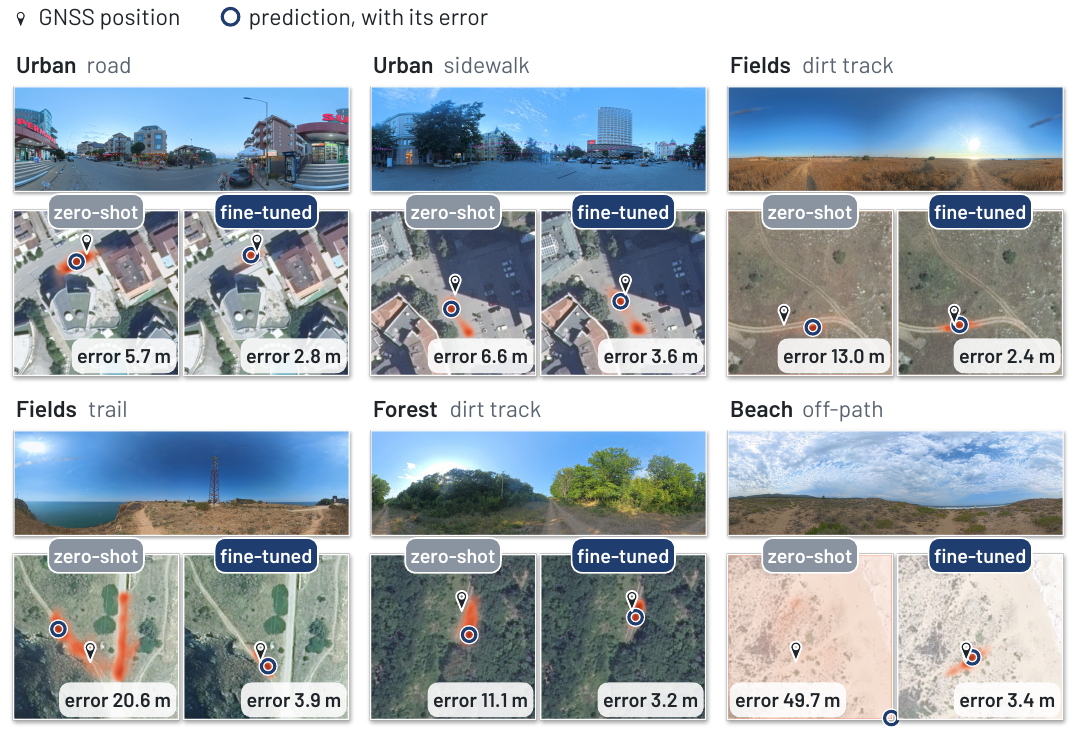}
\end{figure*}

\subsection{Data}

\noindent\textbf{Ground truth.}
The true position is the GPS position at the moment the panorama was taken, and the receiver's own uncertainty of about half a metre limits how small an error can be measured.
The true heading comes from our panorama registration, which aligns each panorama with the scene.

\noindent\textbf{Aerial images.}
We use national aerial imagery at 0.25\,m per pixel.
Each query gets a square of aerial image of the size used in VIGOR~\cite{zhu2021vigor}, with the camera at a random spot in its central quarter.
This spot is fixed for each panorama, so every method sees the same images.

\noindent\textbf{Training and test sets.}
The test set covers three recording days (3, 10, 12) and one beach segment (re-walk 2) for a total of 7634 panoramas, and training and validation use the other recordings (days 4--9, 11, 13, 15, re-walks 1, 4 and 5), spanning respectively 20032 and 1262 panorama images.
Each recording covers a different part of the route, and we also drop training panoramas close to test ones, so the test places are never seen in training.

\subsection{Methods}

\noindent\textbf{Published models.}
We run the published CCVPE~\cite{xia2023ccvpe}, HC-Net~\cite{wang2023hcnet}, FG$^2$~\cite{xia2025fg2} and Loc$^2$~\cite{xia2026loc2}, trained on VIGOR, with each author's own test preprocessing.
With known orientation the panorama is rotated so that north is at its centre, and without it the panorama is used as recorded.
HC-Net cannot run without a heading, so it gets one that is up to 45$^\circ$ off, as in its paper.

\begin{table}[!htbp]
\centering
\caption{Without a given heading, every model's heading error grows away from roads, most of all in forest and off-road, and fine-tuning (FT) reduces it without closing the gap. $^\dagger$Given a heading up to 45$^\circ$ off.}
\label{tab:supp_cvl_ori}
\renewcommand{\arraystretch}{0.85}
\resizebox{\columnwidth}{!}{%
\begin{tabular}{lccccccc}
\toprule
 & \multicolumn{7}{c}{Median heading error [$^\circ$]} \\
\cmidrule(l){2-8}
 & \multicolumn{4}{c}{Terrain} & \multicolumn{3}{c}{Path} \\
\cmidrule(lr){2-5} \cmidrule(l){6-8}
Method & Urban & Fields & Forest & Beach & Road & Dirt & Off-road \\
\midrule
\quad$n$ & 3{,}923 & 1{,}391 & 545 & 1{,}404 & 4{,}376 & 1{,}402 & 1{,}828 \\
\midrule
\multicolumn{8}{l}{\textit{Known orientation}} \\
CCVPE & 17.4 & 30.2 & 34.5 & 23.3 & 16.4 & 18.3 & 42.0 \\
HC-Net$^\dagger$ & 3.6 & 15.2 & 17.7 & 5.3 & 3.5 & 10.5 & 14.3 \\
FG$^2$ & 2.4 & 3.7 & 4.0 & 3.2 & 2.5 & 3.5 & 3.9 \\
Loc$^2$ & 2.6 & 6.1 & 5.9 & 3.7 & 2.6 & 4.4 & 6.6 \\
CCVPE + FT & 11.5 & 12.5 & 14.8 & 12.5 & 11.5 & 11.0 & 15.0 \\
HC-Net$^\dagger$ + FT & 4.4 & 7.5 & 11.0 & 4.6 & 4.3 & 4.5 & 10.4 \\
FG$^2$ + FT & 3.6 & 3.3 & 3.1 & 3.4 & 3.6 & 3.2 & 3.3 \\
Loc$^2$ + FT & 4.0 & 4.3 & 5.0 & 4.1 & 4.0 & 3.7 & 5.0 \\
\midrule
\multicolumn{8}{l}{\textit{Unknown orientation}} \\
CCVPE & 26.8 & 37.8 & 34.9 & 36.0 & 25.9 & 33.8 & 41.6 \\
FG$^2$ & 8.9 & 26.7 & 47.6 & 20.7 & 9.4 & 17.4 & 39.6 \\
Loc$^2$ & 5.1 & 30.9 & 56.9 & 11.2 & 5.1 & 15.4 & 43.7 \\
CCVPE + FT & 11.6 & 13.9 & 18.3 & 14.4 & 11.6 & 12.8 & 17.0 \\
FG$^2$ + FT & 12.9 & 15.5 & 13.7 & 17.0 & 13.2 & 14.5 & 17.6 \\
Loc$^2$ + FT & 4.5 & 9.2 & 21.8 & 5.6 & 4.4 & 6.1 & 13.8 \\
\bottomrule
\end{tabular}%
}
\end{table}

\begin{table}[!htbp]
\centering
\caption{On roads, views looking along the road are placed best, while off-road no viewing direction beats the centre guess. Along: ahead or behind.}
\label{tab:supp_cvl_views}
\small
\setlength{\tabcolsep}{4pt}
\resizebox{\columnwidth}{!}{%
\begin{tabular}{l c ccc ccc}
\toprule
 & \multicolumn{7}{c}{Median position error [m]} \\
\cmidrule(l){2-8}
 & & \multicolumn{3}{c}{Road} & \multicolumn{3}{c}{Off-road} \\
\cmidrule(lr){3-5} \cmidrule(l){6-8}
Method & All & Along & Diagonal & Side & Along & Diagonal & Side \\
\midrule
FG$^2$ & 15.5 & 12.2 & 15.0 & 15.9 & 17.0 & 17.0 & 16.9 \\
Loc$^2$ & 17.7 & 10.9 & 16.6 & 19.1 & 19.4 & 20.6 & 22.1 \\
\textit{Centre guess} & 16.0 & 15.9 & 15.9 & 15.9 & 16.0 & 16.0 & 16.0 \\
\bottomrule
\end{tabular}%
}
\vspace{-10pt}
\end{table}

\begin{table*}[!tp]
\centering
\caption{Adding the camera's motion lowers the error of every model, and better motion tracking would lower it much more. FT: fine-tuned on Journey.}
\label{tab:supp_cvl_sequence}
\small
\begin{tabular}{@{}lcccc@{}}
\toprule
 & \multicolumn{3}{c}{Mean / median position error [m]} & Change in mean [m] \\
\cmidrule(lr){2-4} \cmidrule(l){5-5}
Method & Single image & + simulated motion & + real motion & (95\% range) \\
\midrule
\multicolumn{5}{@{}l}{\textit{Known orientation}} \\
Loc$^2$ & 9.8 / 5.8 & 6.9 / 3.4 & 8.4 / 4.8 & $-$1.4 [$-$2.2, $-$0.7] \\
Loc$^2$ + FT & 5.9 / 2.7 & 3.0 / 1.7 & 4.4 / 2.7 & $-$1.4 [$-$1.9, $-$0.9] \\
FG$^2$ + FT & 5.4 / 3.3 & 3.5 / 2.0 & 4.7 / 3.1 & $-$0.7 [$-$1.2, $-$0.3] \\
\midrule
\multicolumn{5}{@{}l}{\textit{Unknown orientation}} \\
CCVPE & 13.9 / 11.5 & 11.6 / 5.4 & 12.8 / 7.2 & $-$1.1 [$-$2.5, +0.1] \\
Loc$^2$ & 12.6 / 9.9 & 10.7 / 5.6 & 11.8 / 7.1 & $-$0.8 [$-$2.1, +0.5] \\
Loc$^2$ + FT & 7.8 / 4.3 & 4.9 / 2.3 & 6.0 / 3.6 & $-$1.8 [$-$2.6, $-$1.0] \\
\bottomrule
\end{tabular}
\end{table*}

\begin{table}[!htbp]
\centering
\caption{For fine-tuned Loc$^2$, the camera's motion helps most in fields, on dirt tracks and off-road, while on roads and in urban areas it lowers the mean error but slightly raises the median.}
\label{tab:supp_cvl_sequence_terrain}
\small
\setlength{\tabcolsep}{4pt}
\begin{tabular}{@{}lrcc@{}}
\toprule
 & & \multicolumn{2}{c}{Mean / median [m]} \\
\cmidrule(l){3-4}
Group & $n$ & Single image & + real motion \\
\midrule
All & 4{,}176 & 5.9 / 2.7 & 4.4 / 2.7 \\
\midrule
Urban & 1{,}648 & 4.0 / 2.2 & 3.6 / 2.8 \\
Fields & 1{,}363 & 6.7 / 2.9 & 3.9 / 2.1 \\
Forest & 429 & 9.5 / 5.8 & 8.1 / 5.2 \\
Beach & 501 & 6.0 / 2.8 & 4.8 / 3.5 \\
\midrule
Road & 1{,}842 & 4.2 / 2.2 & 3.8 / 2.9 \\
Dirt & 1{,}137 & 5.8 / 2.8 & 3.9 / 2.2 \\
Off-road & 1{,}197 & 8.5 / 4.2 & 5.9 / 3.0 \\
\bottomrule
\end{tabular}
\end{table}

\noindent\textbf{Fine-tuning.}
We continue training each model on Journey with its authors' own training code, for 10 epochs at a small learning rate, and keep the epoch that does best on the validation set.
During training, the camera's spot in the aerial image changes every time a panorama is used.
CCVPE is trained on randomly rotated panoramas, so one model serves both settings, and FG$^2$ without orientation uses two models in sequence, one that estimates the heading and one that refines it, which we fine-tune separately.
Most training panoramas only have the walking direction as heading, which likely explains why fine-tuning slightly worsens the given heading of FG$^2$ and Loc$^2$.

\renewcommand{\dblfloatpagefraction}{0.99}%
\subsection{Extra Experiments}
\label{sec:supp_cvl_extra}

\subsubsection{Full results}
\label{sec:supp_cvl_full}

Table~\ref{tab:supp_cvl_full} gives every model's error for each terrain and for each of the six path types that the main paper pools into road, dirt and off-road. \Cref{fig:cvl_types} shows an example of qualitative results.

\subsubsection{Heading error by terrain and path type}
\label{sec:supp_cvl_heading}

When the heading is given, FG$^2$ and Loc$^2$ stay within a few degrees of it everywhere, while CCVPE and HC-Net drift away from it, mostly off-road (Table~\ref{tab:supp_cvl_ori}).
When it is not, the heading error grows sharply in forest and off-road, and fine-tuning reduces it without closing the gap.

\subsubsection{Single perspective views}
\label{sec:supp_cvl_views}

We also cut eight perspective views from each panorama, in the format of the KITTI car camera~\cite{shi2022beyond}, and test the KITTI versions of FG$^2$ and Loc$^2$ with a heading that is up to 10$^\circ$ off.
Single views are much harder than panoramas, and both models stay close to guessing the centre of the aerial image (Table~\ref{tab:supp_cvl_views}).
On roads, views looking along the road are placed much better than views looking sideways, while off-road no direction does better than guessing.

\subsubsection{Combining panoramas with the camera's motion}
\label{sec:supp_cvl_motion}

Journey's video also measures how the camera moved between two panoramas, which lets us combine the answers for consecutive panoramas without any retraining.

The camera poses come from our SLAM runs without GPS (OKVIS2-X~\cite{okvis2x}, computed from the video and the camera's motion sensor on a subset of 4167 panos from our test set), which give the walker's path but not which way is north.
For each panorama, we shift the answers of the ten previous panoramas by the tracked motion.
Each pair of shifted answers that lie far enough apart suggests a direction for north, and we keep the one under which most answers agree.
The final answer is the point where most shifted answers meet.
Correct answers land in the same place while wrong ones scatter, so isolated mistakes are outvoted.
The method uses only past panoramas and needs no training.
The poses cover about half of the test panoramas, and for the known-orientation models we use only registered panoramas.

\noindent\textbf{Simulated motion.}
To see how much better tracking would help, we also run the method with the true GPS motion plus small errors in length and direction.

\noindent\textbf{Results.}
With the real motion the mean error of every model drops, by 6 to 25\%, and with the simulated motion it drops much more (Table~\ref{tab:supp_cvl_sequence}).
For CCVPE and Loc$^2$ without orientation and without fine-tuning, the 95\% range of the change, computed by resampling whole walks, includes zero, although their median error drops by about a third.
The gains are largest in fields, on dirt tracks and off-road, where the mean error of fine-tuned Loc$^2$ drops by about a third (Table~\ref{tab:supp_cvl_sequence_terrain}).
On roads the single answers are already good, and the small drift of the tracking blurs them slightly.

\noindent\textbf{Relation to prior work.}
Earlier work on image sequences used perfect, simulated or car-measured motion~\cite{zheng2026seqloc,fervers2023uncertainty} on urban roads. To our knowledge, Journey provides the only benchmark that combines off-road motion measured on foot with aerial images across natural terrain.

\makeatletter
\begingroup
  \newcounter{suppbib}
  \def\supp@bibitem[#1]#2{\stepcounter{suppbib}%
    \if@filesw\immediate\write\supp@bibout{\string\supp@bibcite{#2}{\thesuppbib}}\fi
    \item[\hfil{[\thesuppbib]}]\hypertarget{suppcite.#2}{}}%
  \let\supp@thebibliography\thebibliography
  \def\thebibliography#1{\supp@thebibliography{#1}\let\bibitem\supp@bibitem}
  \small
  \@input{suppref.bbl}
\endgroup
\if@filesw\immediate\closeout\supp@bibout\fi
\makeatother

\end{document}